\documentclass[mathpazo]{cicp}

\usepackage{bm}
\usepackage{mathtools}
\usepackage{mathrsfs}
\allowdisplaybreaks

\usepackage[caption=false]{subfig}
\usepackage{booktabs}
\usepackage{adjustbox}
\usepackage{multirow}
\usepackage{makecell}
\usepackage{array}
\usepackage{threeparttable}
\usepackage{algorithm}
\usepackage{algpseudocode}
\usepackage{xcolor}
\usepackage{placeins}
\usepackage{float}
\usepackage{microtype}
\usepackage{enumitem}
\usepackage[colorlinks=true,linkcolor=blue,citecolor=blue,urlcolor=blue]{hyperref}

\makeatletter
\let\ps@firstpage\ps@plain
\makeatother
\begin{document}

\title{Adaptive Collocation for Neural PDE Solvers\\
  via Learnable Interpolant Flows}

\author[C.~Chang et~al.]{Congying~Chang\affil{1,2}, Shilun~Wei\affil{1,2},
  Kejun~Tang\affil{2}, Zhengan~Yao\affil{1} and~Zhihong~Xia\affil{2}\comma\corrauth}
\address{\affilnum{1}\ School of Mathematics, Sun Yat-sen University,
  Guangzhou, China. \\
  \affilnum{2}\ School of Sciences, Great Bay University, Dongguan, China}
\emails{%
  \raggedright
  \href{mailto:changcy3@mail2.sysu.edu.cn}{\texttt{changcy3@mail2.sysu.edu.cn}} (C.~Chang),
  \href{mailto:weishlun@mail2.sysu.edu.cn}{\texttt{weishlun@mail2.sysu.edu.cn}} (S.~Wei),
  \href{mailto:mcsyao@mail.sysu.edu.cn}{\texttt{mcsyao@mail.sysu.edu.cn}} (Z.~Yao),
  \href{mailto:253621012@stu.gbu.edu.cn}{\texttt{253621012@stu.gbu.edu.cn}} (C.~Chang),
  \href{mailto:253621013@stu.gbu.edu.cn}{\texttt{253621013@stu.gbu.edu.cn}} (S.~Wei),
  \href{mailto:tangkj@gbu.edu.cn}{\texttt{tangkj@gbu.edu.cn}} (K.~Tang),
  \href{mailto:xiazh@gbu.edu.cn}{\texttt{xiazh@gbu.edu.cn}} (Z.~Xia)}

\begin{abstract}
The accuracy of neural network for solving partial differential equations (PDEs) is sensitive to sampling measures of collocation points, especially for high-dimensional problems and solutions with complex local structures. To improve the sampling efficiency under a fixed budget, we propose a Learnable Interpolant Flow Sampling (LIFS) framework, which formulates collocation updates as continuous transport from the current collocation distribution to a residual-induced target distribution. The method introduces an endpoint-preserving learnable interpolation path and alternately optimizes the path and velocity networks through a max--min objective. The learned velocity field then moves the existing collocation points to update the training set.
This approach eliminates the need to compute Jacobian matrices or explicitly calculate probability densities, significantly reducing training costs compared with other sampling methods based on generative models. For continuous transport toward a fixed residual target, our analysis links velocity fitting error, distributional discrepancy, and perturbations in the next-stage training objective.
We evaluate LIFS using physics-informed neural networks (PINNs) on five benchmarks, including parametric optimal control, lid-driven cavity flow, a ten-dimensional nonlinear elliptic equation, the viscous Burgers equation, and a two-dimensional Allen--Cahn problem, which show that LIFS improves accuracy under a fixed collocation budget, with computational times comparable to those of several baseline methods. Additional experiments demonstrate effective matching to its stage-specific residual targets and a degree of robustness within reasonable hyperparameter ranges. Ablation experiments show that learnable paths achieve lower solution errors and velocity field energies than fixed paths.
\end{abstract}


\maketitle

\section{Introduction}
\label{sec:introduction}

Partial differential equations (PDEs) are important mathematical tools for describing physical phenomena in science and engineering. Classical numerical methods, including finite difference, finite element, and finite volume methods, have established mature frameworks and theories of numerical analysis
\cite{leveque2007finite,brenner2008mathematical,leveque2002finite}.
However, when solutions exhibit localized peaks, boundary layers, or complex multiscale structures, finer meshes are usually required. As the problem dimension increases, the computational cost grow rapidly, limiting the application of these methods to complex problems \cite{han2018solving}.

As an alternative, neural-network-based methods~\cite{han2018solving,weinan2018deep,sirignano2018dgm,raissi2019physics,zang2020weak} have been proposed to solve PDEs in recent years. A typical method, called Physics-informed neural networks (PINNs), provides a deep learning framework for solving forward and inverse problems \cite{raissi2019physics}. Furthermore, the PINN framework has been developed through variational formulations, domain decomposition, and
gradient-enhanced residual constraints
\cite{kharazmi2021hp,jagtap2020conservative,
jagtap2020extended,yu2022gradient}. Its training efficiency and accuracy have also been
improved through adaptive activation functions,
gradient balancing, and trainable loss weights
\cite{jagtap2020adaptive,wang2021understanding,
mcclenny2023self}. Applications of PINNs have extended to fluid-field
reconstruction, forward and inverse problems in structural
mechanics, and PDE-constrained inverse design
\cite{raissi2020hidden,kapoor2023physics,lu2021physics}.
However, their training performance may still be affected by imbalanced loss terms, ill-conditioned optimization, and localized complex solution structures
\cite{wang2021understanding,krishnapriyan2021characterizing,wang2022when}.
The locations of collocation points directly determine the residual information available during training. When large residuals are concentrated in small regions, uniformly distributed points may not adequately cover these challenging regions. Therefore, adapting the collocation distribution to the training state is an important way to improve sampling efficiency and solution accuracy.

A simple nonuniform sampling method applied to PINNs is the residual-based adaptive refinement (RAR), which adds collocation points in high-residual regions
\cite{lu2021deepxde} using some candidates from the uniform samples. Residual-based adaptive distribution (RAD) resamples a fixed number of points according to residual weights, whereas RAR-D combines distribution-based sampling with adding new collocation points. \cite{wu2023comprehensive}.
However, these sampling methods require residual evaluations on a candidate set, followed by selection or resampling. When high-residual regions are highly localized, especially in high dimensions, choosing an appropriate candidate set is also challenging.

Deep adaptive sampling (DAS) formulates adaptive sampling as a density approximation problem. It uses the invertible generative model KRnet to approximate the target distribution induced by the PDE residual and then generates new collocation points using the trained model
\cite{tang2020deep,wan2021augmented,wan2020vae,tang2023pinns}.
However, DAS relies on the change-of-variables formula and the associated Jacobian determinant for explicit density evaluation, which increase the overall computational cost and runtime. Although KRnet employs specially designed structures, such as affine coupling layers with triangular Jacobians, to reduce the cost of inversion and Jacobian determinant evaluation, an individual affine coupling transformation has limited flexibility. Accurately fitting a complex residual distribution may therefore require a deeper or larger network, further increasing the computational cost. This motivates the following question: \emph{For PDE problems with complex structures or high dimensionality, can we accurately approximate the residual-induced target distribution and efficiently generate adaptive collocation points while controlling the computational cost?}

To address this question, we propose Learnable Interpolant
Flow Sampling (LIFS), based on stochastic interpolant theory~\cite{albergo2022building}.
LIFS formulates adaptive collocation updates as continuous transport from the current collocation distribution to a
residual-induced target distribution. Based on the continuity equation, the distribution transport can be cast as a velocity field matching problem~\cite{albergo2022building,lipman2023flow}. To this end, LIFS introduces an endpoint-preserving learnable interpolation path. Source samples and residual-induced
target samples are used to construct intermediate interpolation positions and their time derivatives.
The velocity field and the interpolation path are optimized alternately through a max-min objective. The transport error analysis shows that, under suitable
conditions, the velocity fitting error controls the discrepancy
between the terminal transport distribution and the target
distribution. After training, we solve the ordinary differential equation driven by the learned velocity field, using the existing collocation points as initial positions. This directly updates their locations to approximate the residual-induced target distribution, aiming to balance solution accuracy and computational efficiency under a fixed budget. It is worth noting that our approach does not require solving an additional PDE to obtain the velocity field. In contrast, the moving sample method in~\cite{xu2026moving} requires solving an additional PDE to approximate the velocity field that guides the sample movement. This, of course, increases the computational cost.

To accommodate residual distributions at different training
stages, LIFS uses a path network to learn time-dependent
interpolation coefficients shared across different
source--target sample pairs.
Through an endpoint-preserving parameterization, these
coefficients adjust the intermediate interpolant distributions
while keeping the prescribed source and target distributions
unchanged within each update.
Compared with prescribed fixed interpolation paths, this
design allows the interpolation process to adapt during
training, providing a more flexible transport model for
collocation relocation under complex residual
distributions.

We further present two implementations of LIFS: the full-push version LIFS-F and the batch-push version LIFS-B. The former fully transports all moving points, whereas the latter adjusts the advancement intensity of different particles through group scheduling, reduced-speed advancement, and selective freezing. Both versions keep the number of collocation points used for PINN training fixed at each round. We conduct numerical experiments on a parametric optimal control problem, the lid-driven cavity flow, a ten-dimensional nonlinear elliptic equation, the viscous Burgers equation, and two-dimensional Allen-Cahn dynamics. With the same collocation budget, PINN architecture, and number of PINN training epochs, the results show that LIFS reduces the solution error on multiple test problems and achieves high accuracy early in training, while its computational time is comparable to several baseline methods. Additional experiments on the ten-dimensional nonlinear elliptic benchmark use empirical Wasserstein distances to show that LIFS effectively approximates its stage-specific residual targets. It also maintains good solution accuracy across different random seeds and appropriate hyperparameter settings. 

The main contributions of this work are as follows:
\begin{enumerate}
\item \textbf{A learnable interpolant flow sampling framework:}
   We formulate residual-induced collocation relocation as continuous distribution transport and introduce a learnable interpolation path that satisfies the endpoint constraints by construction. The collocation transport process is learned by alternating optimization of the path and velocity networks through a max–min objective. 

\item \textbf{Solution error analysis:}
    We establish a solution error estimate for PINN training following a single collocation update under the stated assumptions. The estimate quantifies how velocity fitting error and finite-collocation approximation error affect the resulting solution relative to the ideal residual target.

\item \textbf{Fixed-budget implementations and numerical validation:}
    We develop full-push (LIFS-F) and batch-push (LIFS-B) strategies for collocation updates under a fixed budget. Comparative experiments on several classes of PDE problems validate their effectiveness in improving solution accuracy. We verify residual-target approximation using Wasserstein distances and observe stable performance across seeds and hyperparameters. Learnable paths yield lower final solution errors and velocity field energy than fixed paths.
\end{enumerate}

\subsection{Related work}
\label{sec:related-work}

Research on obtaining adaptive collocation points from residual-induced target distributions mainly involves residual resampling, parametric probability distributions, and generative models. We review the related work from the following two perspectives and discuss the connections and differences between these sampling mechanisms and LIFS.

\paragraph{Methods based on residual resampling and mixture distributions}
In addition to RAR and RAD introduced above, importance sampling and active learning have also been used to adjust the distribution of training samples. Nabian et al. construct importance sampling probabilities from pointwise training losses and use a piecewise-constant approximation to reduce the cost of updating these probabilities
\cite{nabian2021efficient}.
Gao and Wang use residual magnitudes to guide sample selection, construct a residual-induced sampling density, and obtain more informative training points through Metropolis--Hastings sampling or self-normalized resampling
\cite{gao2023active}.
These methods select samples directly using residual weights, but their resampling performance depends on how well the candidate samples cover high-residual regions. When large residuals are concentrated in small regions, a finite candidate set may fail to identify them adequately. Another class of methods constructs adaptive sampling models using mixture distributions. Gaussian mixture adaptive sampling (GAS) constructs a Gaussian mixture distribution from local information in high-residual regions
\cite{jiao2024gaussian};
Annealed adaptive importance sampling (AAIS) combines annealing with mixture-model updates and approximates the sampling target using Gaussian or Student-$t$ mixture distributions
\cite{zhang2025annealed}.
These methods generate new collocation points through parametric probability models, and their approximation quality and update cost depend on the mixture components, parameter estimation, and distribution-update strategy. Whereas these approaches focus on constructing and approximating sampling probabilities, we emphasize the connection between residual information and the evolution of the collocation distribution, studying adaptive collocation placement from the perspective of sample motion.

\paragraph{Methods based on generative models}
Generative models learn a generative mapping or transport dynamics to transform source samples into collocation points concentrated in high-residual regions. DAS, introduced above, uses KRnet to explicitly approximate the residual-induced target density
\cite{tang2023pinns};
Adversarial adaptive sampling (AAS) adjusts the sampling distribution during the solution process through adversarial optimization between the solution network and the sampling-density model
\cite{tang2023adversarial}.
When normalizing flows are used to construct sampling models, density evaluation relies on the change-of-variables formula, and the architecture must balance mapping invertibility with tractable Jacobian determinant evaluation. Flow-matching sampling (FMS) further learns velocity field using residual-weighted target samples and transforms Gaussian prior samples into new adaptive collocation points \cite{nibal2026flow}.
Its formulation focuses on fixed straight-line interpolation and enriches the collocation set by adding generated samples. Compared with FMS, we further consider the optimizability of the reference interpolant itself: we construct an objective from an optimal transport perspective and optimize the stochastic interpolation path, turning it from a prescribed condition for velocity learning into a jointly optimized variable. We adaptively relocate collocation points between training stages while keeping the total number of points fixed.

\subsection{Organization}
The remainder of this paper is organized as follows. Section~\ref{sec:preliminaries} introduces the PINN formulation, finite-sampling error, and the motivation for residual-guided distribution approximation. Section~\ref{sec:lifs-theory} presents the continuous transport construction of LIFS and the associated error analysis. Section~\ref{sec:lifs-implementation} describes the numerical implementation and training algorithms. Section~\ref{sec:numerical_study} reports the numerical experiments, and Section~\ref{sec:conclusion} concludes the paper.

\section{Preliminaries}
\label{sec:preliminaries}

\subsection{Physics-informed neural networks}

Let $\Omega\subset\mathbb R^d$ be a bounded computational domain and $x\in\Omega$ the independent variable. We consider the following PDE:
\[
\begin{cases}
\mathcal N[u](x)=f(x),&x\in\Omega,\\
\mathcal B[u](x)=g(x),&x\in\partial\Omega,
\end{cases}
\]
Here, $\mathcal N$ is a differential operator, $\mathcal B$ is a boundary operator, $f$ and $g$ are two prescribed functions, and $u$ is the unknown solution. Let \(u_\theta\) be a neural network parameterized with $\theta$. We define the interior residual as
$r_\theta(x)=\mathcal N[u_\theta](x)-f(x)$
and the boundary residual as
$b_\theta(x)=\mathcal B[u_\theta](x)-g(x)$.
The corresponding continuous interior loss, boundary loss,
and total loss are defined as:
\[
\begin{aligned}
J_r(\theta)
&= \frac{1}{|\Omega|}
\int_\Omega \|r_\theta(x)\|_2^2\,\mathrm{d}x,\\
J_b(\theta)
&= \frac{1}{|\partial\Omega|}
\int_{\partial\Omega}\|b_\theta(x)\|_2^2\,\mathrm{d}S,\\
J(\theta)
&= J_r(\theta)+\lambda J_b(\theta),
\qquad \lambda>0.
\end{aligned}
\]
We independently sample collocation points
$\{x_i\}_{i=1}^{N}$ and $\{x_j\}_{j=1}^{N_b}$
uniformly in the interior and on the boundary, respectively.
Monte Carlo estimation gives the following discrete
sample-average losses:
\[
\begin{aligned}
\widehat J_{r,N}(\theta)
&= \frac{1}{N}
\sum_{i=1}^{N}\|r_\theta(x_i)\|_2^2,\\
\widehat J_{b,N_b}(\theta)
&= \frac{1}{N_b}
\sum_{j=1}^{N_b}\|b_\theta(x_j)\|_2^2,\\
\widehat J_N(\theta)
&= \widehat J_{r,N}(\theta)
+\lambda\widehat J_{b,N_b}(\theta).
\end{aligned}
\]
To highlight the effect of interior sampling, we keep the boundary
collocation points fixed hereafter and assume that the boundary
loss has been sufficiently approximated.
Let $\Theta$ be the network parameter set, and define:
\[
\theta_{\mathcal H}
\in \operatorname*{arg\,min}_{\theta\in\Theta} J(\theta),
\qquad
\theta_N
\in \operatorname*{arg\,min}_{\theta\in\Theta}
\widehat J_N(\theta).
\]
We denote by \(u_{\mathcal H}:=u_{\theta_{\mathcal H}}\) the approximation in the network function class \(\mathcal H\) that minimizes the continuous loss, and by \(u_N:=u_{\theta_N}\) the approximation that minimizes the empirical loss based on \(N\) sample points. We assume that both minimization problems have feasible solutions. By the triangle inequality, we have:
\[
\mathbb E\|u_N-u\|_V
\le
\|u_{\mathcal H}-u\|_V
+
\mathbb E\|u_N-u_{\mathcal H}\|_V.
\]
Here, \(V\) is the solution space. The first term on the right-hand side is the approximation error, describing the ability of the neural network to approximate the PDE solution under ideal continuous training. The second term is the statistical error arising from the Monte Carlo approximation of the loss. Therefore, PINN solution accuracy depends not only on the expressive power of the network but also on how well the collocation points approximate the continuous loss~\cite{tang2023pinns}. Our focus is on reducing the statistical error.

\subsection{Motivation}
\label{sec:Motivation}
We study the role of interior sampling and therefore assume that the boundary loss has been sufficiently approximated. The following discussion focuses on the interior residual term. Let $\ell_\theta(x)=\|r_\theta(x)\|_2^2$. For fixed $\theta$, if the interior collocation points are sampled independently and uniformly and $\ell_\theta$ has finite variance, the root mean square error of its sample average satisfies
\[
\left(
\mathbb E\left|
\widehat J_{r,N}(\theta)
-\mathbb E_{\mathrm{unif}}[\ell_\theta]
\right|^2
\right)^{1/2}
=
\frac{\sqrt{\operatorname{Var}_{\mathrm{unif}}[\ell_\theta]}}
{\sqrt N}.
\]
Thus, the estimation accuracy depends on both the number of collocation points and the variance of the residual loss. For a fixed nonzero variance, the root mean square error decays as $N^{-1/2}$. Reducing the error by a factor of ten requires increasing the sample size by a factor of $100$. Consequently, improving estimation accuracy solely by increasing the number of uniform samples may incur a high computational cost.

The above analysis suggests that uniform sampling may not adequately capture regions with high residuals. To improve collocation efficiency, we construct a target probability density \(\pi\) from the PINN residual, which can assign greater weight to these regions. Then we define the weighted training objective:
\[
\begin{gathered}
J_{r,\pi}(\theta)
=
\int_\Omega \ell_\theta(x)\pi(x)\,\mathrm dx,
\qquad
J_\pi(\theta)
=
J_{r,\pi}(\theta)+\lambda J_b(\theta).
\end{gathered}
\]
If interior collocation points $\{x_i\}_{i=1}^N$ are sampled independently and identically from the density $\pi$ on $\Omega$, the corresponding empirical objective is:
\[
\begin{gathered}
\widehat J_{r,\pi,N}(\theta)
=
\frac1N\sum_{i=1}^{N}\ell_\theta(x_i),
\qquad 
\widehat J_{\pi,N}(\theta)
=
\widehat J_{r,\pi,N}(\theta)
+\lambda\widehat J_{b,N_b}(\theta).
\end{gathered}
\]
Since \(\ell_\theta(x)\ge0\), if \(\pi\) is positive almost everywhere in \(\Omega\), then the continuous weighted interior loss \(J_{r,\pi}(\theta)=0\) is equivalent to the interior residual vanishing almost everywhere. If the boundary conditions are also satisfied, \(u_\theta\) is a solution of the original PDE problem. When the solution is unique, \(u_\theta\) coincides with the true solution. The remaining question is how to approximate the residual-induced target distribution.

\section{Method and error analysis}
\label{sec:lifs-theory}

We use the stochastic interpolation technique~\cite{albergo2022building} to approximate the residual-induced target distribution, based on which we obtain an adaptive sampling strategy for training neural networks to approximate the PDE solution. At each sampling update, we keep the current PINN parameters fixed and treat the current collocation distribution as the source and the residual-induced distribution as the target. We then reassign the existing collocation points without changing the total number of points, so that more points are placed in high-residual regions. Building on this, we make the interpolation path learnable and adjust its parameterization for adaptive sampling in PINNs. We further design two specific sampling strategies, LIFS-F and LIFS-B, to meet practical training needs. For the continuous-distribution analysis below, we assume that the endpoint densities and interpolants satisfy the conditions of this framework. We also assume that the associated ideal flows are well posed and that their marginal densities are those induced by the interpolants. Any additional assumptions needed for specific results are stated where those results are used.

\subsection{Learnable interpolation and transport optimization}
\label{subsec:lifs-transport}
At a certain stage, after training the PINN on the current collocation set, we obtain the approximation $u_{\theta}$. We then fix $\theta$ and construct the residual-induced target distribution $c_r r^2_{\theta}(x)$, where $c_r$ is a normalization constant. Our goal is to update the current collocation points so that their distribution approaches this target distribution. To this end, we adopt an interpolant-flow generative model, in which the transport from the current collocation distribution to the residual-induced target distribution is learned through a velocity field.

Specifically, let $t\in[0,1]$ denote the transport time. We define $\pi_0$ as the probability density of the current collocation distribution and $\pi_1$ as the residual-induced target density. Both densities are supported on the computational domain $\Omega$. Equivalently, we write:
\begin{equation}
\pi_1(\mathrm{d}x)=\pi(x)\,\mathrm{d}x,
\qquad \int_\Omega \pi(x)\,\mathrm{d}x=1,
\end{equation}
where $\pi$ is the residual-weighted density $\pi$ in Section~\ref{sec:Motivation}. We introduce a map $\mathcal{F}_t$, where $\mathcal{F}_t(x)$ denotes the state at time $t$ of an initial sample $x\sim\pi_0$ transported by the velocity field. The transported samples have probability density $\pi_t$, and we require
\begin{equation}
\label{eq_density_model}
(\mathcal{F}_t)_\#\pi_0=\pi_t,
\qquad
\left.\pi_t\right|_{t=1}=\pi_1,
\qquad
t\in[0,1].
\end{equation}
Here, $(\mathcal{F}_t)_\#$ denotes the pushforward of $\pi_0$ under this map, which transports $\pi_0$ toward $\pi_1$. The flow map $\mathcal{F}_t$ generated by the velocity field $v$ satisfies
\begin{equation}
\label{eq_density_model_pde}
\frac{\mathrm{d}}{\mathrm{d}t}\mathcal{F}_t(x)
=
v\bigl(t,\mathcal{F}_t(x)\bigr),
\qquad
\mathcal{F}_0(x)=x.
\end{equation}
Here, $v(t,x)$ is the velocity field governing collocation transport. The corresponding probability density $\pi_t(x)$ satisfies the continuity equation
\begin{equation}
\partial_t\pi_t(x)
+
\nabla_x\cdot\bigl(\pi_t(x)v(t,x)\bigr)
=
0.
\end{equation}
This equation connects the velocity field with density evolution and provides the basis for transporting distributions by learning the velocity field.

To learn $v(t,x)$, we construct a learnable interpolant path connecting the current collocation distribution and the residual target distribution. Specifically, we independently draw endpoints $x_0\sim\pi_0$ and $x_1\sim\pi_1$ and construct the stochastic interpolant used for training:
\begin{equation}
\label{eq:lifs-interpolant}
T_t^\phi(x_0,x_1)
=
A_\phi(t)x_0+B_\phi(t)x_1,
\qquad
T_0^\phi(x_0,x_1)=x_0,
\qquad
T_1^\phi(x_0,x_1)=x_1.
\end{equation}
Here, $T_t^\phi(x_0,x_1)$ is the interpolation function controlled by $\phi$, with $T_t^\phi(x_0,x_1)\sim\pi_t$, $\left.\pi_t\right|_{t=0}=\pi_0$, and $\left.\pi_t\right|_{t=1}=\pi_1$. The coefficients $A_\phi(t)$ and $B_\phi(t)$ combine the current endpoint and the residual target endpoint, respectively, and are parameterized as
\begin{equation}
\label{eq:lifs-coefficients}
\begin{aligned}
A_\phi(t)&=1-t+t(1-t)a_\phi(t),\\
B_\phi(t)&=t+t(1-t)b_\phi(t).
\end{aligned}
\end{equation}
The path network outputs $a_\phi$ and $b_\phi$, which adjust how the current and residual target endpoints are combined at intermediate times. All endpoint pairs share the same time-dependent coefficient functions. Therefore, path learning changes the intermediate evolution of the current collocation update while keeping $\pi_0$ and $\pi_1$ fixed. This construction allows the endpoint samples to directly provide intermediate positions and their time derivatives.

\begin{figure}[htbp]
    \centering
    \includegraphics[width=0.6\linewidth]{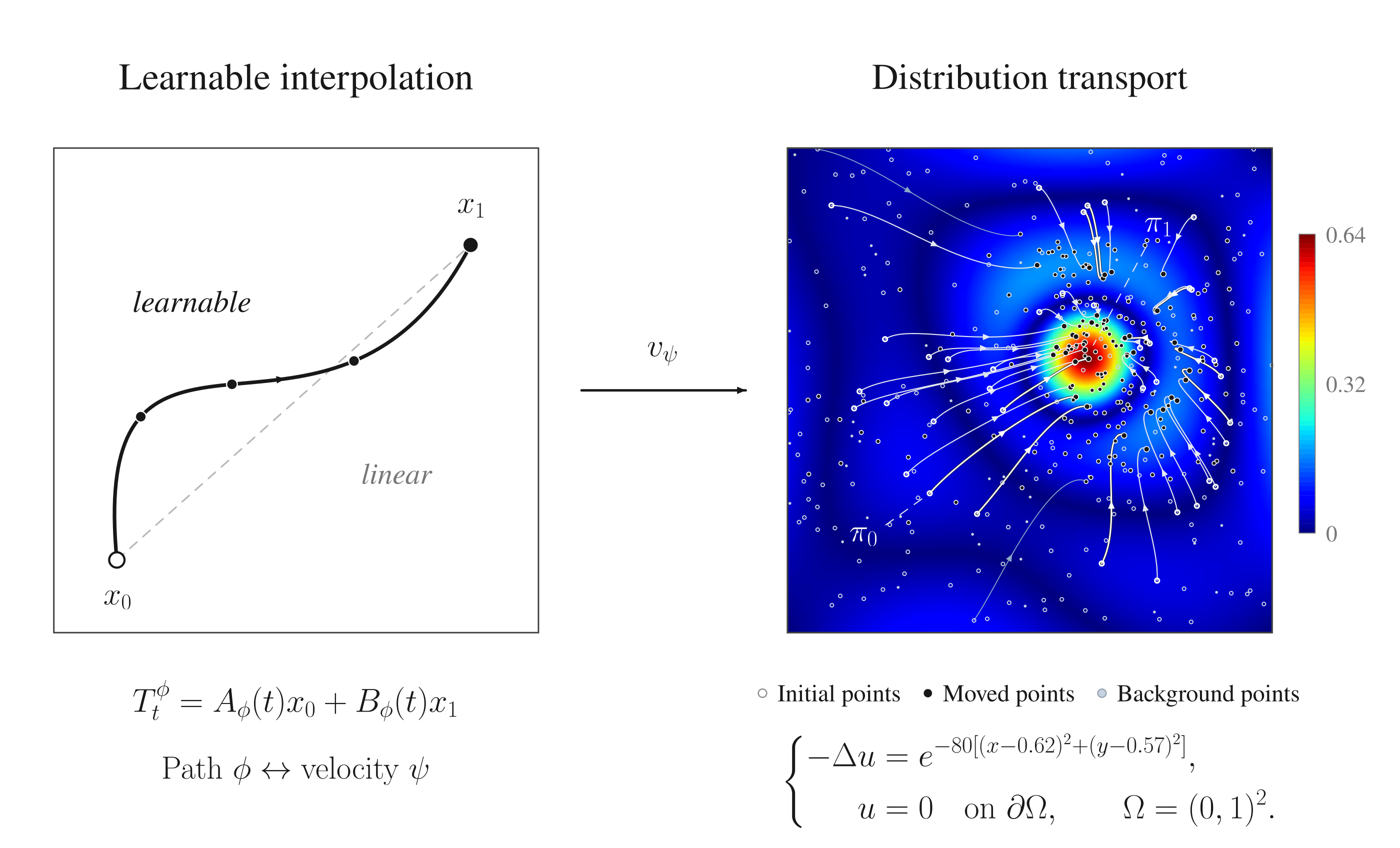}
    \caption{
    Left: a comparison of learnable and linear interpolation paths.
    Right: selected collocation trajectories in an illustrative Poisson problem.}
    \label{fig:lifs-overview}
\end{figure}

We here use a two-dimensional Poisson problem as an example. Then we illustrate the learnable interpolation path and the transport of existing collocation points toward the residual-induced target distribution in Fig.\ref{fig:lifs-overview}. The background in the right panel shows the residual after the first stage of PINN training.

For a fixed interpolation path, the ideal velocity field $v^\star$ describing the evolution of the distribution $\pi_t$ induced by an endpoint-constrained stochastic interpolant $T_t^\phi(x_0,x_1)$. We can obtain $v^\star$ by minimizing the objective $G$~\cite{albergo2022building}:
\begin{equation}
\label{eq:lifs-score-proposition}
G(v,\phi)
=\mathbb E\Big[
\|v(t,T_t^\phi(x_0,x_1))\|_2^2
-2\partial_t T_t^\phi(x_0,x_1)
\cdot v(t,T_t^\phi(x_0,x_1))
\Big],
\end{equation}

Thus, minimizing $G$ learns the velocity field needed for collocation transport. Advancing existing collocation points along this field brings their updated distribution closer to the target. Moreover, the minimum value of this objective is
\begin{equation}
\label{eq:lifs-minimum-score}
\begin{aligned}
\min_v G(v,\phi)
=G(v^\star,\phi)
&=-\mathbb E\Big[
\|v^\star(t,T_t^\phi(x_0,x_1))\|_2^2
\Big]\\
&=-\int_0^1\!\int_{\mathbb R^d}
\|v^\star(t,x)\|_2^2
\pi_t(x)\,\mathrm dx\,\mathrm dt
>-\infty.
\end{aligned}
\end{equation}
For simplicity, the dependence of $\pi_t$ and $v^\star$ on the interpolation parameters $\phi$ is omitted.

Equation~\eqref{eq:lifs-minimum-score} shows that, for a fixed interpolation path, the minimum of $G$ is the negative of the corresponding transport energy. Therefore, when the inner velocity problem is ideally optimized, maximizing this optimal value over interpolation paths is equivalent to minimizing the corresponding transport energy.
If the optimal density path $\pi_t^\star(x)$ of the Benamou--Brenier dynamic optimal transport~\cite{benamou2000computational} problem connecting $\pi_0$ and $\pi_1$ is interpolable and its optimality system admits a classical solution, solving the max--min problem~\cite{albergo2022building}
\begin{equation}
\label{eq:lifs-ideal-maxmin}
\max_T\min_{v} G(v,T),
\end{equation}
yields the dynamic optimal transport connecting the source and target distributions.

LIFS uses Eq.~\eqref{eq:lifs-ideal-maxmin} as its basic optimization framework. We then use two neural networks to transform the infinite-dimensional optimization problem~\eqref{eq:lifs-ideal-maxmin} into a finite-dimensional optimization problem. Specifically, a path network (parameterized with $\phi$) whose outputs are $a_{\phi}$ and $b_{\phi}$ is used to construct the interpolant path (see~\eqref{eq:lifs-interpolant} and~\eqref{eq:lifs-coefficients}). Moreover, we also use a neural network parameterized with $\psi$ to approximate the velocity, which is standard in flow matching. Hence, we solve the following min-max problem:
\begin{equation}
\label{eq:lifs-network-maxmin}
\max_{\phi\in\Phi}\min_\psi G(v_\psi,\phi).
\end{equation}
During training, the two sets of parameters are updated alternately using a sample estimate of $G$. With the path parameters $\phi$ fixed, gradient descent on $\psi$ learns the velocity field induced by the current interpolant. With the velocity parameters $\psi$ fixed, gradient ascent on $\phi$ adjusts the interpolation positions and their time derivatives. This process preserves the source and residual target distributions of the current update while jointly adjusting the intermediate distribution evolution and transport velocity. After training, the learned velocity field advances existing collocation points, bringing their distribution closer to the residual-induced target.

\subsection{Transport error and conditional solution error analysis}
\label{subsec:lifs-discrepancy}
Once we have trained a PINN with a certain set of collocation points, we fix the PINN and construct the target density $\pi_1$ (see~\eqref{eq_density_model} and~\eqref{eq_density_model_pde}) to approximate the current the residual-induced distribution.
After sampler training, we hold the admissible interpolation path
$T_t^\phi$ fixed.
Let $v^\star(t,x)$ denote its ideal velocity and $\pi_t(x)$
the corresponding interpolant density connecting $\pi_0$
to $\pi_1$.
The learned velocity $v_\psi$ generates a continuous flow
from the same initial distribution $\pi_0$.
Denote its density at transport time $t$ by $\widehat\pi_t$,
with $\widehat\pi_1$ representing the terminal density
to be compared with the target $\pi_1$.
We define the velocity fitting error as
\[
\mathcal E(v_\psi,\phi)
=
\int_0^1\!\int_{\mathbb R^d}
\|v_\psi(t,x)-v^\star(t,x)\|_2^2
\pi_t(x)\,\mathrm dx\,\mathrm dt.
\]
Assume that the relevant continuous flows are well posed,
the endpoint distributions have finite second moments,
and the fitting error is finite.
Suppose further that $v_\psi$ is continuously differentiable
in $(t,x)$ and globally Lipschitz in $x$, uniformly for
$t\in[0,1]$, with constant $K\ge0$.
Then, from~\cite{albergo2022building} we have
\begin{equation}
\label{eq:lifs-wasserstein-control}
W_2^2(\widehat\pi_1,\pi_1)
\le
C\,\mathcal E(v_\psi,\phi),
\qquad
C=\exp(1+2K),
\end{equation}
where $W_2$ is the Wasserstein distance of order two.

Equation~\eqref{eq:lifs-wasserstein-control} shows that,
when the spatial Lipschitz bound of the learned velocity
is controlled, reducing the velocity fitting error tightens
the upper bound on the discrepancy between the terminal
distribution of the continuous flow and the target distribution.
It therefore provides an error bound for approximating
the residual target distribution through velocity field learning.

To describe the effect of a collocation update on training at the next stage, assume that the target density $\pi_1$ and the transport output density $\widehat\pi_1$ are both supported on $\Omega$. For the $N$ collocation points $\{y_i^{+}\}_{i=1}^N$ used for training after continuous transport, define
\begin{equation}
\label{eq:lifs-empirical-objective}
\begin{aligned}
J_{\pi_1}(\theta)
&=
\int_\Omega\ell_\theta(x)\pi_1(x)\,\mathrm dx
+\lambda J_b(\theta),\\
J_{\widehat\pi_1}(\theta)
&=
\int_\Omega\ell_\theta(x)\widehat\pi_1(x)\,\mathrm dx
+\lambda J_b(\theta),\\
\widehat J_N^{+}(\theta)
&=
\frac1N\sum_{i=1}^N\ell_\theta\bigl(y_i^{+}\bigr)
+\lambda J_b(\theta).
\end{aligned}
\end{equation}
Here, $J_{\pi_1}$ is the ideal training objective under the target density, $J_{\widehat\pi_1}$ is the continuous training objective under the transport output density, and $\widehat J_N^{+}$ is the empirical objective on finitely many collocation points. The first two objectives use the same loss function and differ only in their densities. All three objectives use the same fixed continuous boundary term.

Define
\[
\varepsilon_N
:=
\sup_{\theta\in\Theta}
\left|
\widehat J_N^{+}(\theta)
-J_{\widehat\pi_1}(\theta)
\right|,
\]
to measure the uniform approximation error of the continuous training objective under the transport output density using finite collocation points. This section analyzes only the continuous transport output described above; other operations in the practical point-cloud update are discussed in the implementation section.

Let the exact minimizers of the ideal and empirical objectives be
\begin{equation}
\label{eq:lifs-objective-minimizers}
\theta^\star
\in
\operatorname*{arg\,min}_{\theta\in\Theta}
J_{\pi_1}(\theta),
\qquad
\theta_N
\in
\operatorname*{arg\,min}_{\theta\in\Theta}
\widehat J_N^{+}(\theta).
\end{equation}
and assume that both exist. Here, $\theta^\star$ and $\theta_N$ are used to analyze training at the next stage after the collocation update. The residual target density $\pi_1$ of the current update remains fixed in these minimization problems.
Assume that $\varepsilon_N<\infty$ and that $\ell_\theta$ is Lipschitz continuous with a constant $L_\ell<\infty$ uniform over $\theta\in\Theta$. Proposition~\ref{prop:lifs-objective-perturbation} in Appendix~\ref{app:lifs-pinn-objective} converts the discrepancy between the transport output and target distributions, together with the finite-collocation uniform approximation error, into a deviation in the ideal training objective.

To further control the difference between network solutions, assume additionally that, within the considered network class or local neighborhood, there exists $\kappa>0$ such that
\begin{equation}
\label{eq:lifs-quadratic-growth}
J_{\pi_1}(\theta)-J_{\pi_1}(\theta^\star)
\ge
\kappa\|u_\theta-u_{\theta^\star}\|_V^2.
\end{equation}
If this condition holds only locally, both $\theta_N$ and $\theta^\star$ are required to lie within its region of validity.

\begin{theorem}
\label{cor:lifs-solution-error}
Under the above conditions, the true PDE solution $u$ satisfies
\begin{equation}
\label{eq:lifs-solution-control}
\begin{aligned}
\|u_{\theta_N}-u\|_V
&\le
\underbrace{\|u_{\theta^\star}-u\|_V}
_{\text{Approximation error under the ideal residual target}}\\
&\quad+\frac{1}{\sqrt{\kappa}}
\left[
2L_\ell C^{1/2}\mathcal E(v_\psi,\phi)^{1/2}
+2\varepsilon_N
\right]^{1/2}.
\end{aligned}
\end{equation}
\end{theorem}

The proof of Theorem~\ref{cor:lifs-solution-error} is given in Appendix~\ref{app:lifs-solution-proof}. It describes error transfer within a single adaptive update: the velocity learning error affects the output collocation distribution, and the distribution discrepancy and finite-collocation error jointly affect the training objective and conditional solution error at the next stage. For a fixed target of the current update, if both errors tend to zero, $K$ remains uniformly bounded, and $\kappa$ remains bounded away from zero, the additional error in this bound vanishes, while the network approximation error under the ideal target remains. 

\section{Numerical Implementation and Training Procedure}
\label{sec:lifs-implementation}
The full training process consists of $S+1$ PINN training stages and $S$ collocation updates. At each stage, the PINN is first trained on the current collocation set. During each adaptive sampling stage, the PINN parameters are fixed while the sampler is trained for multiple epochs, and the collocation points are then updated for the following PINN training stage. As the same alternating optimization of the velocity and path networks is used in every epoch at each stage, Section~\ref{sec:4.1} describes a single epoch, omitting the stage and epoch subscripts and retaining only the within-epoch velocity update index $k$. Completing all sampler training epochs at the current stage yields its final velocity and path network parameters. Section~\ref{sec:4.2} then introduces collocation transport based on these trained networks. LIFS-F fully moves all moving points at each stage. LIFS-B adjusts their movement coefficients according to the active group, full-advancement history, residuals, and local point density, implementing groupwise advancement, reduced-speed movement, and selective freezing.

\subsection{Target distribution construction and alternating network optimization}
\label{sec:4.1}

\medskip
\phantomsection
\label{step1}
\noindent\textbf{Step 1: PINN training and target distribution construction}\par
\smallskip

Let $\{y_i\}_{i=1}^N$ be the current interior collocation points, where $N$ is fixed. First train the PINN on the current points, then fix the resulting parameters $\theta$ and compute the squared residual at each point,
$\ell_i=\|r_\theta(y_i)\|_2^2$,
and normalize these values to obtain the target sampling weights
$w_i=\ell_i/\sum_{j=1}^N\ell_j$.
If all residuals vanish, set $w_i=1/N$.

\medskip
\phantomsection
\label{step:lifs-alternating}
\noindent\textbf{Step 2: Alternating optimization of the path and velocity}\par
\smallskip
For sampler training, draw $M$ endpoint pairs. First sample target endpoints $\{x_{1,i}\}_{i=1}^M$ from the current point set with replacement according to the residual weights, so that high-residual locations appear more frequently as training targets. For each $x_{1,i}$, uniformly draw the source endpoint $x_{0,i}$ from the remaining $N-1$ points after excluding the index from which $x_{1,i}$ was drawn, ensuring that each pair uses distinct collocation indices. Endpoints may recur in different pairs, so $M$ may exceed $N$. Independently draw $t_i\sim U[0,1]$ for each pair to form a training batch
\[
\bigl\{(x_{0,i},x_{1,i},t_i)\bigr\}_{i=1}^M.
\]
Throughout sampler training, the current collocation points, PINN parameters, and residual weights remain fixed, and no additional candidate pool is constructed.

\smallskip
\noindent\textbf{Step 2.1: Velocity network update}\par
\smallskip

Denote the velocity network parameters at the start of the current alternating iteration by $\psi_0$, and those after the $k$th velocity update by $\psi_k$, where $k=1,\ldots,K_v$. Here, $K_v$ is the number of velocity updates within the current iteration.

First fix the current path parameters $\phi$ and use the same batch constructed in \hyperref[step:lifs-alternating]{Step~2},
$\{(x_{0,i},x_{1,i},t_i)\}_{i=1}^{M}$.
For the $i$th endpoint pair, compute the interpolation position at the sampled time $t_i$ and obtain the corresponding path velocity through automatic differentiation~\cite{baydin2018automatic}:
\begin{equation}
\label{eq:lifsimpl-path-velocity}
\begin{aligned}
T_{t_i}^{\phi}(x_{0,i},x_{1,i})
&=
A_\phi(t_i)x_{0,i}+B_\phi(t_i)x_{1,i},\\
\left.
\partial_tT_t^\phi(x_{0,i},x_{1,i})
\right|_{t=t_i}
&=
A_\phi'(t_i)x_{0,i}+B_\phi'(t_i)x_{1,i},
\qquad i=1,\ldots,M.
\end{aligned}
\end{equation}
For the coefficient construction in Eq.~\eqref{eq:lifs-coefficients}, the two derivatives are explicitly
\[
\begin{aligned}
A_\phi'(t_i)
&=
-1+(1-2t_i)a_\phi(t_i)
+t_i(1-t_i)a_\phi'(t_i),\\
B_\phi'(t_i)
&=
1+(1-2t_i)b_\phi(t_i)
+t_i(1-t_i)b_\phi'(t_i).
\end{aligned}
\]

We represent the velocity network by a multilayer perceptron (MLP)~\cite{goodfellow2016deep}. At the $k$th velocity update, its current parameters are $\psi_{k-1}$. Concatenate the time and interpolation position of the $i$th sample to form $\bigl(t_i,T_{t_i}^{\phi}(x_{0,i},x_{1,i})\bigr)$, and use this vector as input to the velocity network. Fully connected hidden layers with $\tanh$ activation, followed by a linear output layer, produce the predicted velocity
$v_{\psi_{k-1}}
\bigl(t_i,T_{t_i}^{\phi}(x_{0,i},x_{1,i})\bigr)
\in\mathbb R^d$.

Using Eq.~\eqref{eq:lifsimpl-score} as the loss, compute its gradient with respect to the current velocity parameters and perform one Adam~\cite{kingma2014adam} update from $\psi_{k-1}$ to $\psi_k$. For a fixed path, this is equivalent to minimizing the mean squared error between the predicted velocity and the path velocity labels, thereby learning the transport velocity field induced by the current interpolant:
\begin{equation}
\label{eq:lifsimpl-score}
\begin{aligned}
G(v_{\psi_{k-1}},\phi)
={}&\frac{1}{M}\sum_{i=1}^{M}
\Bigl[
\bigl\|
v_{\psi_{k-1}}
\bigl(t_i,T_{t_i}^{\phi}(x_{0,i},x_{1,i})\bigr)
\bigr\|_2^2\\
&\quad
-2\bigl[A_\phi'(t_i)x_{0,i}+B_\phi'(t_i)x_{1,i}\bigr]
\cdot v_{\psi_{k-1}}
\bigl(t_i,T_{t_i}^{\phi}(x_{0,i},x_{1,i})\bigr)
\Bigr].
\end{aligned}
\end{equation}
The residual weights of the target endpoints are already incorporated through the sampling procedure in \hyperref[step:lifs-alternating]{Step~2}. Therefore, Eq.~\eqref{eq:lifsimpl-score} directly averages the $M$ sampled pairs without multiplying by the residual weights again.

Perform $K_v$ consecutive velocity updates, reusing the same endpoint and time samples. The interpolation positions and path velocity labels remain fixed, while the velocity predictions and loss are recomputed using the current parameters at each update. After all velocity updates, fix the resulting parameters $\psi_{K_v}$ and proceed to the path network update.

\medskip
\noindent\textbf{Step 2.2: Path network update}\par
\smallskip
Fix the updated velocity parameters $\psi_{K_v}$ and update the path network using the same endpoint and time samples. The path network is an MLP whose only input is transport time. Its weights and biases are collectively denoted by $\phi$. Given $t_i$, it outputs two scalars, $a_\phi(t_i)$ and $b_\phi(t_i)$. Equation~\eqref{eq:lifs-coefficients} then gives $A_\phi(t_i)$ and $B_\phi(t_i)$, which determine the interpolation position and the corresponding path velocity.

The path update primarily maximizes $G(\psi_{K_v},\phi)$ in Eq.~\eqref{eq:lifsimpl-score}, with a weak regularization term. Specifically, Adam minimizes
\begin{equation}
\label{eq:lifsimpl-path-update}
\min_{\phi}
\left\{
-G(\psi_{K_v},\phi)
+
\frac{\lambda_{\mathrm{ab}}}{M}
\sum_{i=1}^{M}
\bigl[A_\phi(t_i)+B_\phi(t_i)-1\bigr]^2
\right\},
\end{equation}
to perform one update of the path parameters. Here, $\lambda_{\mathrm{ab}}$ is the regularization weight.

During the path update, $\phi$ affects both the interpolation positions and the path velocity labels, and gradients propagate to the path network through both dependencies. Therefore, only the velocity network parameters are frozen, while derivatives of its output with respect to its spatial input are retained. The differentiable dependence on $\phi$ is also retained when computing time derivatives of the path. The path network is trained directly by this loss and does not require prescribed supervision labels for the interpolation coefficients.

\subsection{Collocation transport and update strategies}
\label{sec:4.2}

We divide the current \(N\) interior collocation points into uniform background points and persistent moving points, keeping the number of points in each group fixed across updates. After each sampler training phase, we regenerate the same number of background points uniformly to maintain global coverage. The moving points retain their identities and advance from their positions at the end of the preceding update. Both strategies share the PINN training in \hyperref[step1]{Step~1} and sampler training in \hyperref[step:lifs-alternating]{Step~2}. Sampler training uses all interior points before the update, whereas actual transport acts only on the moving points. We denote the final velocity network after the current sampler training phase by $v_{\psi_k}$, whose parameters are the $\psi_{K_v}$ obtained in the last alternating iteration and remain fixed throughout the subsequent integration.

Use the current position $y_i$ of the $i$th moving point as its initial condition, and denote its position at transport time $t$ by $y_i(t)$. Both strategies use the explicit Euler method:
\begin{equation}
\label{eq:lifsimpl-euler}
y_i(t+\Delta t)
=y_i(t)+m_i\,v_\psi\bigl(t,y_i(t)\bigr)\Delta t,
\qquad y_i(0)=y_i.
\end{equation}
Here, $\Delta t$ is the integration step size obtained by uniformly subdividing $[0,1]$, and $m_i\in[0,1]$ is the movement coefficient of the $i$th moving point. Integration proceeds from $t=0$ to $t=1$, recomputing the velocity at the current position at every step. Movement coefficients are determined before integration and remain fixed throughout all steps of the current update. The coefficient settings and collocation update procedures of LIFS-F and LIFS-B are described below.

\subsubsection{LIFS-F}

LIFS-F sets $m_i=1$ for all moving points. Thus, every moving point is advanced by Euler integration over the full interval $[0,1]$ along the velocity field learned at the current update. At each step, only the current time $t$ and position $y_i(t)$ are fed into the velocity network, and the coordinates are updated according to Eq.~\eqref{eq:lifsimpl-euler}.

Boundary treatment is applied after all integration steps are complete. Out-of-domain terminal positions are clipped back into the computational domain, ensuring that the updated collocation points satisfy the domain constraint while preserving the number of moving points and hence the fixed collocation budget. For example, in the implementation on the two-dimensional square $\Omega=[0,1]^2$, the final positions are clipped componentwise:
\begin{equation}
\label{eq:lifsimpl-clipping}
[y_i(1)]_j
\leftarrow
\min\bigl\{1,\max\{0,[y_i(1)]_j\}\bigr\},
\qquad j=1,2.
\end{equation}
Here, $j$ indexes the spatial coordinate components. The processed moving points are then combined with the new background points to form the interior collocation set for the next PINN training round, keeping its total size equal to $N$.

\begin{algorithm}[!htbp]
\caption{LIFS-F}
\label{alg:lifs-F-update}
\begin{algorithmic}[1]
\Require Number of interior points $N$, number of collocation updates $S$, endpoint pairs per epoch $M$, alternating iterations $E$, velocity updates $K_v$, background fraction $\rho_{\mathrm b}$, and integration step size $\Delta t$.
\Ensure Trained PINN and final interior collocation points.
\State Initialize the PINN, fixed boundary points, and $N$ interior points, with $\lfloor\rho_{\mathrm b}N\rfloor$ background points and the remainder moving points.
\For{$s=0,\ldots,S$}
    \State \texttt{//} Train the PINN
    \State Train the PINN on the current points following Step 1 and update $\theta$.
    \If{$s<S$}
        \State Fix $\theta$, compute the squared residuals $\ell_i$, and normalize them to obtain target sampling weights $w_i$.
        \State \texttt{//} Train the sampler
        \State Reinitialize the velocity network, path network, and their Adam optimizers.
        \For{$e=1,\ldots,E$}
            \State Following Step 2, use $\{w_j\}_{j=1}^{N}$ to draw $M$ endpoint pairs and times $\{(x_{0,i},x_{1,i},t_i)\}_{i=1}^{M}$.
            \For{$k=1,\ldots,K_v$}
                \State Fix $\phi$ and perform an Adam update $\psi_{k-1}\to\psi_k$ using Eq.~\eqref{eq:lifsimpl-score}.
            \EndFor
            \State Fix $\psi_{K_v}$ and perform one Adam update of $\phi$ using Eq.~\eqref{eq:lifsimpl-path-update}.
        \EndFor
        \State \texttt{//} Update the collocation points
        \State Fix the final velocity network $v_\psi$ and regenerate the same number of uniform background points.
        \State Set $m_i=1$ and $y_i(0)=y_i$ for all moving points.
        \For{$t=0,\Delta t,\ldots,1-\Delta t$}
            \State Update all moving points: $y_i(t+\Delta t)\gets y_i(t)+v_\psi\bigl(t,y_i(t)\bigr)\Delta t$.
        \EndFor
        \State Treat out-of-domain endpoints using Eq.~\eqref{eq:lifsimpl-clipping}, and combine them with the new background points to obtain $N$ interior points for the next stage.
    \EndIf
\EndFor
\State \Return Trained PINN and final interior collocation points.
\end{algorithmic}
\end{algorithm}

\subsubsection{LIFS-B}

To improve sampling in high-residual regions while maintaining global coverage, we introduce group updates and selective freezing in LIFS-B. We update the collocation points group by group across training stages. At each stage, one group moves at full speed, while the others move more slowly. We also temporarily freeze some previously fully advanced points based on their residuals and local density. This is intended to preserve existing locally refined structures and provide smoother collocation relocation.

\noindent\textbf{(1) Fixed groups and advancement history.}
LIFS-B preserves the identities of the moving points. At the first collocation update, the points are randomly partitioned into $K_{\mathrm g}$ fixed groups of approximately equal size. Let the group index of the $i$th moving point be
$g_i\in\{1,\ldots,K_{\mathrm g}\}$,
and keep these group indices unchanged in subsequent updates. The groups take turns being fully advanced. Denote the active group by $g_\ast$, initially $g_\ast=1$. To record the full-advancement history, introduce $h_i\in\{0,1\}$: $h_i=1$ means that the point has previously been fully advanced with $m_i=1$, and $h_i=0$ means that it has not. Before the first update, set $h_i=0$ for all moving points.

\medskip
\noindent\textbf{(2) Residual and density criteria.}
Before each integration, use the current squared residuals $\ell_i$ obtained in Step 1. Set the residual threshold $\ell_{\mathrm{th}}$ to a prescribed quantile of the squared residuals of all moving points. Approximate the local point density using fixed-grid occupancy counts: partition the computational domain into cells of a fixed size and count the moving points in each cell using their positions before integration. Let $c_i$ be the number of moving points in the cell containing $y_i$, and let $c_{\mathrm{th}}$ be the occupancy threshold for local overcrowding. Thus, $\ell_i\ge\ell_{\mathrm{th}}$ indicates a high residual and $c_i\ge c_{\mathrm{th}}$ indicates high local point density. These criteria are all evaluated before the current integration.

\medskip
\noindent\textbf{(3) Determination of movement coefficients.}
Prescribe a reduced-speed coefficient $\gamma_{\mathrm w}\in(0,1)$ to scale down the advancement velocity of points outside the active group. The movement coefficient $m_i$ takes the values $1$, $\gamma_{\mathrm w}$, or $0$, corresponding to full advancement, reduced-speed advancement, and temporary freezing, respectively. Combining the group indices, history flags, and criteria above gives
\begin{equation}
\label{eq:lifsimpl-B-mobility}
m_i=
\begin{cases}
1,
& g_i=g_\ast,\\[2pt]
0,
& g_i\ne g_\ast,\ h_i=1,
  \bigl(\ell_i\ge\ell_{\mathrm{th}}
\ \text{or}\ c_i\ge c_{\mathrm{th}}\bigr),\\[2pt]
\gamma_{\mathrm w},
& \text{otherwise}.
\end{cases}
\end{equation}
This rule ensures that the active group is always fully advanced. Temporary freezing applies only to points in other groups that have already been fully advanced and satisfy the residual or density criterion.

\medskip
\noindent\textbf{(4) Integration and state updates.}
Once all $m_i$ have been determined, keep them fixed throughout the current integration and advance the moving points from $t=0$ to $t=1$ according to Eq.~\eqref{eq:lifsimpl-euler}. All moving points use the same transport interval and integration step size; reduced-speed advancement is implemented by multiplying the velocity by $\gamma_{\mathrm w}$. After all integration steps, apply the same boundary treatment as in LIFS-F and combine the processed moving points with an equal number of newly generated uniform background points, keeping the total number of interior points equal to $N$. Set $h_i=1$ for the points in the current active group, leave the other history flags unchanged, and update the active group index as
\[
g_\ast\leftarrow 1+(g_\ast\bmod K_{\mathrm g}).
\]
Temporary freezing does not change group membership or history flags. When a frozen point's group becomes active in a later update, it is fully advanced again.

During actual integration, both LIFS-F and LIFS-B query only the velocity network; target endpoints are no longer sampled or assigned to individual moving points. The path network affects the final transport through its participation in velocity-field training in \hyperref[step:lifs-alternating]{Step~2}. Actual moving points follow the learned velocity field and need not follow the individual interpolation trajectories constructed from training endpoint pairs.

\begin{algorithm}[!htbp]
\caption{LIFS-B}
\label{alg:lifs-B-update}
% Reserve room for the caption and ruled frame on a float page.
\noindent\begin{adjustbox}{minipage=\linewidth,max totalsize={\linewidth}{0.92\textheight}}
\footnotesize
\begin{algorithmic}[1]
\Require Number of interior points $N$, number of collocation updates $S$, endpoint pairs per epoch $M$, alternating iterations $E$, velocity updates $K_v$, background fraction $\rho_{\mathrm b}$, integration step size $\Delta t$, number of groups $K_{\mathrm g}$, reduced-speed coefficient $\gamma_{\mathrm w}$, and freezing settings.
\Ensure Trained PINN and final interior collocation points.
\State Initialize the PINN, fixed boundary points, and $N$ interior points, with $\lfloor\rho_{\mathrm b}N\rfloor$ background points and the remainder moving points.
\State Randomly partition the moving points into $K_{\mathrm g}$ approximately balanced groups, record $g_i$, and set $h_i=0$ and $g_\ast=1$.
\For{$s=0,\ldots,S$}
    \State \texttt{//} Train the PINN
    \State Train the PINN on the current points following Step 1 and update $\theta$.
    \If{$s<S$}
        \State Fix $\theta$, compute the squared residuals $\ell_i$, and normalize them to obtain target sampling weights $w_i$.
        \State \texttt{//} Train the sampler
        \State Reinitialize the velocity network, path network, and their Adam optimizers.
        \For{$e=1,\ldots,E$}
            \State Following Step 2, use $\{w_j\}_{j=1}^{N}$ to draw $M$ endpoint pairs and times $\{(x_{0,i},x_{1,i},t_i)\}_{i=1}^{M}$.
            \For{$k=1,\ldots,K_v$}
                \State Fix $\phi$ and perform an Adam update $\psi_{k-1}\to\psi_k$ using Eq.~\eqref{eq:lifsimpl-score}.
            \EndFor
            \State Fix $\psi_{K_v}$ and perform one Adam update of $\phi$ using Eq.~\eqref{eq:lifsimpl-path-update}.
        \EndFor
        \State \texttt{//} Determine movement coefficients
        \State Compute the quantile threshold $\ell_{\mathrm{th}}$ from all current moving-point squared residuals and the grid occupancy counts $c_i$ from the old moving-point positions.
        \For{each moving point $y_i$}
            \If{$g_i=g_\ast$}
                \State $m_i\gets1$.
            \ElsIf{$h_i=1$ and $\bigl(\ell_i\ge\ell_{\mathrm{th}}\ \text{or}\ c_i\ge c_{\mathrm{th}}\bigr)$}
                \State $m_i\gets0$.
            \Else
                \State $m_i\gets\gamma_{\mathrm w}$.
            \EndIf
        \EndFor
        \State \texttt{//} Update the collocation points
        \State Fix the final velocity network $v_\psi$ and regenerate the same number of uniform background points.
        \State Set $y_i(0)=y_i$ for all moving points and keep $m_i$ fixed throughout integration.
        \For{$t=0,\Delta t,\ldots,1-\Delta t$}
            \State Update all moving points: $y_i(t+\Delta t)\gets y_i(t)+m_i\,v_\psi\bigl(t,y_i(t)\bigr)\Delta t$.
        \EndFor
        \State Treat out-of-domain endpoints using Eq.~\eqref{eq:lifsimpl-clipping}, and combine them with the new background points to obtain $N$ interior points for the next stage.
        \State Set $h_i\gets1$ for the current active group and update $g_\ast\gets1+(g_\ast\bmod K_{\mathrm g})$.
    \EndIf
\EndFor
\State \Return Trained PINN and final interior collocation points.
\end{algorithmic}
\end{adjustbox}
\end{algorithm}

\makeatletter
\@ifundefined{r@eq:lifsimpl-score}{}{%
  \expandafter\let\csname r@eq:lifs_reduced_score\expandafter\endcsname\csname r@eq:lifsimpl-score\endcsname}
\@ifundefined{r@eq:lifsimpl-path-update}{}{%
  \expandafter\let\csname r@eq:lifs_path_regularizer_revised\expandafter\endcsname\csname r@eq:lifsimpl-path-update\endcsname}
\makeatother

\FloatBarrier

\section{Numerical Study}
\label{sec:numerical_study}

In this section, we evaluate LIFS on five PDE benchmarks: a parametric optimal control problem, two-dimensional lid-driven cavity flow, a ten-dimensional nonlinear elliptic
equation, the one-dimensional viscous Burgers equation and a two-dimensional Allen--Cahn single-drop problem.
We compare LIFS-F and LIFS-B with deep adaptive sampling (DAS)~\cite{tang2023pinns}, residual-based adaptive distribution
(RAD)~\cite{wu2023comprehensive}, flow-matching sampling (FMS)~\cite{nibal2026flow}, and uniform sampling (Uniform)~\cite{raissi2019physics}.
The comparison focuses on solution accuracy, computational time, and collocation distributions.
Further analyses are conducted on the ten-dimensional nonlinear elliptic benchmark.
We use empirical Wasserstein distances to assess how well each method matches and tracks its own residual targets
across training stages.
Experiments with multiple random seeds assess the stability of the results, while sensitivity analyses examine the effects of the number of transport integration steps and the background point ratio.
Finally, ablation studies comparing fixed and learnable interpolation paths investigate the role of path learning in terms of the solution error and the velocity field energy. The code will be released once the paper is accepted.
\subsection{Evaluation metrics and experimental settings}
Accuracy is measured using the relative $l_2$ error:
\begin{equation*}
e_q
=
\frac{\|q_{\theta}-q_{\mathrm{ref}}\|_2}
{\|q_{\mathrm{ref}}\|_2},
\end{equation*}
where $q_{\theta}$ and $q_{\mathrm{ref}}$ denote the vectors
of predicted and reference values.

Collocation distributions are estimated using normalized histograms
with $40$ equal-width bins. We compare the distributions after the
first and final sampling updates.
To quantify sampling concentration in a region $\mathcal R$,
let $\{z_{m,s}^{(i)}\}_{i=1}^{N_{m,s}}$ denote the saved point set
for method $m$ after update $s$.
For both LIFS variants, this set contains only the moving points
and excludes the uniformly refreshed background points.
The percentage of points in $\mathcal R$ is defined as
\begin{equation*}
P_{m,s}(\mathcal R)
=
\frac{100}{N_{m,s}}
\sum_{i=1}^{N_{m,s}}
\mathbf{1}_{\mathcal R}\!\left(z_{m,s}^{(i)}\right).
\end{equation*}
The diagnostic regions and their selection criteria are specified
in the corresponding numerical examples.

Table~\ref{tab:experimental_settings} summarizes the training
configurations, sampler training parameters, and transport settings
for each benchmark.
PINN training continues across stages, with a collocation update
between adjacent training stages.
For the Allen--Cahn problem, time-slab training is used,
and the same stagewise procedure is repeated within each slab.

For LIFS-B, three groups are used for all benchmarks except Allen--Cahn. For Allen--Cahn, two groups
are used, corresponding to the two adaptive sampling updates within each time slab.
The active group uses a movement coefficient of $1$, while the remaining points use $0.5$.
Previously fully advanced points outside the active group
are temporarily frozen with a coefficient of $0$
if they satisfy the residual or density criterion. All experiments are run on a single NVIDIA A100 GPU.

\begin{table}[htb!]
\centering
\caption{Experimental settings for the considered benchmark problems.}
\label{tab:experimental_settings}
\vspace{5pt}
\begingroup
\small
\renewcommand{\arraystretch}{1.2}
\setlength{\tabcolsep}{3pt}

\textbf{(a) PINN training settings}\par
\smallskip
\begin{adjustbox}{max width=\linewidth}
\begin{tabular}{@{}lccccc@{}}
\toprule
Case & \shortstack{Collocation\\points $N$}
& \shortstack{PINN training\\budget}
& Optimizer & \shortstack{Learning\\rate}
& \shortstack{Hidden\\layers} \\
\midrule
POCP
& $10000$ & $2000\times5$
& BFGS~\cite{nocedal2006numerical} & $1.0$ & $6\times25$ \\
LDC ($\mathrm{Re}=100$)
& $1000$ & $3000\times5$
& BFGS & $1.0$ & $5\times20$ \\
LDC ($\mathrm{Re}=400$)
& $3000$ & $3000\times5$
& BFGS & $1.0$ & $5\times32$ \\
LDC ($\mathrm{Re}=1000$)
& $5000$ & $3000\times5$
& BFGS & $1.0$ & $5\times64$ \\
10D elliptic
& $30000$ & $3000\times5$
& Adam~\cite{kingma2014adam} & $10^{-4}$ & $6\times64$ \\
\addlinespace[2pt]
Burgers
& $3000$
& \shortstack{$3000\times5$ Adam\\$+\,20\times20$ L-BFGS}
& Adam + L-BFGS~\cite{liu1989limited}
& $10^{-4}/1.0$ & $5\times20$ \\
\addlinespace[2pt]
Allen--Cahn
& $10000$
& \shortstack{$2000\times3\times10$ Adam\\$+\,8\times20\times10$ L-BFGS}
& Adam + L-BFGS
& $10^{-4}/1.0$ & $6\times128$ \\
\bottomrule
\end{tabular}
\end{adjustbox}\par

\vspace{10pt}
\textbf{(b) Sampler training and transport settings}\par
\smallskip
\begin{tabular*}{\linewidth}{@{\extracolsep{\fill}}lccccccccc@{}}
\toprule
Case & \shortstack{Velocity\\network}
& \shortstack{Path\\network}
& $\eta_v$ & $\eta_\phi$ & $M$ & $K_v$
& \shortstack{Updates\\$S$}
& \texttt{step} & $\rho_{\mathrm b}$ \\
\midrule
POCP
& $4\times64$ & $1\times64$ & $10^{-3}$ & $10^{-4}$
& $2048$ & $3$ & $4$ & $25$ & $20\%$ \\
LDC ($\mathrm{Re}=100$)
& $4\times64$ & $1\times64$ & $10^{-3}$ & $10^{-4}$
& $2048$ & $3$ & $4$ & $30$ & $20\%$ \\
LDC ($\mathrm{Re}=400$)
& $4\times64$ & $1\times64$ & $10^{-3}$ & $10^{-4}$
& $2048$ & $3$ & $4$ & $30$ & $20\%$ \\
LDC ($\mathrm{Re}=1000$)
& $4\times64$ & $1\times64$ & $10^{-3}$ & $10^{-4}$
& $2048$ & $3$ & $4$ & $25$ & $20\%$ \\
10D elliptic
& $4\times64$ & $1\times128$ & $10^{-3}$ & $10^{-4}$
& $2048$ & $3$ & $4$ & $30$ & $40\%$ \\
Burgers
& $4\times64$ & $1\times64$ & $10^{-3}$ & $10^{-4}$
& $1024$ & $3$ & $4$ & $20$ & $40\%$ \\
Allen--Cahn
& $4\times64$ & $1\times64$ & $10^{-3}$ & $10^{-4}$
& $2048$ & $3$ & $2$/slab & $20$ & $40\%$ \\
\bottomrule
\end{tabular*}\par

\smallskip
\begin{minipage}{\linewidth}
\footnotesize
\raggedright
POCP denotes parametric optimal control problem; LDC denotes lid-driven cavity.
Network sizes denote hidden depth $\times$ width.
All active sampler calls use $E=1000$, $K_v=3$,
$\lambda_{\mathrm{ab}}=10^{-3}$, and $\tanh$ velocity activation.
Here, \texttt{step} is the number of Euler steps and
$\Delta t=1/\texttt{step}$; $\rho_{\mathrm b}$ is the background fraction.
Allen--Cahn uses ten time slabs.
BFGS and L-BFGS budgets are nominal upper limits.
\end{minipage}
\endgroup
\end{table}

\subsection{Parametric PDE-constrained optimal control problem}
\label{subsec:optimal_control}

We first consider the parametric optimal control problem studied in~\cite{yin2024aonn,wang2024deep}. 
Let $x=(x_1,x_2)$ denote the spatial coordinate and $\xi=(\xi_1,\xi_2)$ the parameter vector, with
\begin{equation*}
    \Omega_p=[0.05,0.45]\times[0.5,2.5].
\end{equation*}
For each $\xi\in\Omega_p$, the spatial domain is
\begin{equation*}
    \Omega(\xi_1)
    =
    ([0,2]\times[0,1])
    \setminus \mathbb{B}((1.5,0.5),\xi_1),
\end{equation*}
where $\mathbb{B}((1.5,0.5),\xi_1)$ is the disk centered at $(1.5,0.5)$ with radius $\xi_1$. Thus, $\xi_1$ controls the size of the circular exclusion, while $\xi_2$ specifies the desired state in the right-hand part of the domain:
\begin{equation*}
    y_d(x,\xi)=
    \begin{cases}
        1, & x\in\Omega(\xi_1),\quad x_1\leq 1,\\
        \xi_2, & x\in\Omega(\xi_1),\quad x_1>1.
    \end{cases}
\end{equation*}

For each fixed $\xi$, we seek the state $y(x,\xi)$ and distributed control $u(x,\xi)$ that solve
\begin{equation}
    \min_{y(\cdot,\xi),\,u(\cdot,\xi)}
    J(y,u;\xi)
    =
    \frac{1}{2}
    \|y(\cdot,\xi)-y_d(\cdot,\xi)\|_{L^2(\Omega(\xi_1))}^{2}
    +
    \frac{\alpha}{2}
    \|u(\cdot,\xi)\|_{L^2(\Omega(\xi_1))}^{2},
    \label{eq:opt_control_objective}
\end{equation}
subject to
\begin{equation*}
    \begin{cases}
        -\Delta_x y(x,\xi)=u(x,\xi),
        & x\in\Omega(\xi_1),\\
        y(x,\xi)=1,
        & x\in\partial\Omega(\xi_1),\\
        u_a\leq u(x,\xi)\leq u_b,
        & \text{a.e. in }\Omega(\xi_1).
    \end{cases}
\end{equation*}
Here, $\Delta_x$ acts only on the spatial variables. We set $\alpha=0.001$, $u_a=0$, and $u_b=10$.

We use the first-order optimality conditions associated with~\eqref{eq:opt_control_objective} to construct the training residuals. Introducing the adjoint variable $p(x,\xi)$ gives the Karush--Kuhn--Tucker (KKT) system
\begin{equation}
    \begin{cases}
        -\Delta_x y(x,\xi)=u(x,\xi),
        & x\in\Omega(\xi_1),\\
        -\Delta_x p(x,\xi)=y(x,\xi)-y_d(x,\xi),
        & x\in\Omega(\xi_1),\\
        u(x,\xi)=
        \mathcal{P}_{[u_a,u_b]}
        \left(-\dfrac{p(x,\xi)}{\alpha}\right),
        & x\in\Omega(\xi_1),\\
        y(x,\xi)=1,\qquad p(x,\xi)=0,
        & x\in\partial\Omega(\xi_1).
    \end{cases}
\label{eq:opt_control_kkt}
\end{equation}
The projection
\begin{equation*}
    \mathcal{P}_{[u_a,u_b]}(z)
    =
    \min\{u_b,\max\{u_a,z\}\}
\end{equation*}
expresses the optimality condition for the box-constrained control.

We approximate the control, state, and adjoint fields using three separate fully connected neural networks:
\begin{equation*}
    \begin{aligned}
        u(x,\xi)&\approx u_{\theta_u}(x,\xi),\\
        y(x,\xi)&\approx 1+l(x,\xi)y_{\theta_y}(x,\xi),\\
        p(x,\xi)&\approx l(x,\xi)p_{\theta_p}(x,\xi),
    \end{aligned}
\end{equation*}
where
\begin{equation*}
    l(x,\xi)
    =
    x_1(2-x_1)x_2(1-x_2)
    \left[\xi_1^2-(x_1-1.5)^2-(x_2-0.5)^2\right].
\end{equation*}
Since $l$ vanishes on both the outer rectangular boundary and the circular boundary, the state and adjoint approximations satisfy their Dirichlet conditions exactly. The three networks are trained jointly by minimizing the interior residuals of~\eqref{eq:opt_control_kkt}.

Each network takes $(x_1,x_2,\xi_1,\xi_2)$ as input. Collocation points are placed in the four-dimensional joint spatial--parametric domain
\begin{equation*}
    \mathcal{D}
    =
    \left\{(x,\xi)\in\mathbb{R}^{4}:
    \xi\in\Omega_p,\;x\in\Omega(\xi_1)\right\}.
\end{equation*}
Reference optimal controls are obtained using the dolfin-adjoint solver, as in~\cite{wang2024deep}. 

\begin{table}[htb!]
\centering
\caption{Comparison of different methods on the parametric optimal control problem. The relative error is computed for the optimal control variable $u(x,\xi)$.}
\label{tab:optimal_control_comparison}
\vspace{5pt}
\begin{tabular}{lcc}
\toprule
Method & Relative $l_2$ error & Time (s) \\
\midrule
LIFS-F  & $\mathbf{5.65\times 10^{-2}}$ & 777.34 \\
LIFS-B  & $7.76\times 10^{-2}$ & 807.32 \\
Uniform & $6.37\times 10^{-1}$ & $\mathbf{659.23}$ \\
DAS     & $1.64\times 10^{-1}$ & 3195.70 \\
RAD     & $4.19\times 10^{-1}$ & 743.54 \\
FMS     & $7.19\times 10^{-1}$ & 725.59 \\
\bottomrule
\end{tabular}
\end{table}
For the optimal control problem, we examine the joint spatial–parametric region
\begin{equation*}
    \mathcal R
    =
    \bigl\{(x,\xi)\in\mathcal D:
    |x_1-1|\leq 0.15,\ \xi_2\geq 2
    \bigr\}.
\end{equation*}
The spatial band surrounds the desired-state interface at \(x_1=1\), while the parameter condition selects the upper quarter of the \(\xi_2\) range, where the desired-state contrast is larger. The regional fraction counts points satisfying both conditions simultaneously.

\begin{figure}[htb!]
  \centering
  \includegraphics[width=0.4\textwidth]{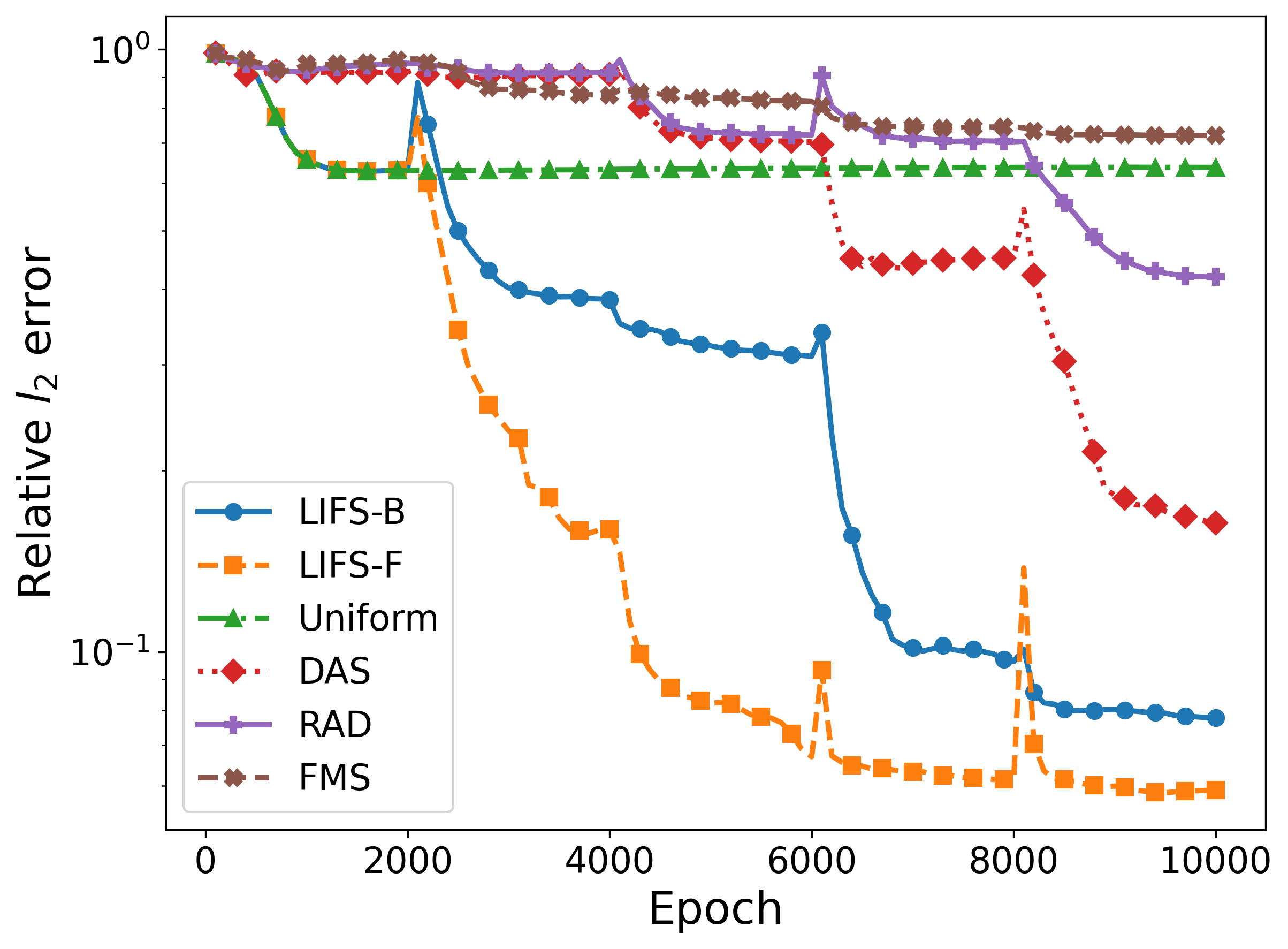}
  \caption{Training history of the relative $l_2$ error for the parametric optimal control problem.}
  \label{fig:opt_error_history}
\end{figure}

The results in Table~\ref{tab:optimal_control_comparison} shows the relative $l_2$ error and runtime of different methods to solve the optimal control problem. Figure~\ref{fig:opt_error_history} shows the error curves of the mentioned six methods. Overall, the LIFS-F method has the lowest relative error and converges the fastest. Moreover, both LIFS-F and LIFS-B converge to a relatively low error after the first adaptive sampling stage. DAS and RAD exhibit slow convergence in the early stages, showing noticeable improvement only after the final sampling stage. FMS and uniform sampling strategy are hard to converge. For the time usage, DAS has the longest runtime. The remaining methods have comparable runtimes, while LIFS methods reach a great balance between runtime and the final relative $l_2$ error. 

\begin{figure}[htb!]
  \centering
  \subfloat[Marginal distributions of updated LIFS points.\label{fig:optimal_sampling_distributions}]{%
    \begin{minipage}[t]{0.48\textwidth}
    \centering
    \includegraphics[width=\linewidth]{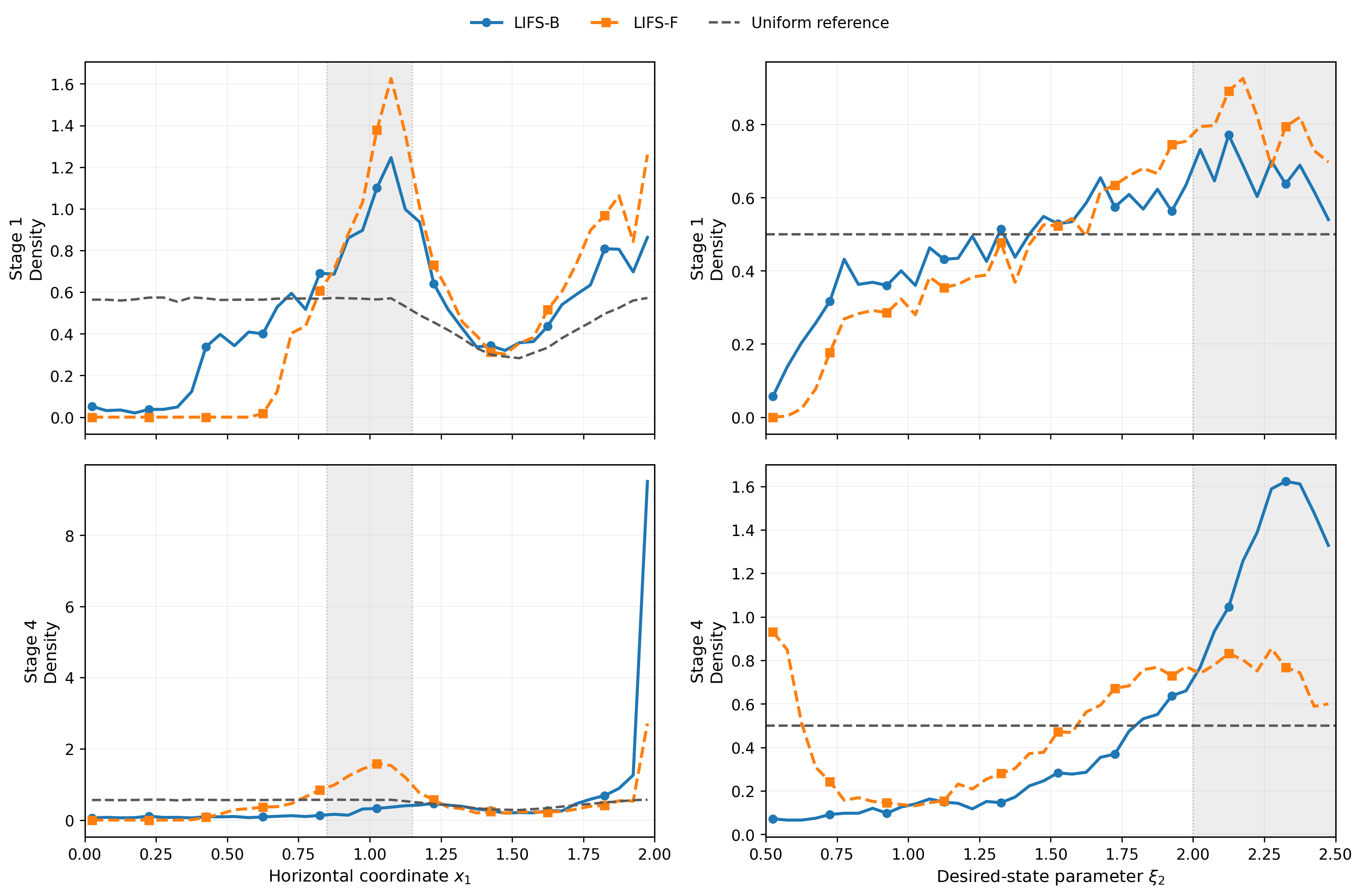}
    \end{minipage}%
  }
  \hfill
  \subfloat[Fraction of updated points in the region of interest.\label{fig:optimal_interface_region_fraction}]{%
    \begin{minipage}[t]{0.48\textwidth}
    \centering
    \includegraphics[width=\linewidth]{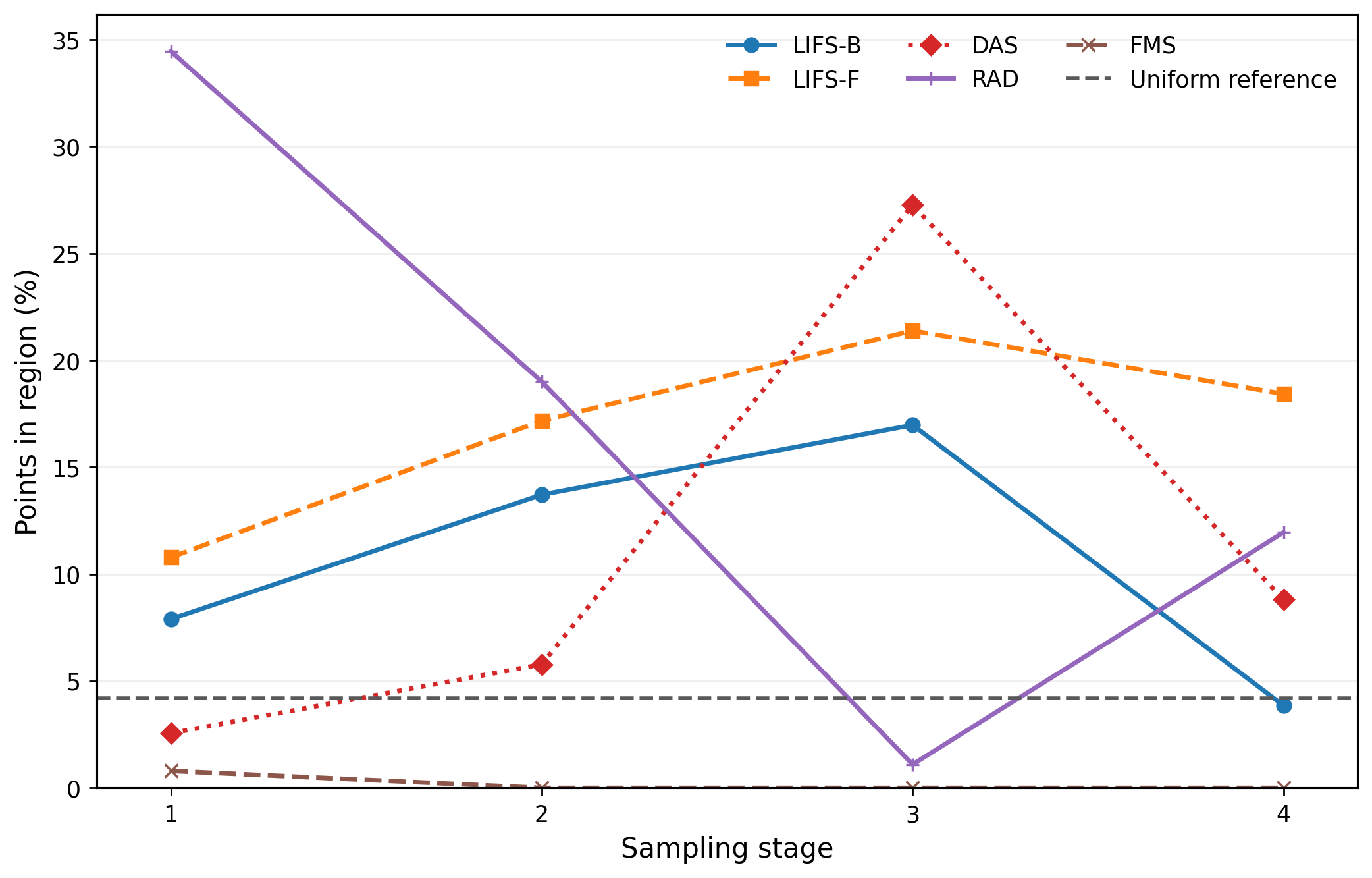}
    \end{minipage}%
  }
  \caption{Adaptive sampling distributions and regional point fractions for the
  parametric optimal control problem. The region of interest is defined by
  \(\lvert x_1-1\rvert\le0.15\) and \(\xi_2\ge2\).}
  \label{fig:optimal_sampling_diagnostics}
\end{figure}

Figure~\ref{fig:optimal_sampling_distributions} illustrates the redistribution of LIFS points in the spatial and parameter directions. LIFS-F retains concentration near the desired state interface, whereas LIFS-B develops a stronger concentration near the right boundary at the final stage. Figure~\ref{fig:optimal_interface_region_fraction} further shows that LIFS-F maintains a point fraction above the uniform reference in the selected interface region throughout the updates. RAD and DAS exhibit larger variations across stages, while FMS allocates few points to this region. This indicates that continuous transmission helps to more steadily move the distribution of points to the important areas. Resampling and adding more points will make this process relatively unstable or difficult.

\begin{figure}[htb!]
  \centering
  \includegraphics[width=\textwidth]{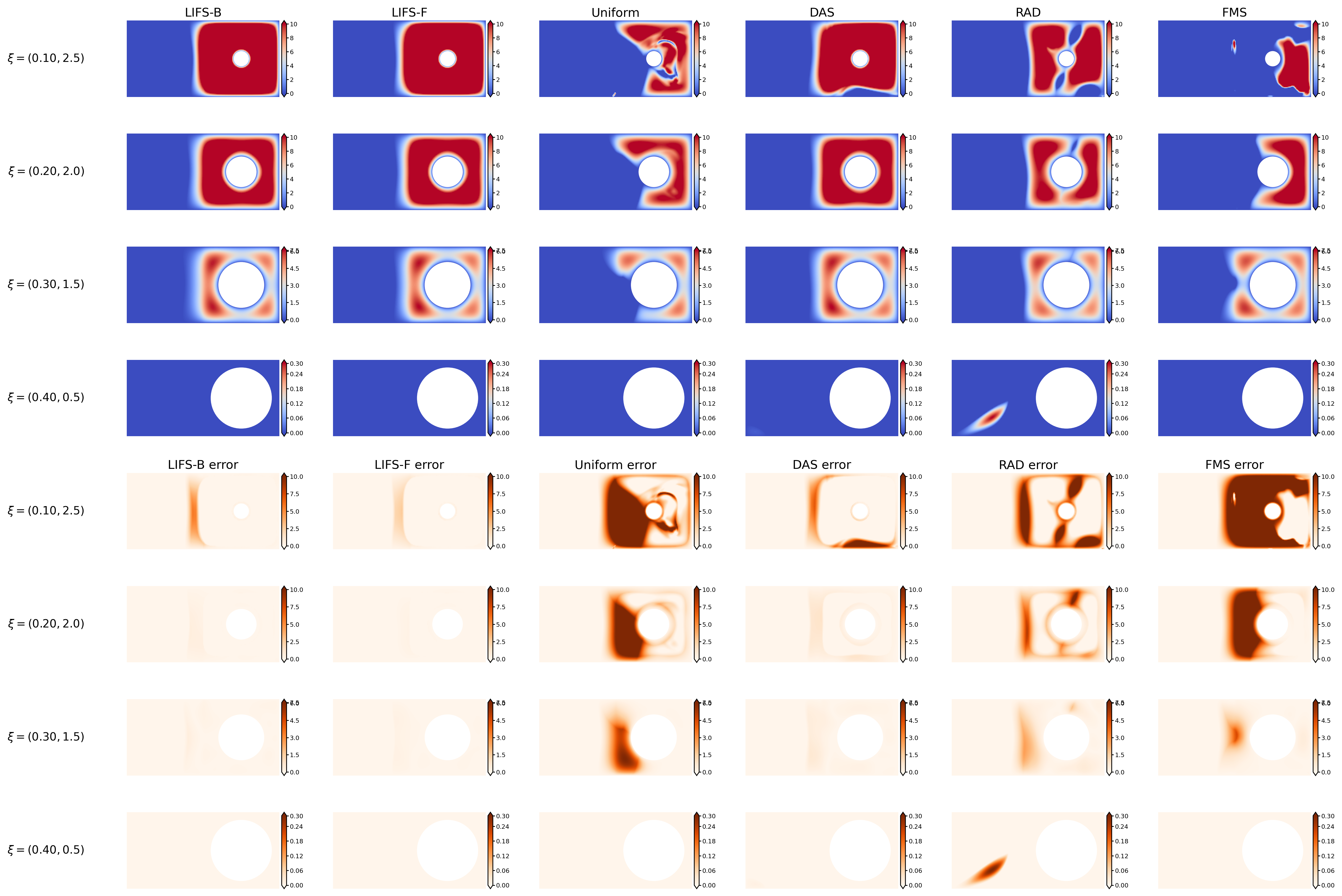}
  \caption{Predicted optimal control maps and absolute error maps under different parameter settings.}
  \label{fig:opt_heatmap}
\end{figure}

\begin{figure}[htb!]
  \centering
  \includegraphics[width=0.8\textwidth]{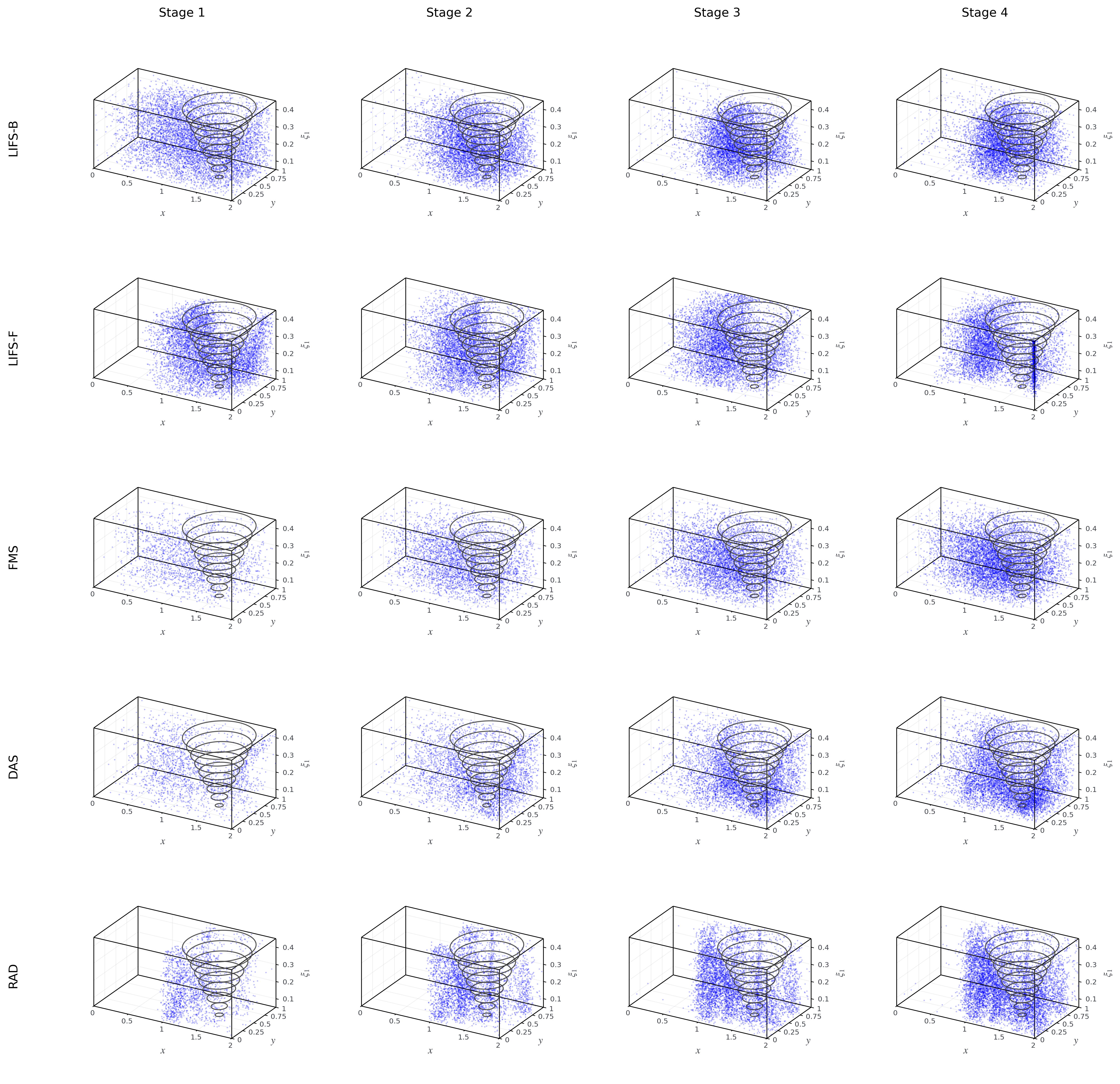}
  \caption{Sampling distributions projected onto the $(x,y,\xi_1)$ coordinates at four adaptive sampling stages for the parametric optimal control problem.}
  \label{fig:opt_sampling_compare}
\end{figure}

Figure~\ref{fig:opt_heatmap} compares the predicted solutions and absolute errors for different parameter values. LIFS-F and LIFS-B methods provide the most accurate predictions among all parameters. DAS exhibits larger errors at $\xi=(0.10,2.5)$, while gives accurate predictions for the other settings. RAD, FMS and uniform sampling strategy fail to solve the optimal control problem at all parameter values. Figure~\ref{fig:opt_sampling_compare} shows the collocation
point distributions projected onto the $(x,y,\xi_1)$ coordinates
over four adaptive sampling stages. The circular outlines
represent the obstacle boundaries for different values of
the geometric parameter $\xi_1$.
Both LIFS methods exhibit local refinement near the obstacle
and in the right-hand portion of the spatial domain from
the early stages. Their distributions continue to adjust
through subsequent sampling updates, maintaining pronounced
local concentration at later stages.
FMS also exhibits some local refinement, but its projected
point cloud remains comparatively dispersed.
DAS and RAD likewise form localized clusters, with different
spatial distributions across stages.
These observations illustrate the ability of LIFS to
transport existing collocation points toward regions
requiring finer resolution. The local refinement observed
for LIFS is consistent with the lower relative $l_2$ errors
reported in Fig.~\ref{fig:opt_error_history}.

\subsection{Lid-driven cavity flow}
\label{subsec:ldc}
We next consider the two-dimensional lid-driven cavity flow~\cite{bruneau20062d}. The computational domain is
\[
\Omega = [0,1]^2, \qquad \partial\Omega = \Gamma_1 \cup \Gamma_2,
\]
where $\Gamma_1=\{(x,1):x\in[0,1]\}$ is the moving top wall and $\Gamma_2=\partial\Omega\setminus\Gamma_1$ contains the three stationary walls. The velocity $\mathbf{u}=(u,v)$ and pressure $p$ satisfy the steady incompressible Navier--Stokes equations
\begin{equation*}
\begin{cases}
(\mathbf{u}\cdot\nabla)\mathbf{u} + \nabla p
= \dfrac{1}{\mathrm{Re}}\Delta \mathbf{u},
& \text{in } \Omega,\\[6pt]
\nabla\cdot \mathbf{u} = 0,
& \text{in } \Omega,
\end{cases}
\end{equation*}
with no-slip conditions on the stationary walls and a unit horizontal velocity on the lid:
\begin{equation*}
\mathbf{u}(x,y)=
\begin{cases}
(1,0), & \text{on } \Gamma_1,\\
(0,0), & \text{on } \Gamma_2.
\end{cases}
\end{equation*}
Here, $\mathrm{Re}$ represents the Reynolds number. We consider $\mathrm{Re}=100,400,1000$. Reference fields are computed with FEniCS~\cite{logg2012automated,alnaes2015fenics}. For the lid-driven cavity problem at $\mathrm{Re}=1000$, we examine a fixed region close to the moving lid:
\begin{equation*}
    \mathcal R
    =
    \{(x,y)\in[0,1]^2:
      0.1\le x\le0.9,\ y\ge0.9\}.
\end{equation*}

\begin{table}[htb!]
\centering
\caption{Comparison of relative errors and computational times for the
lid-driven cavity problem.}
\label{tab:ldc_compare}
\vspace{5pt}
\small
\renewcommand{\arraystretch}{1.08}
\setlength{\tabcolsep}{4pt}

\begin{adjustbox}{max width=0.92\linewidth}
\begin{tabular}{@{}lcccccc@{}}
\toprule
\multirow{2}{*}{Method}
& \multicolumn{2}{c}{$\mathrm{Re}=100$}
& \multicolumn{2}{c}{$\mathrm{Re}=400$}
& \multicolumn{2}{c}{$\mathrm{Re}=1000$} \\
\cmidrule(lr){2-3}
\cmidrule(lr){4-5}
\cmidrule(lr){6-7}
& Relative $l_2$ error & Time (s)
& Relative $l_2$ error & Time (s)
& Relative $l_2$ error & Time (s) \\
\midrule
LIFS-B
& $1.94\times10^{-2}$ & 977.42
& $\mathbf{1.34\times10^{-2}}$ & 1064.31
& $\mathbf{2.14\times10^{-2}}$ & 1631.58 \\

LIFS-F
& $\mathbf{1.20\times10^{-2}}$ & 956.27
& $3.33\times10^{-2}$ & 1035.76
& $2.42\times10^{-2}$ & 1605.44 \\

Uniform
& $1.64\times10^{-1}$ & $\mathbf{812.63}$
& $2.92\times10^{-1}$ & $\mathbf{864.18}$
& $8.27\times10^{-1}$ & $\mathbf{1295.39}$ \\

DAS
& $8.94\times10^{-2}$ & 1541.85
& $2.09\times10^{-1}$ & 4961.72
& $7.78\times10^{-1}$ & 3653.26 \\

RAD
& $6.17\times10^{-2}$ & 819.54
& $6.78\times10^{-2}$ & 893.37
& $1.57\times10^{-1}$ & 1589.61 \\

FMS
& $3.53\times10^{-1}$ & 895.46
& $5.95\times10^{-1}$ & 974.29
& $9.25\times10^{-1}$ & 1316.83 \\
\bottomrule
\end{tabular}
\end{adjustbox}

\end{table}

\begin{figure}[htb!]
  \centering
  \subfloat[Marginal distributions of updated LIFS points.\label{fig:ldc_sampling_distributions}]{%
    \begin{minipage}[t]{0.48\textwidth}
    \centering
    \includegraphics[width=\linewidth]{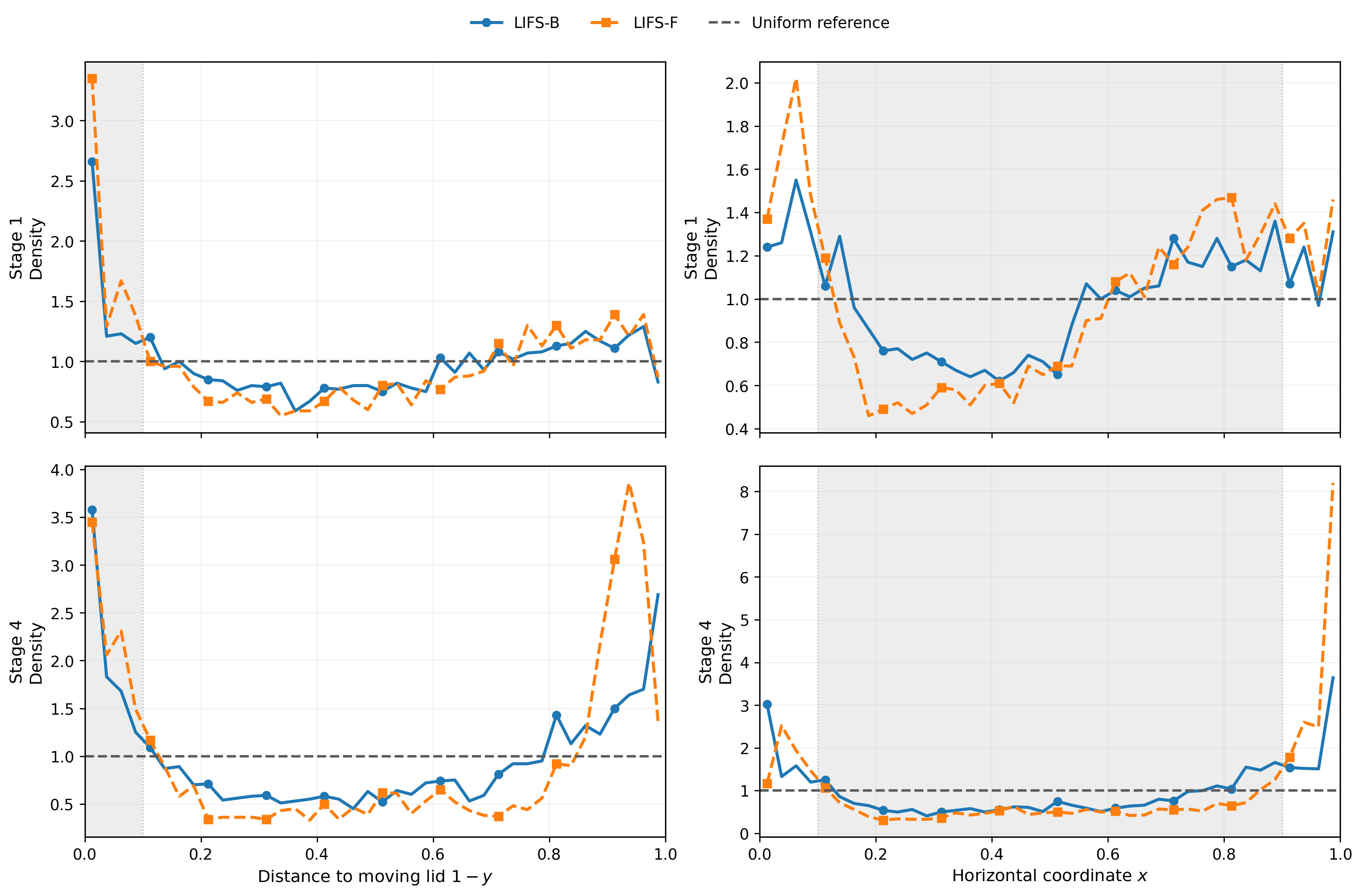}
    \end{minipage}%
  }
  \hfill
  \subfloat[Fraction of updated points in the lid shear region.\label{fig:ldc_lid_shear_region_fraction}]{%
    \begin{minipage}[t]{0.48\textwidth}
    \centering
    \includegraphics[width=\linewidth]{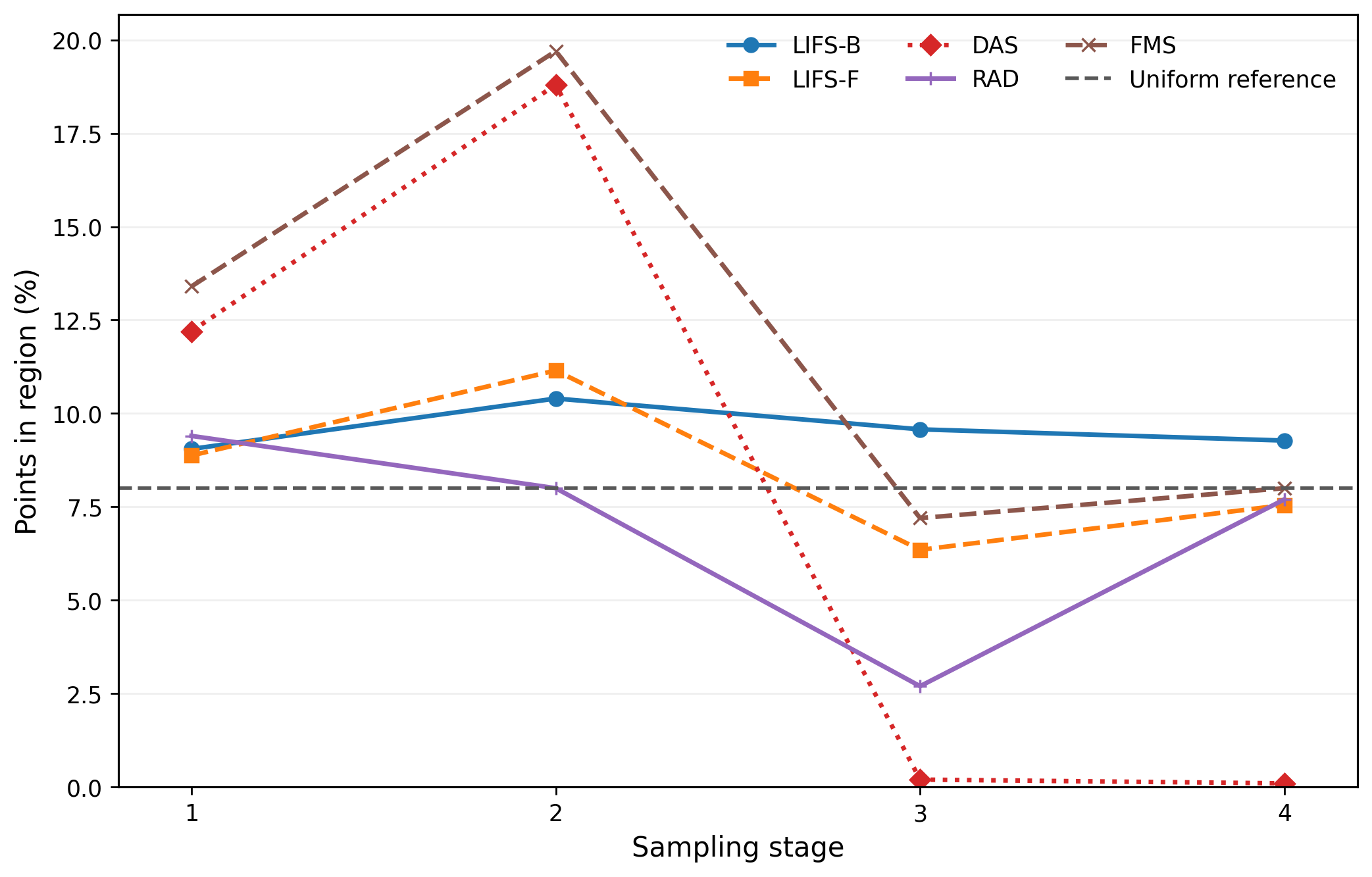}
    \end{minipage}%
  }
  \caption{Adaptive sampling distributions and regional point fractions for the
  lid-driven cavity problem at \(\mathrm{Re}=1000\). The region of interest is
  defined by \(0.1\le x\le0.9\) and \(y\ge0.9\).}
  \label{fig:ldc_sampling_diagnostics}
\end{figure}

Table~\ref{tab:ldc_compare} shows the relative errors and runtime of different methods for 
$\mathrm{Re}=100,400,1000$ circumstances. As the Reynolds number increases, sharper velocity variations near the cavity walls and corners make the problem more challenging. LIFS methods gain the lowest error for all three parameters, which means our methods can capture the difficult part of this problem. RAD also learns that the structure of the problem when $\mathrm{Re}=100,400$. However, when $\mathrm{Re}=1000$, the prediction error becomes much larger. DAS, FMS and uniform sampling strategy show some ability to learn the solution at $\mathrm{Re}=100$, but struggle to predict the corresponding solutions at higher Reynolds numbers.

We can learn the points redistribution process of the LIFS variants from Fig.\ref{fig:ldc_sampling_distributions}. Both methods exhibit higher sampling densities near the walls than in the central region, with more near wall concentration after the fourth update. In particular, LIFS-F shows stronger concentration near the bottom and right walls, whereas LIFS-B exhibits more gradual variations in sampling density. Figure~\ref{fig:ldc_lid_shear_region_fraction} compares the fractions of collocation points allocated to the lid shear region by different methods over four sampling stages. The fraction for LIFS-B remains above the uniform sampling baseline throughout, with relatively small fluctuations across stages, indicating a continuous sampling emphasis on this region. LIFS-F exhibits relatively high fractions in the first two stages, followed by lower values in the third and fourth stages. Both DAS and FMS show strong sampling concentration in the first two stages, followed by a decline in the later stages. RAD also exhibits a substantial decrease in the third stage, followed by a partial recovery. In comparison, LIFS-B maintains a more stable allocation of collocation points to the lid shear region.

\begin{figure}[htb!]
\centering
\subfloat[$\mathrm{Re}=100$\label{fig:ldc_heatmap_re100}]{%
  \begin{minipage}[t]{0.98\textwidth}
\centering
\includegraphics[width=\linewidth]{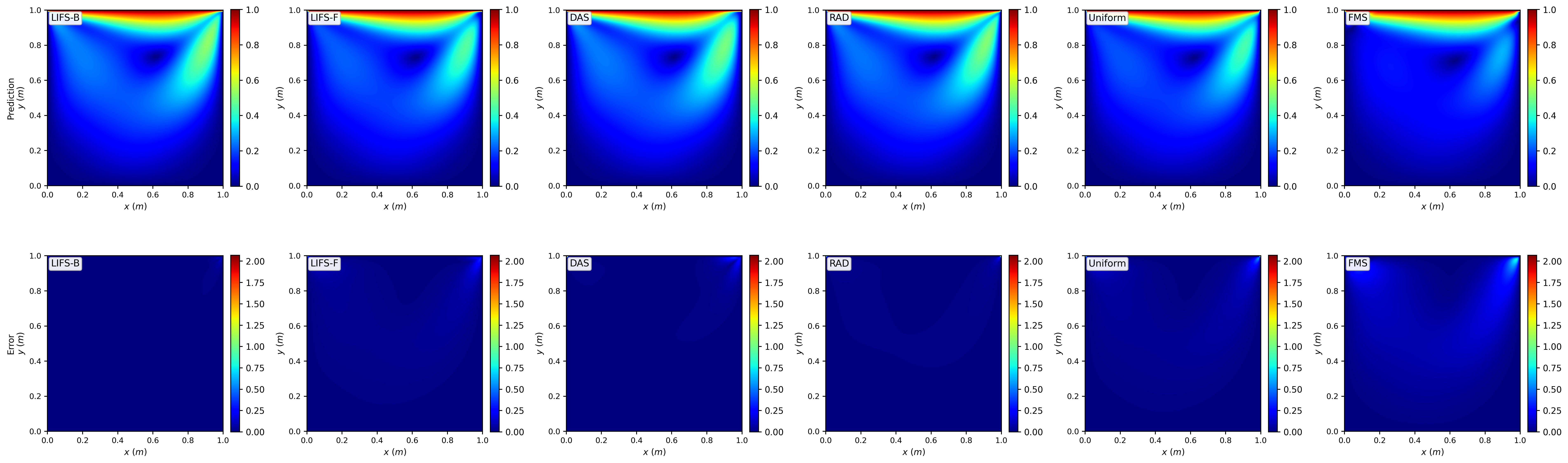}
  \end{minipage}%
}

\vspace{0.35em}

\subfloat[$\mathrm{Re}=400$\label{fig:ldc_heatmap_re400}]{%
  \begin{minipage}[t]{0.98\textwidth}
\centering
\includegraphics[width=\linewidth]{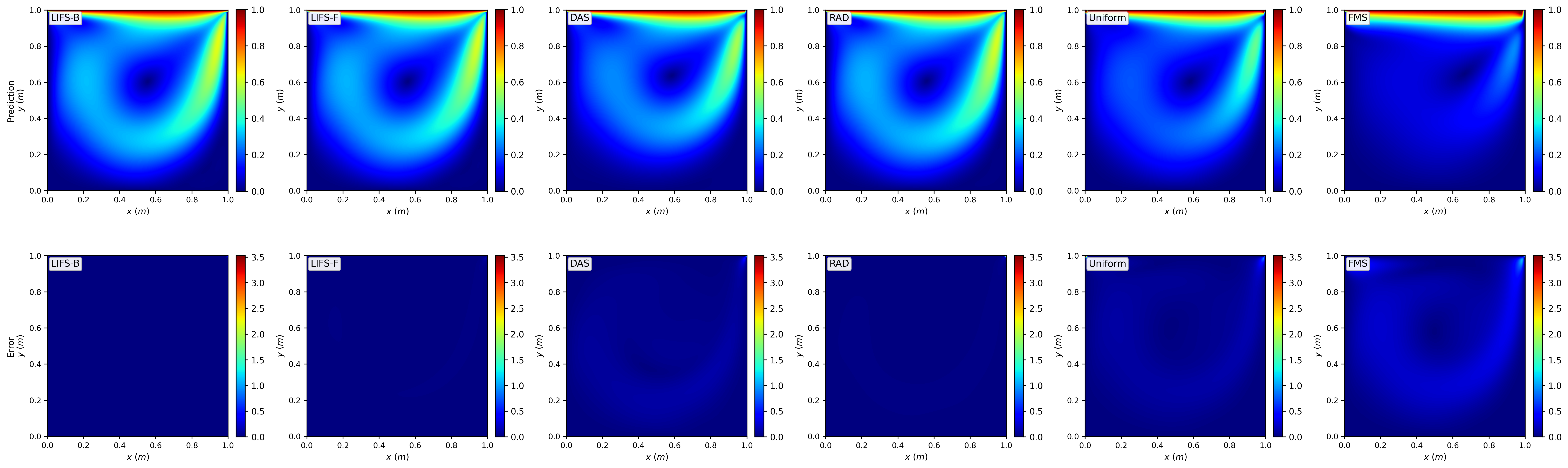}
  \end{minipage}%
}

\vspace{0.35em}

\subfloat[$\mathrm{Re}=1000$\label{fig:ldc_heatmap_re1000}]{%
  \begin{minipage}[t]{0.98\textwidth}
\centering
\includegraphics[width=\linewidth]{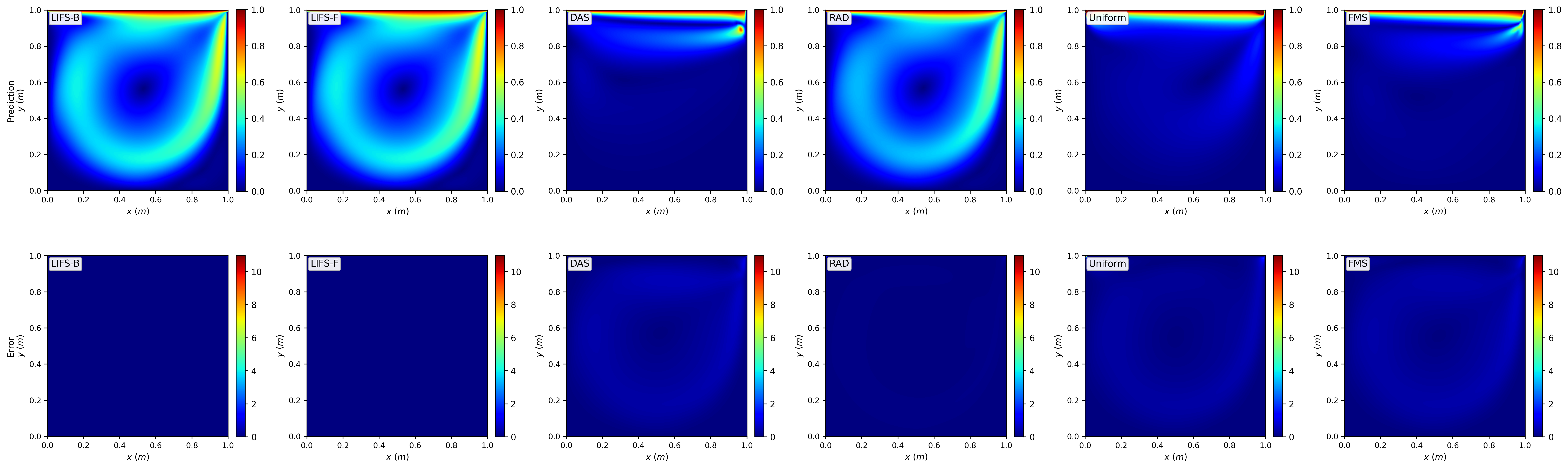}
  \end{minipage}%
}

\caption{Predicted velocity magnitudes and absolute errors of $|\mathbf{u}|=\sqrt{u^2+v^2}$ for the lid-driven cavity flow at different Reynolds numbers.}
\label{fig:ldc_heatmap_all}
\end{figure}

Figure~\ref{fig:ldc_heatmap_all} shows the predicted velocity field and absolute errors for all methods and Reynolds numbers. This plots agree with the final relative error results shown above. The LIFS methods can learn the overall structure of the field well. Other methods all capture the overall structure of the velocity field at $\mathrm{Re}=100$. At $\mathrm{Re}=400$, the flow structures predicted by FMS and uniform sampling strategy become less distinct. DAS, FMS, and uniform sampling strategy fail to recover the corresponding flow structures at $\mathrm{Re}=1000$, while RAD also shows some deviations. 

\begin{figure}[htb!]
\centering

\subfloat[$\mathrm{Re}=100$: Ghia comparison\label{fig:ldc_ghia_re100}]{%
  \begin{minipage}[t]{0.47\textwidth}
\centering
\includegraphics[width=\linewidth]{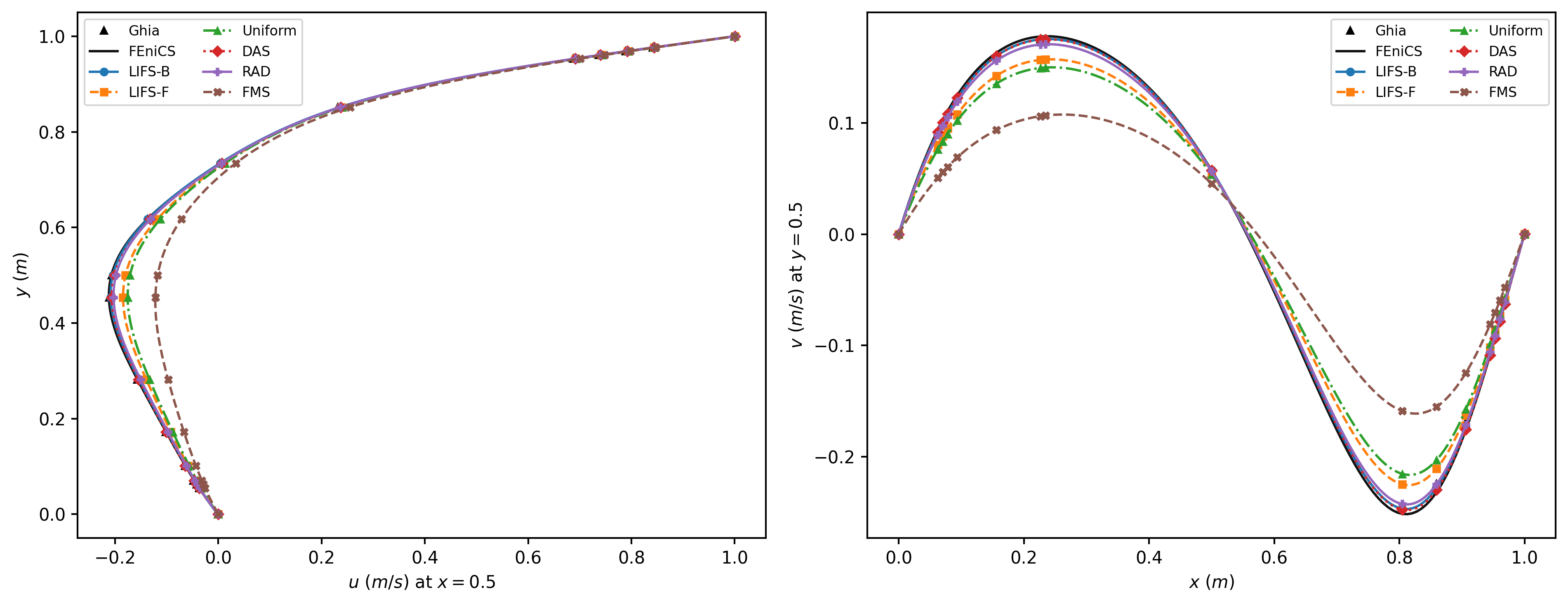}
  \end{minipage}%
}
\hfill
\subfloat[$\mathrm{Re}=100$: absolute error\label{fig:ldc_ghia_error_re100}]{%
  \begin{minipage}[t]{0.47\textwidth}
\centering
\includegraphics[width=\linewidth]{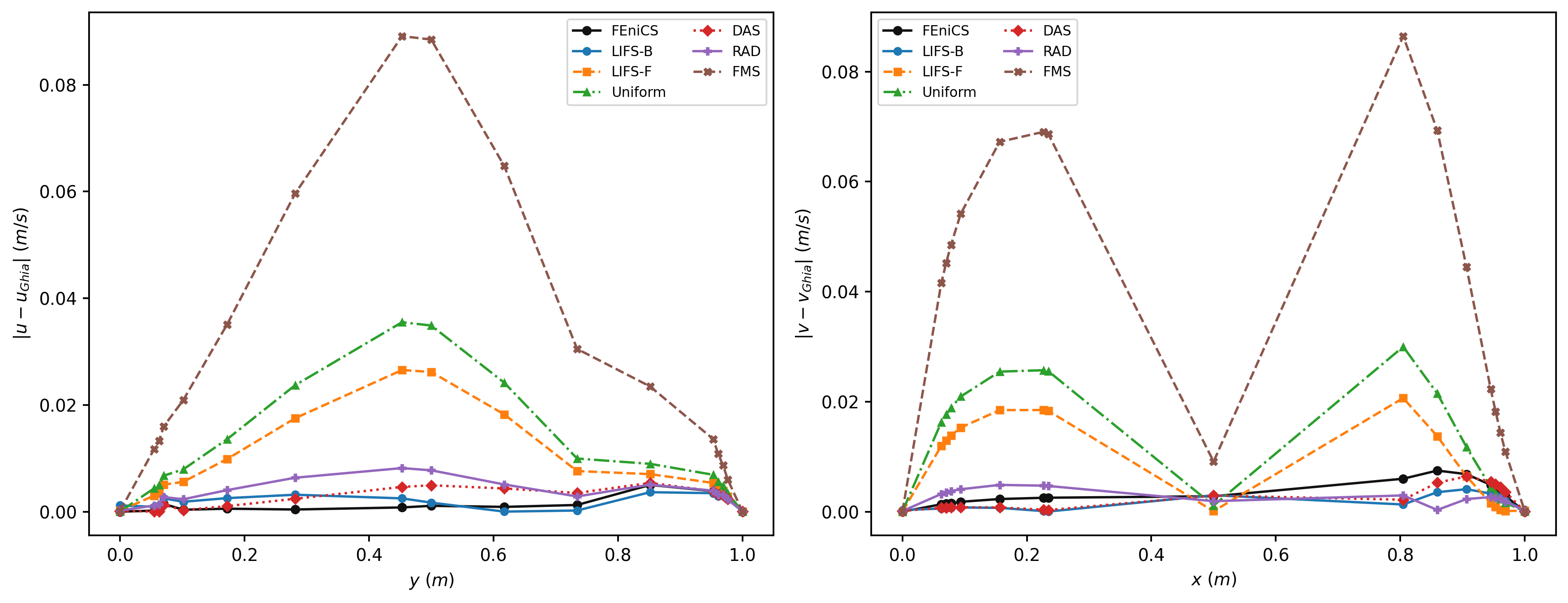}
  \end{minipage}%
}

\vspace{0.5em}

\subfloat[$\mathrm{Re}=400$: Ghia comparison\label{fig:ldc_ghia_re400}]{%
  \begin{minipage}[t]{0.47\textwidth}
\centering
\includegraphics[width=\linewidth]{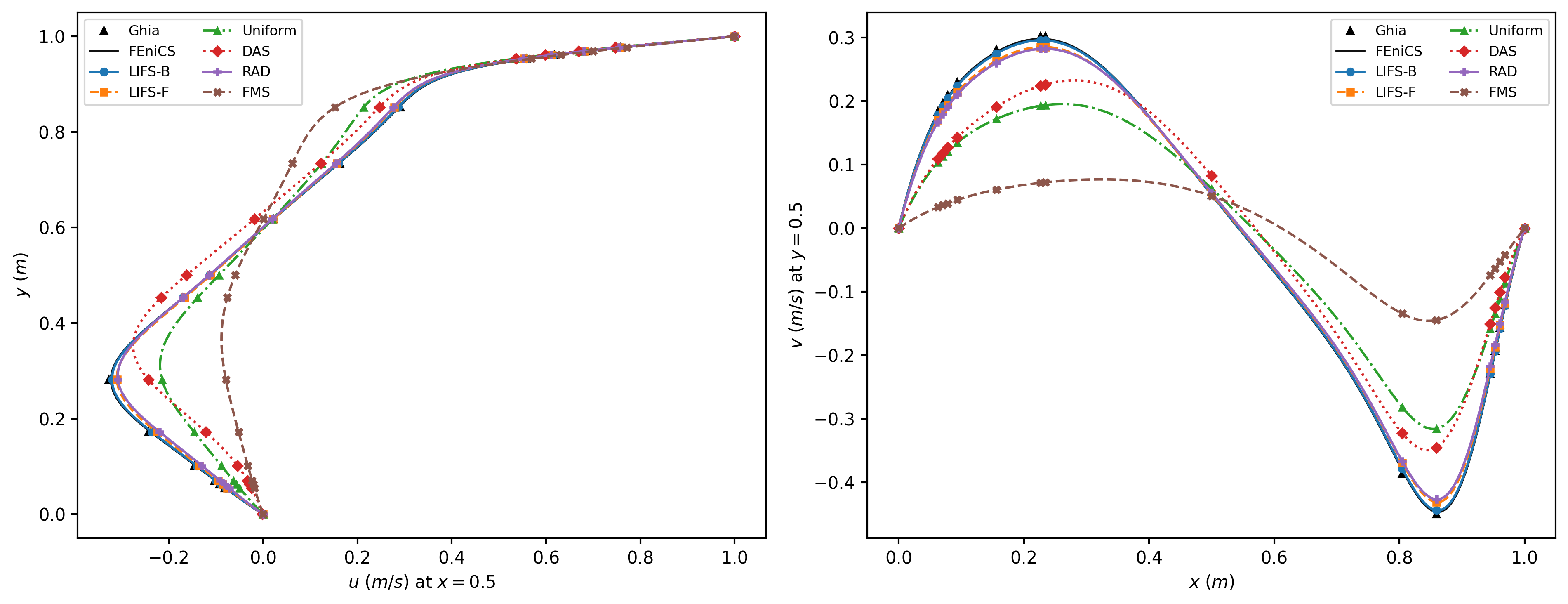}
  \end{minipage}%
}
\hfill
\subfloat[$\mathrm{Re}=400$: absolute error\label{fig:ldc_ghia_error_re400}]{%
  \begin{minipage}[t]{0.47\textwidth}
\centering
\includegraphics[width=\linewidth]{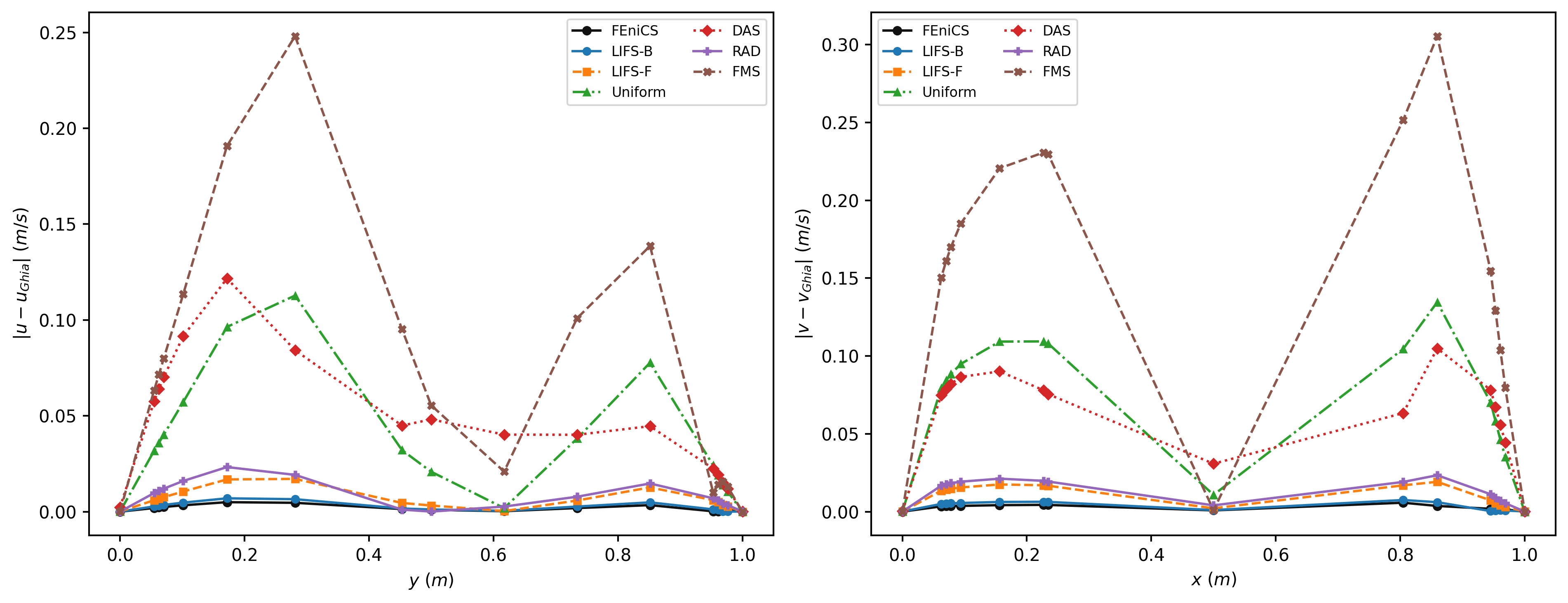}
  \end{minipage}%
}

\vspace{0.5em}

\subfloat[$\mathrm{Re}=1000$: Ghia comparison\label{fig:ldc_ghia_re1000}]{%
  \begin{minipage}[t]{0.47\textwidth}
\centering
\includegraphics[width=\linewidth]{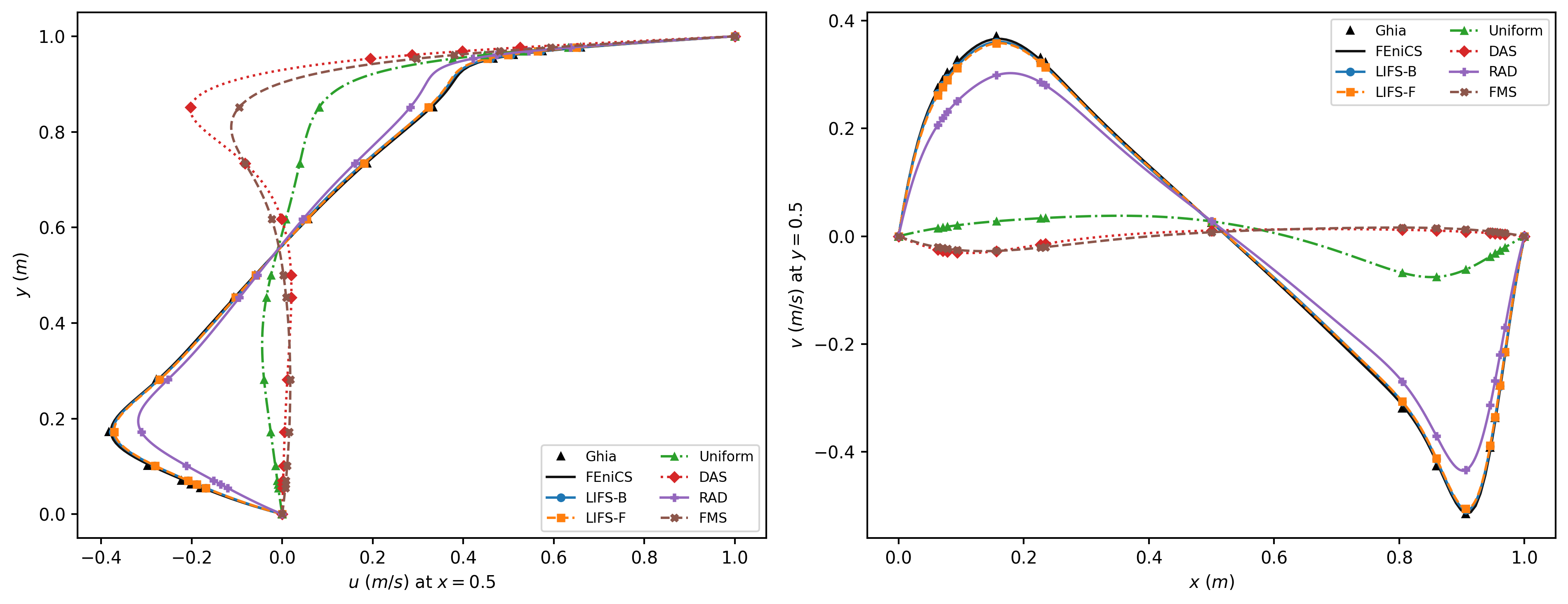}
  \end{minipage}%
}
\hfill
\subfloat[$\mathrm{Re}=1000$: absolute error\label{fig:ldc_ghia_error_re1000}]{%
  \begin{minipage}[t]{0.47\textwidth}
\centering
\includegraphics[width=\linewidth]{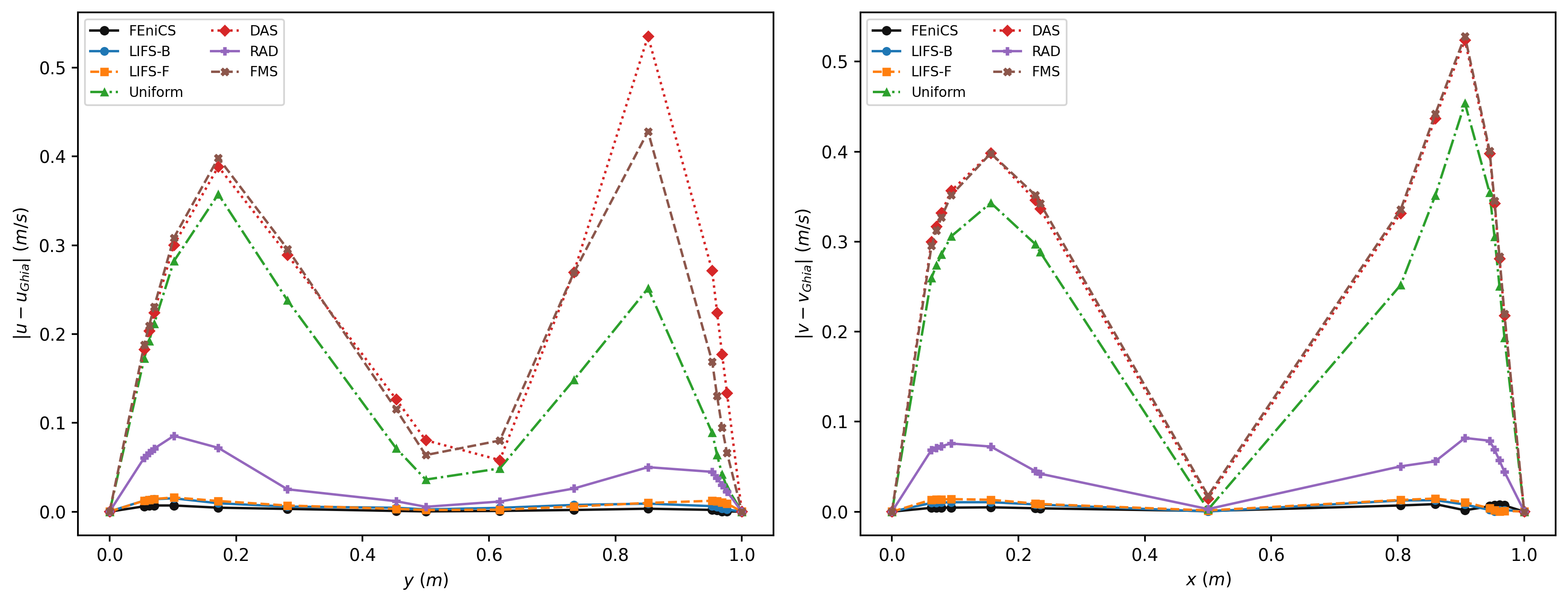}
  \end{minipage}%
}

\caption{Mid-span velocity profile comparisons with the Ghia benchmark and the corresponding absolute errors.}
\label{fig:ldc_ghia_error_all}
\end{figure}

As shown in Fig.\ref{fig:ldc_ghia_error_all}, we compare the mentioned methods with the ghia centerline velocity profiles and reference solutions\cite{ghia1982high}, and we plot the absolute errors on the right side. At $\mathrm{Re}=100$, all methods capture the overall shape of the velocity profiles. As the Reynolds number increases, the prediction errors of DAS, FMS, and uniform sampling strategy become more pronounced. As for $\mathrm{Re}=1000$, these methods are hard to accurately capture the velocity peaks and troughs, while RAD still reproduces the main trends but exhibits some deviations. In contrast, both LIFS variants agree well with the benchmark data at all three Reynolds numbers. Their absolute errors are notably lower than those of the other sampling methods, particularly at higher Reynolds numbers. 

\begin{figure}[htb!]
\centering
\includegraphics[width=0.8\textwidth]{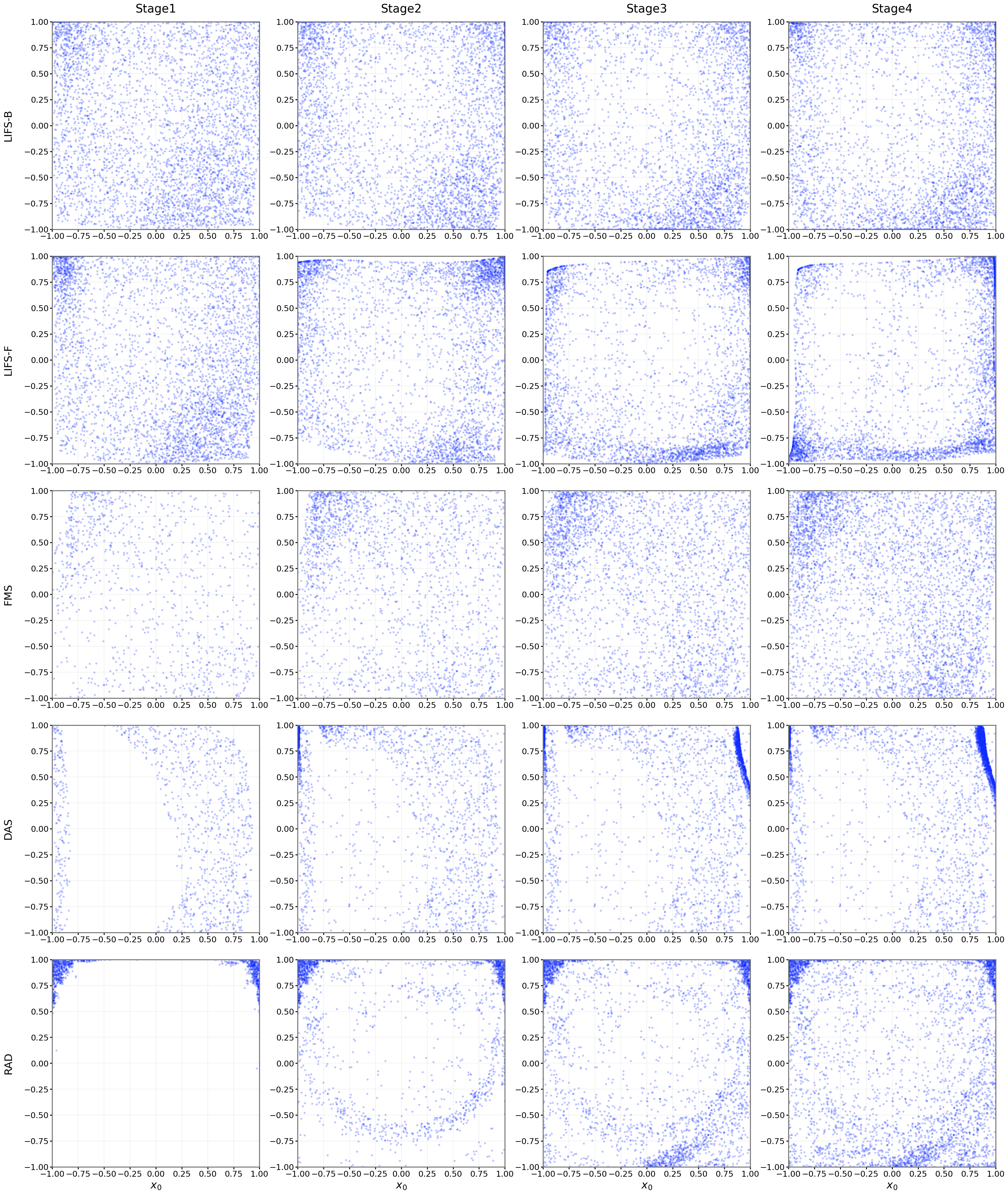}
\caption{Samples at each adaptive stage for $\mathrm{Re}=1000$.}
\label{fig:ldc_sampling}
\end{figure}

Figure~\ref{fig:ldc_sampling} shows the collocation point distributions of different methods over four adaptive sampling stages at $\mathrm{Re}=1000$. As sampling progresses, both LIFS variants increasingly concentrate points near the walls and corners. LIFS-B retains more interior points, whereas LIFS-F exhibits stronger near wall concentration in the later stages. In comparison, FMS and DAS exhibit more scattered point distributions, with sparse sampling in some regions. RAD initially concentrates points near the two upper corners and gradually increases coverage of the interior and lower regions in later stages. Through persistent transport guided by learnable paths, LIFS methods progressively refines sampling near the walls. These observations suggest that LIFS methods consider both high residual regions and the overall sampling distribution, continually moving collocation points toward regions requiring refinement.

\subsection{Ten-dimensional nonlinear elliptic benchmark}
\label{subsec:hd_nonlinear}
We next study a nonlinear elliptic equation in $d=10$ dimensions. Let $\Omega=[-1,1]^d$. The governing equation is
\begin{equation*}
-\Delta u(\mathbf{x}) + u(\mathbf{x}) - u(\mathbf{x})^{3} = f(\mathbf{x}),
\qquad \mathbf{x}\in\Omega,
\end{equation*}
with the Dirichlet boundary condition prescribed by the exact solution:
\begin{equation*}
u(\mathbf{x}) = u_{\mathrm{ex}}(\mathbf{x})\quad \text{on }\partial\Omega.
\end{equation*}
The forcing term $f$ is obtained by substituting the manufactured solution
\begin{equation*}
u_{\mathrm{ex}}(\mathbf{x}) = \exp\!\left(-10\|\mathbf{x}\|_2^2\right),
\qquad 
\|\mathbf{x}\|_2^2=\sum_{i=1}^{d} x_i^2.
\end{equation*}
into the differential equation. This Gaussian solution is strongly localized near the origin. We evaluate the relative $l_2$ error on a tensor grid in $[-0.1,0.1]^{10}$. Three quadrature nodes are used in each coordinate, giving $3^{10}=59{,}049$ test points.

For this problem, the exact solution \(u(x)=\exp(-10\|x\|_2^2)\) is sharply localized near the origin. We therefore use the fixed central ball
\begin{equation*}
    \mathcal R
    =
    \{x\in[-1,1]^{10}:\|x\|_2<1\}
\end{equation*}
as a geometric diagnostic of central sample allocation. This region
contains the localized solution structure and is broader than the local
error evaluation domain \([-0.1,0.1]^{10}\). 
\begin{table}[htbp]
\centering
\caption{Comparison of local relative errors and computational times for different methods on the ten-dimensional nonlinear elliptic benchmark.}
\label{tab:nonlinear_d10_results}
\vspace{5pt}
\renewcommand{\arraystretch}{1.15}
\setlength{\tabcolsep}{10pt}
\begin{tabular}{lcc}
\toprule
\multicolumn{1}{c}{Method} & \multicolumn{2}{c}{$d=10$} \\
\cmidrule(lr){2-3}
& Relative $l_2$ error & Time (s) \\
\midrule
LIFS-B & $\mathbf{7.34 \times 10^{-3}}$ & 1072.34 \\
LIFS-F & $2.66 \times 10^{-2}$ & 1074.62 \\
FMS    & $7.95 \times 10^{-1}$ & 1042.51 \\
Uniform & $1.00 \times 10^{0}$ & $\mathbf{1026.73}$ \\
DAS    & $7.73 \times 10^{-2}$ & 14451.02 \\
RAD    & $9.98 \times 10^{-1}$ & 1034.46 \\
\bottomrule
\end{tabular}
\end{table}

\begin{figure}[htb!]
  \centering
  \includegraphics[width=0.4\textwidth]{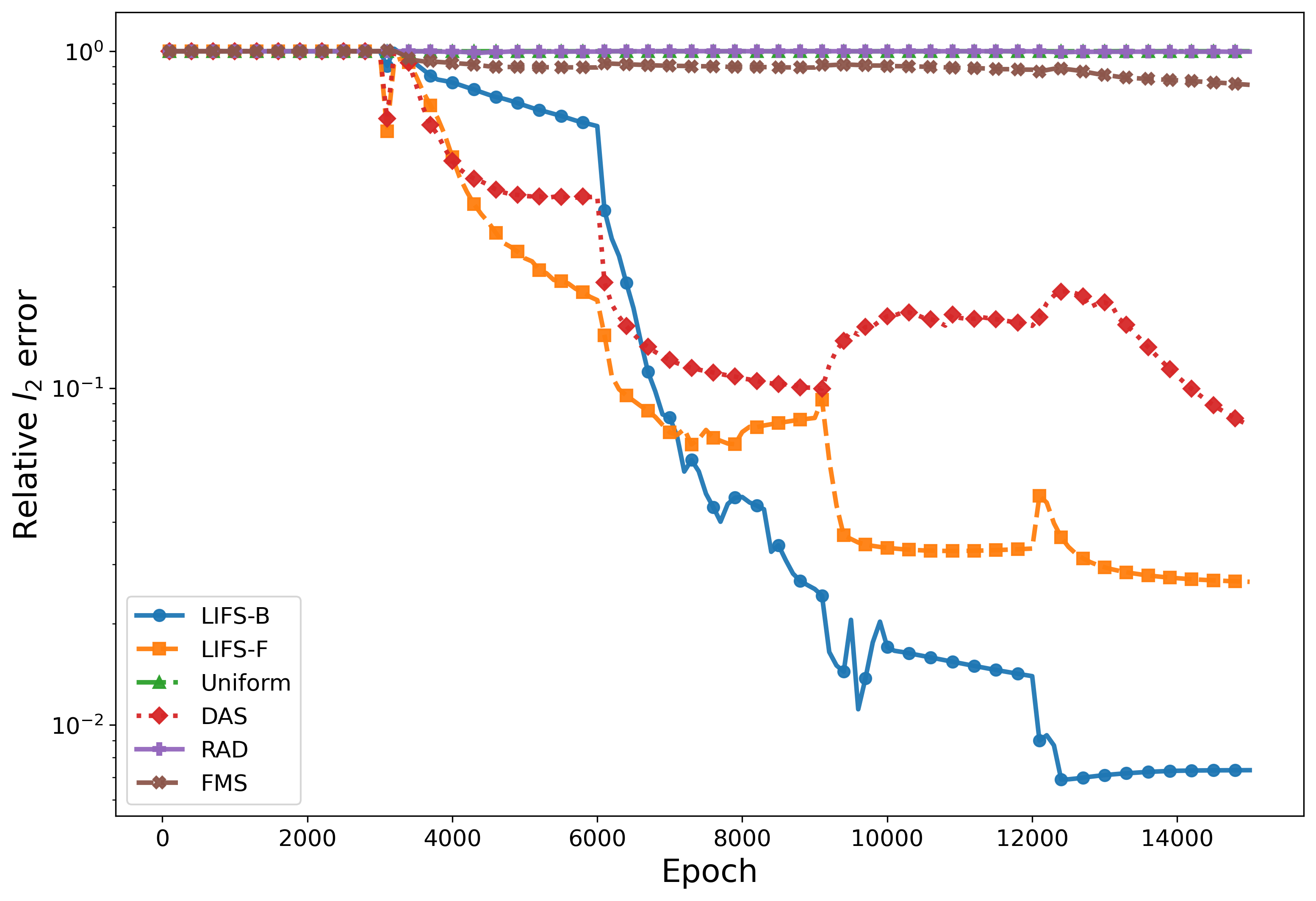}
  \caption{Relative $l_2$ error comparison for different methods.}
  \label{fig:error_high_dim}
\end{figure}

We achieve the final relative errors and runtime of different methods from table~\ref{tab:nonlinear_d10_results}. Figure~\ref{fig:error_high_dim} shows the error convergence of six methods. We observe that LIFS-B shows clear decreases in error and achieves the lowest error, followed by LIFS-F, with both outperforming the other methods. Although DAS achieves reasonable prediction accuracy, it requires more computational time than the other methods. FMS, RAD, and uniform sampling strategy shows no convergence and exhibit relatively large errors. Except for DAS, all methods have comparable computational times. Both LIFS variants achieve substantial accuracy improvements with only a slight increase in computational time, showing a great balance between accuracy and efficiency. DAS uses as many as $2\times10^{5}$ collocation points to achieve
an error of $9\times10^{-3}$. Moreover, its error is still higher than that of the LIFS-B method.

\begin{figure}[htb!]
  \centering
  \subfloat[Marginal distributions of updated LIFS points.\label{fig:highdim_sampling_distributions}]{%
    \begin{minipage}[t]{0.48\textwidth}
    \centering
    \includegraphics[width=\linewidth]{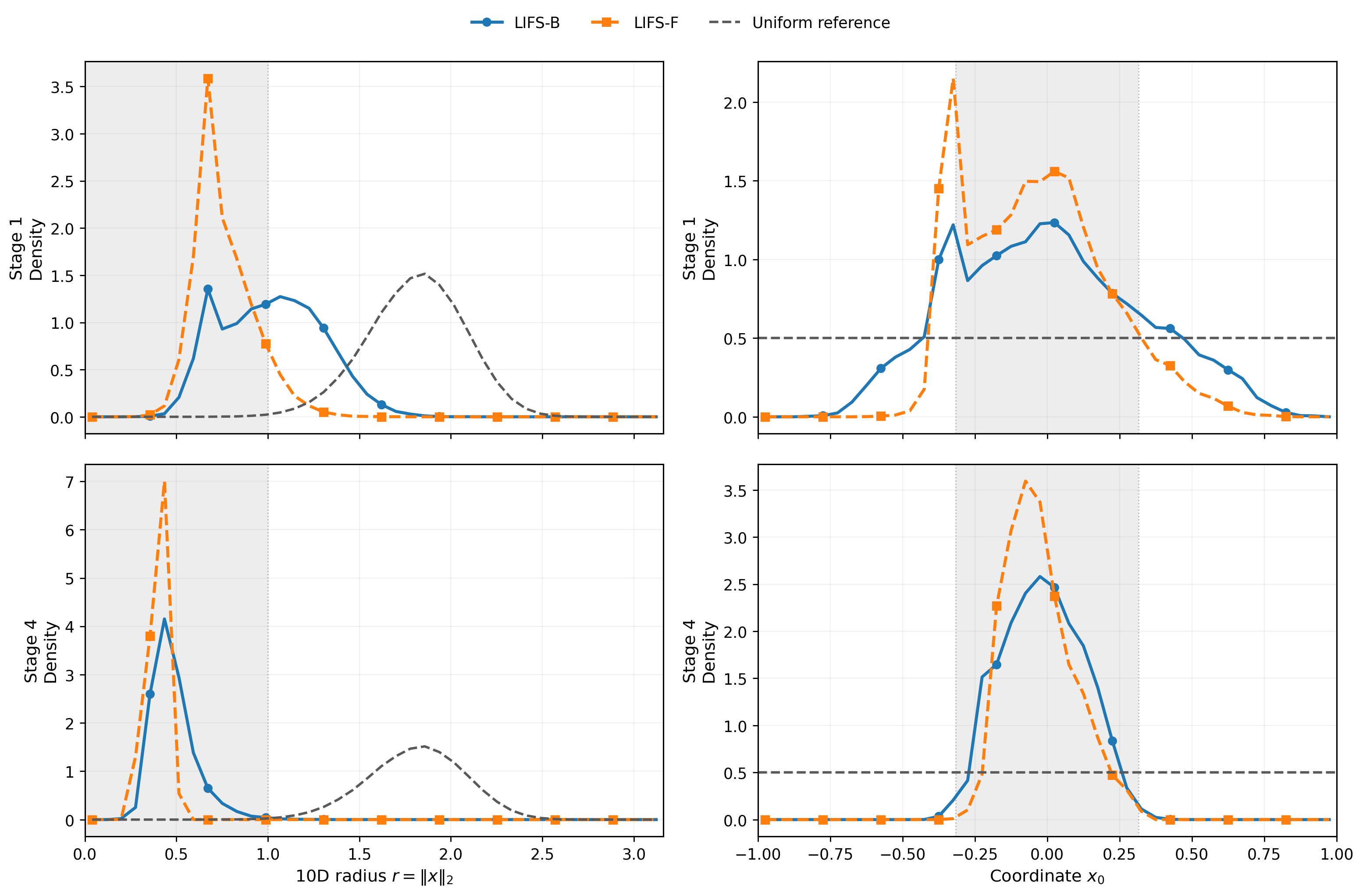}
    \end{minipage}%
  }
  \hfill
  \subfloat[Fraction of updated points in the central ball.\label{fig:highdim_central_region_fraction}]{%
    \begin{minipage}[t]{0.48\textwidth}
    \centering
    \includegraphics[width=\linewidth]{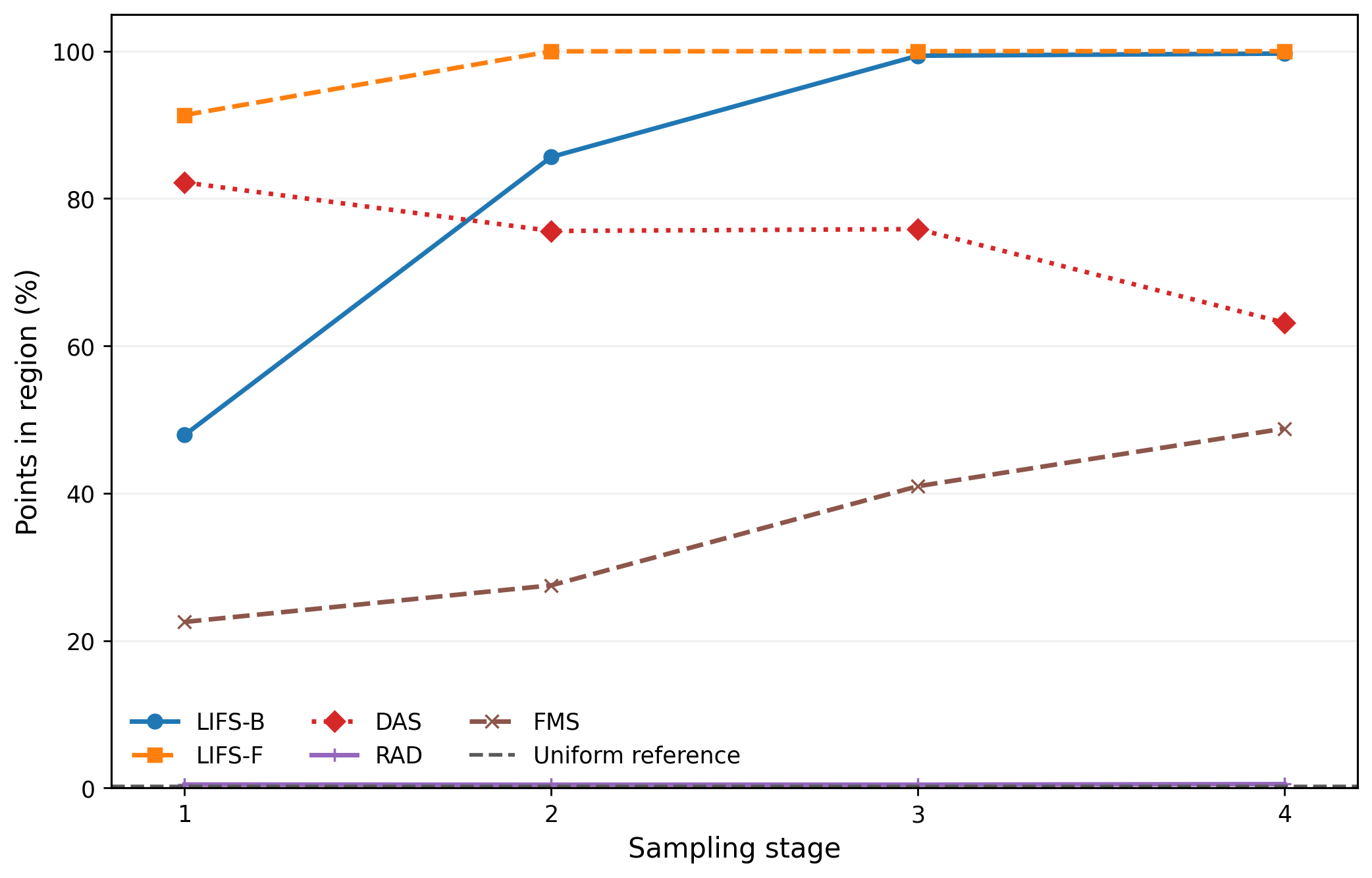}
    \end{minipage}%
  }
  \caption{Adaptive sampling distributions and regional point fractions for the
  ten-dimensional nonlinear elliptic problem. The central region is defined by
  \(r=\|x\|_2<1\), and the additional coordinate band in (a) is
  \(\lvert x_0\rvert\le1/\sqrt{10}\).}
  \label{fig:highdim_sampling_diagnostics}
\end{figure}

Figure~\ref{fig:highdim_sampling_distributions} displays the marginal distributions of collocation points for the two LIFS methods after the first and fourth sampling stages. The left column presents the distribution of the ten-dimensional radius $r=\|x\|_2$, while the right column shows the distribution of the coordinate $x_0$. Compared with uniform sampling, both methods allocate more points to regions with smaller radii. As sampling progresses, the radial distributions become more concentrated at smaller radii, while the coordinate distributions concentrate more strongly around zero, indicating that the points progressively gather near the center of the high-dimensional domain. LIFS-F exhibits sharper peaks and stronger local concentration, whereas LIFS-B maintains broader distributions. Figure~\ref{fig:highdim_central_region_fraction} compares the proportions of collocation points located within the central ball across four sampling stages for different methods. LIFS-F achieves a relatively high fraction in the first stage and maintains this level in subsequent stages. LIFS-B gradually increases this proportion through successive sampling updates because of its algorithmic design, approaching the level of LIFS-F in the later stages. DAS also exhibits a relatively high proportion initially, but shows an overall decrease trend as sampling proceeds. Although FMS progressively increases sampling in the central region, its proportion remains relatively low in the later stages, while RAD consistently maintains a low proportion. Compared with the other methods, both LIFS methods concentrate a substantially larger proportion of collocation points in the central region, achieving more extensive local refinement in the later stages.

\begin{figure}[htb!]
  \centering
  \includegraphics[width=0.9\textwidth]{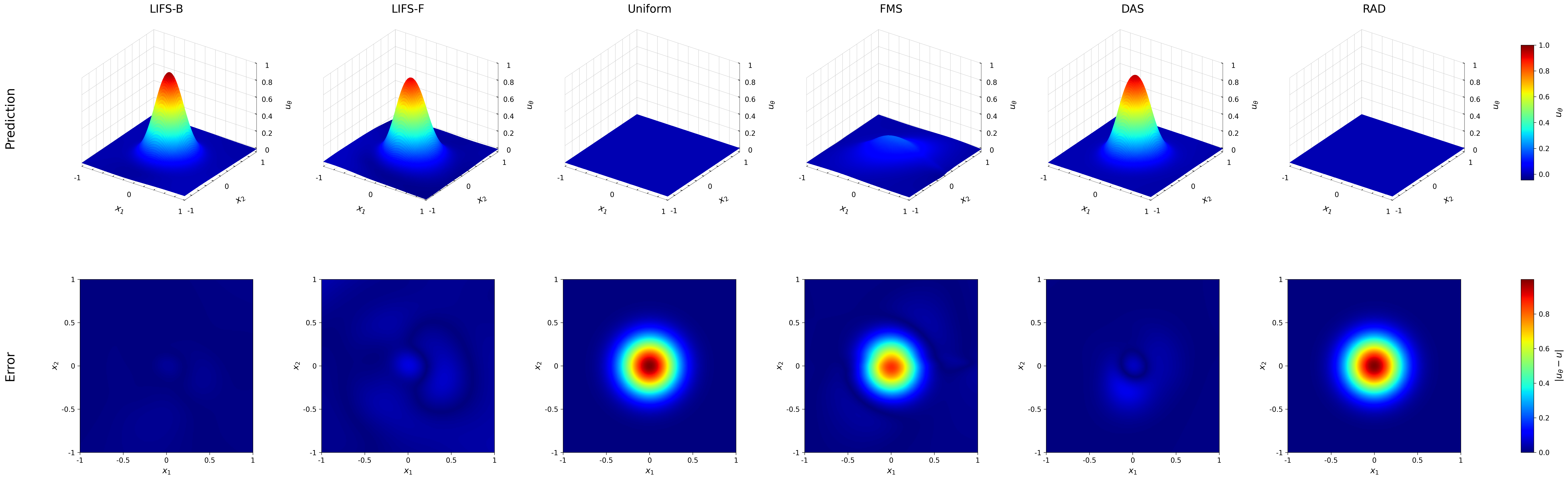}
  \caption{Predicted solutions and absolute errors on the
  $(x_1,x_2)$ slice with $x_3=\cdots=x_{10}=0$.}
  \label{fig:hd_prediction}
\end{figure}

\begin{figure}[htb!]
  \centering
  \includegraphics[width=0.8\textwidth]{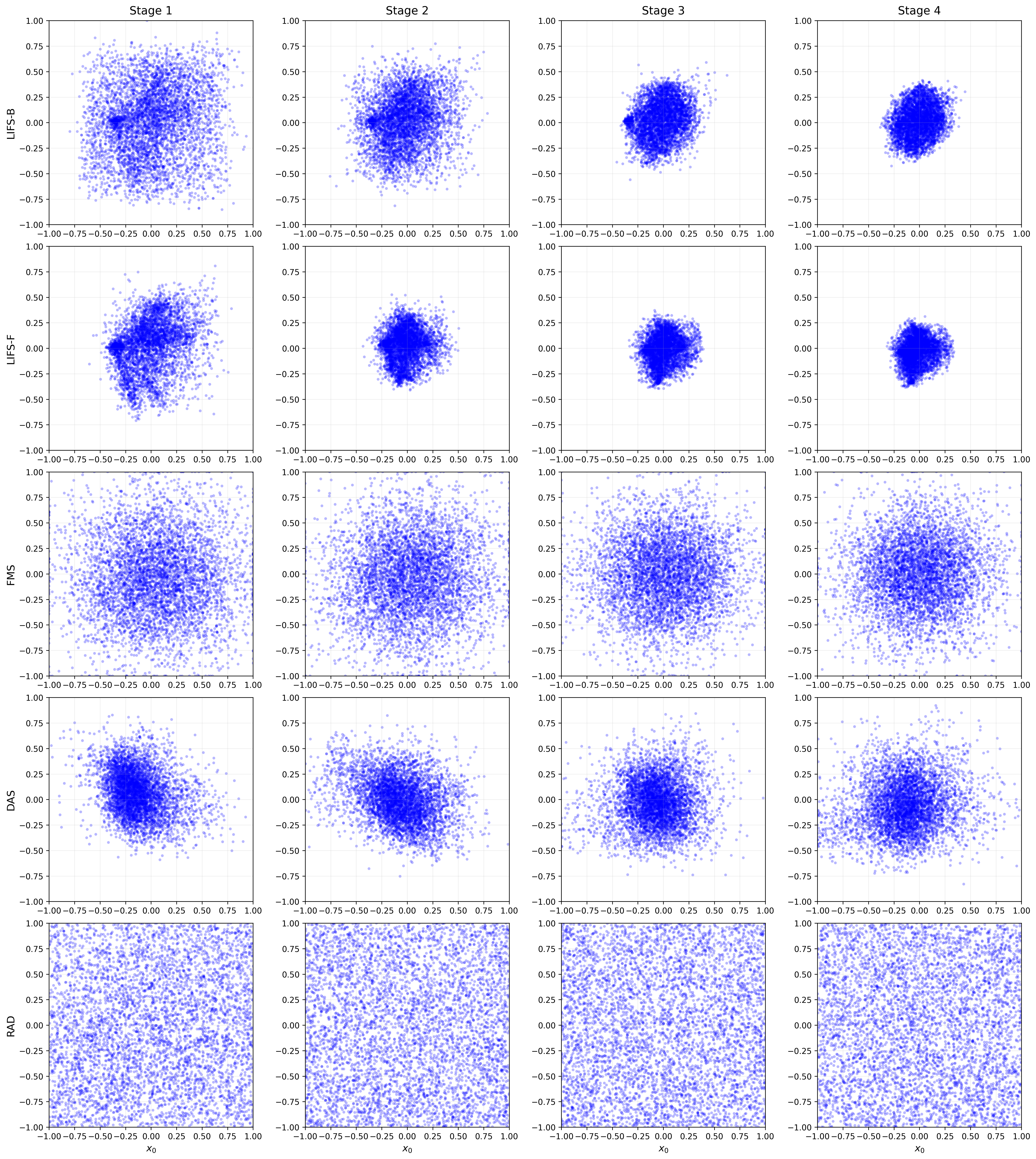}
  \caption{Samples of different methods projected
  onto the $(x_1,x_2)$ plane.}
  \label{fig:hd_sampling}
\end{figure}

As shown in Fig.\ref{fig:hd_prediction}, LIFS-B predict the field the best and we can get proof from the error plot. LIFS-F and DAS can access the structure of the solution, but we can still see deviation from their error heatmaps. FMS, RAD and uniform sampling strategy cannot solve this high dimensional problem. Figure~\ref{fig:hd_sampling} shows the sampling distributions at different stages. As sampling progresses, the point clouds of both LIFS methods gradually contract toward the origin and concentrate within a small central region at the final stage. In comparison, DAS also achieves some central refinement, but its point cloud remains relatively dispersed. FMS exhibits some clustering near the center, its points are more widely dispersed than those of DAS. RAD shows no tendency toward concentration and remains uniformly distributed across all stages. This results agree with Fig.\ref{fig:highdim_sampling_diagnostics}. These results demonstrate that, for high-dimensional problems, LIFS can effectively learn the residual distribution without explicitly computing Jacobian matrix and transport collocation points to the target distribution along the learned velocity field. This can reduce computational time while maintaining high solution accuracy.

\subsection{One-dimensional viscous Burgers benchmark}
\label{subsec:burgers}

We next consider the one-dimensional viscous Burgers equation on $\Omega=[-1,1]$ over $t\in[0,1]$. The governing equation is
\begin{equation*}
u_t + u u_x - \nu_{\rm B} u_{xx} = 0,
\qquad x \in \Omega,\; t \in (0,1],
\end{equation*}

\begin{equation*}
\nu_{\rm B} = \frac{0.01}{\pi},
\end{equation*}

\begin{equation*}
u(x,0) = -\sin(\pi x),
\qquad x \in [-1,1],
\end{equation*}
\begin{equation*}
u(-1,t)=u(1,t)=0,
\qquad t \in [0,1].
\end{equation*}
For this problem, nonlinear advection develops a steep
spatial transition near \(x=0\). We therefore examine the fixed central
strip
\begin{equation*}
    \mathcal R
    =
    \{(x,t)\in[-1,1]\times[0,1]:\lvert x\rvert<0.2\}.
\end{equation*}
This geometric region characterizes sample allocation around the central
transition. 

\begin{figure}[htb!]
  \centering
  \subfloat[Relative \(l_2\) error history.\label{fig:burgers_rel_l2_history}]{%
    \begin{minipage}[t]{0.45\textwidth}
    \centering
    \includegraphics[width=\textwidth]{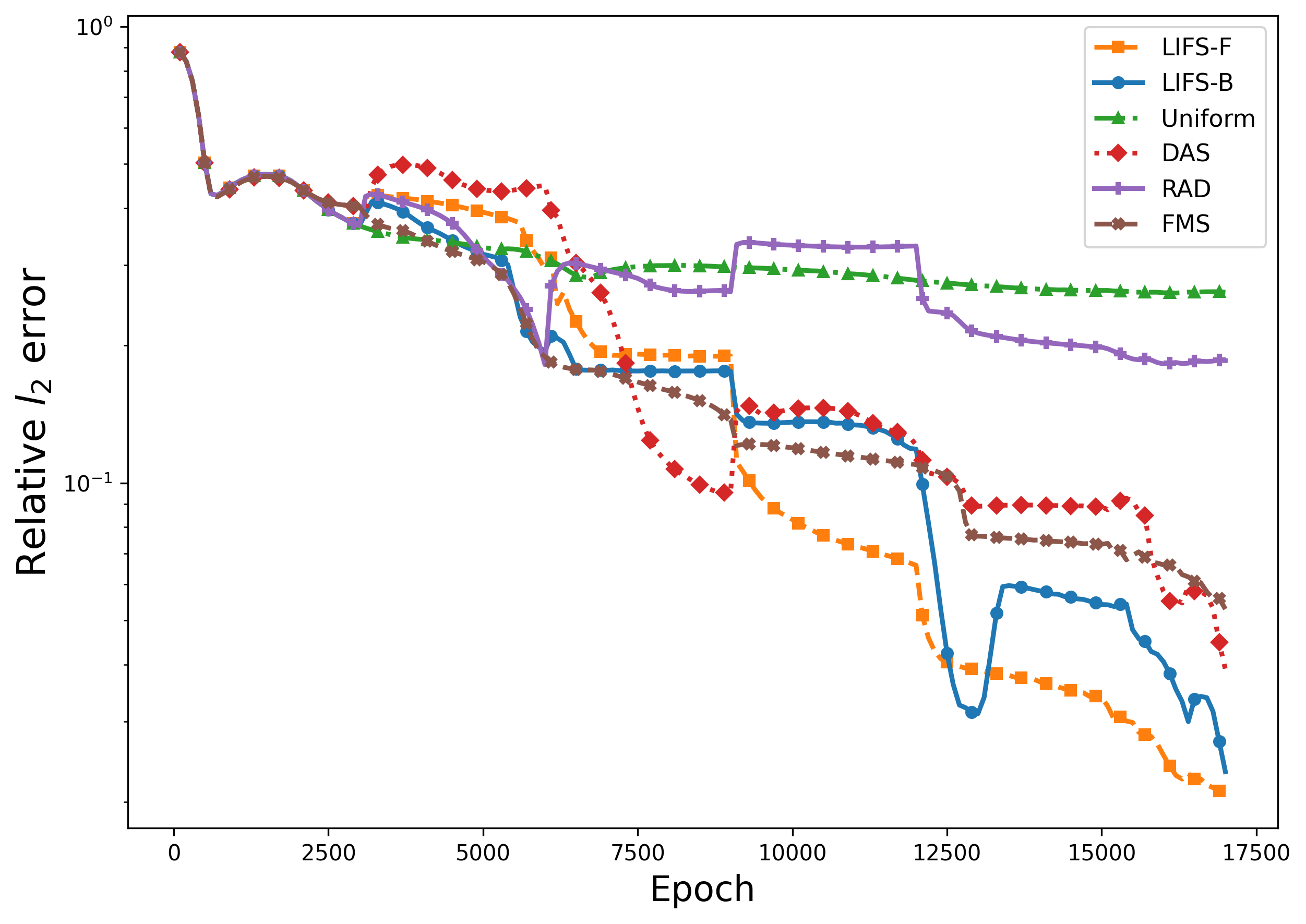}
    \end{minipage}%
  }
  \hfill
  \subfloat[Relative \(l_2\) error at selected time nodes.\label{fig:burgers_time_node_error}]{%
    \begin{minipage}[t]{0.45\textwidth}
    \centering
    \includegraphics[width=\textwidth]{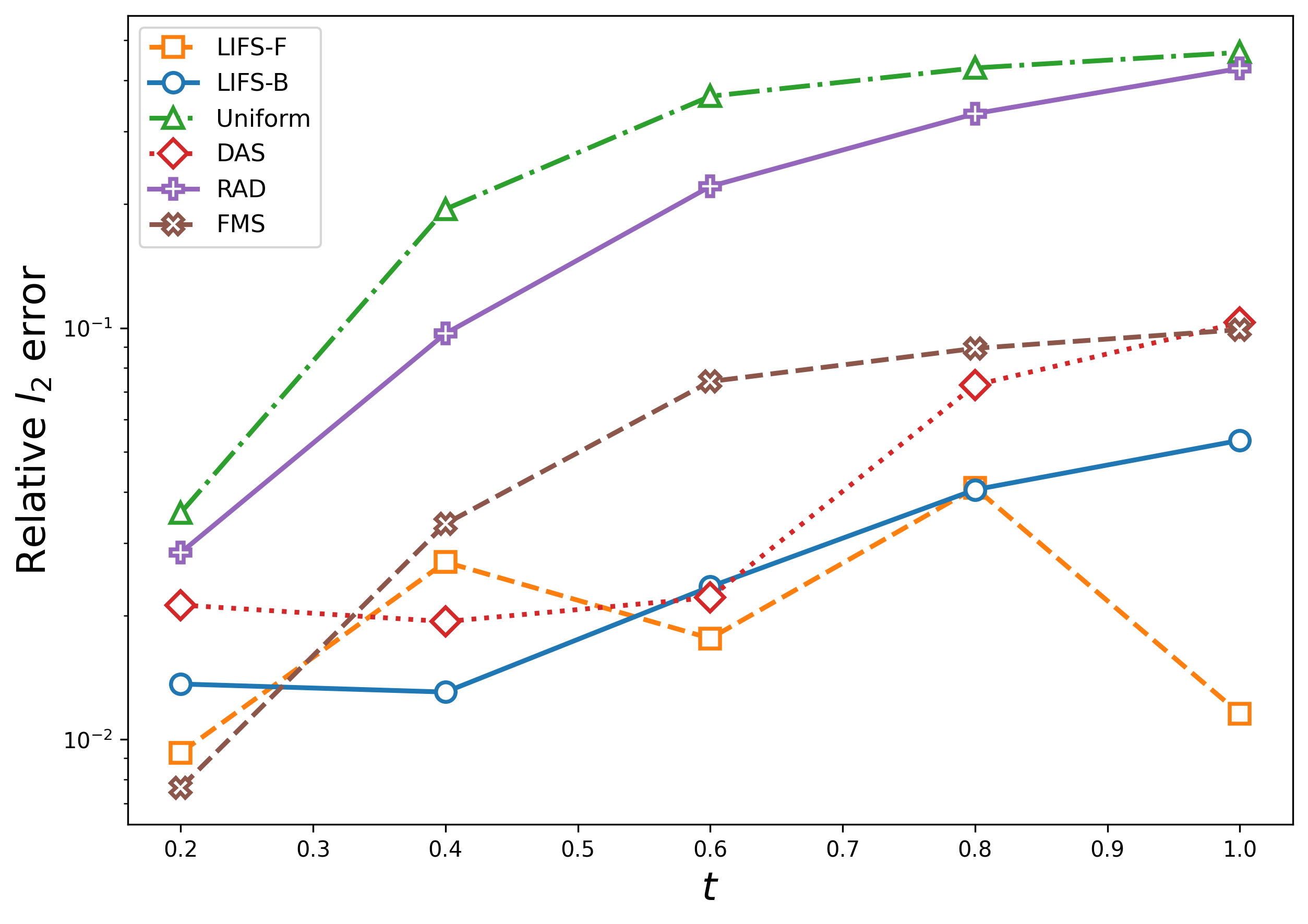}
    \end{minipage}%
  }
  \caption{Relative \(l_2\) error comparisons for different methods.}
  \label{fig:burgers_error_comparison}
\end{figure}

\begin{figure}[htb!]
  \centering
  \subfloat[Marginal distributions of updated LIFS points.\label{fig:burgers_sampling_distributions}]{%
    \begin{minipage}[t]{0.48\textwidth}
    \centering
    \includegraphics[width=\linewidth]{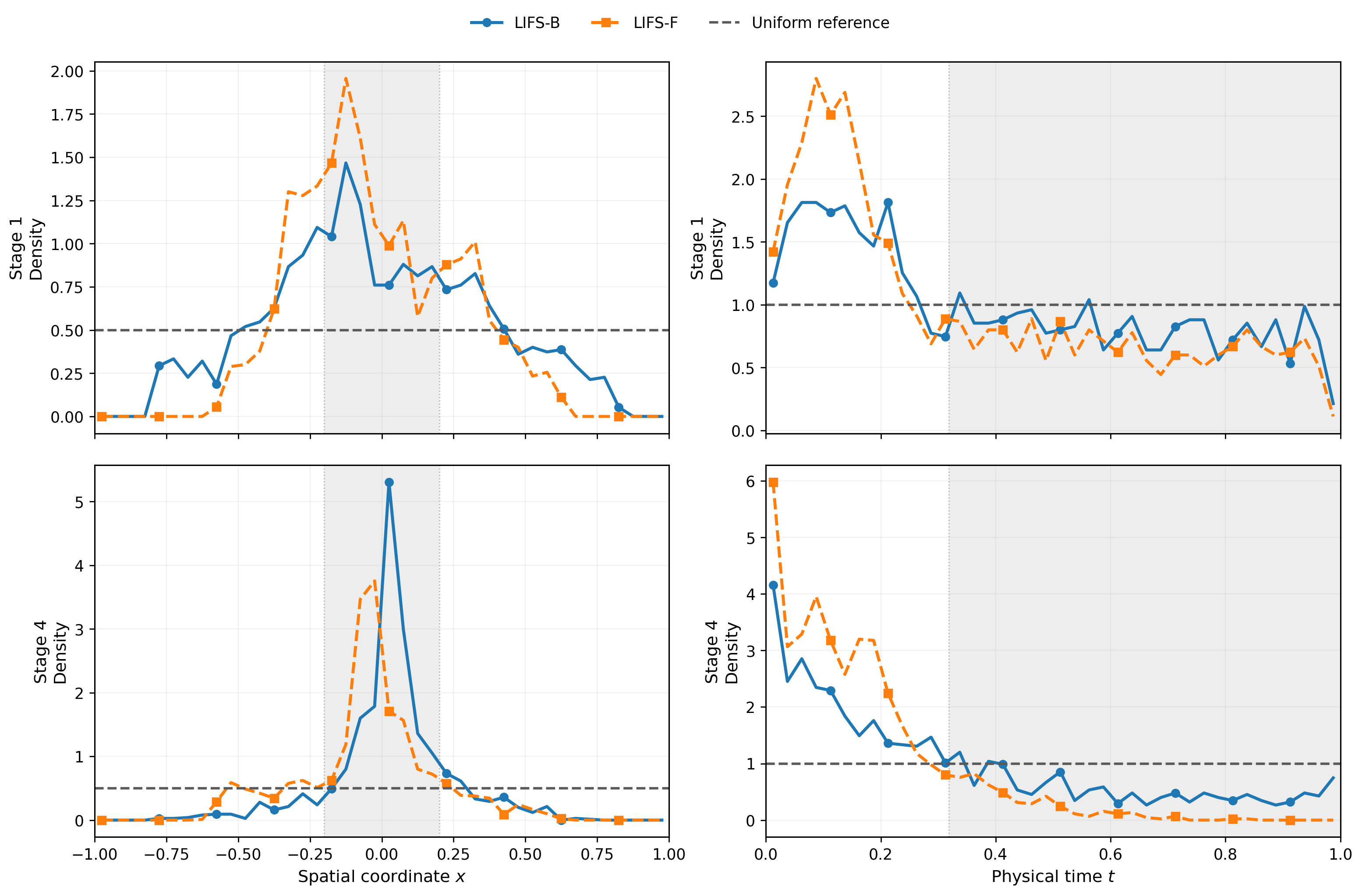}
    \end{minipage}%
  }
  \hfill
  \subfloat[Fraction of updated points in the central spatial region.\label{fig:burgers_central_region_fraction}]{%
    \begin{minipage}[t]{0.48\textwidth}
    \centering
    \includegraphics[width=\linewidth]{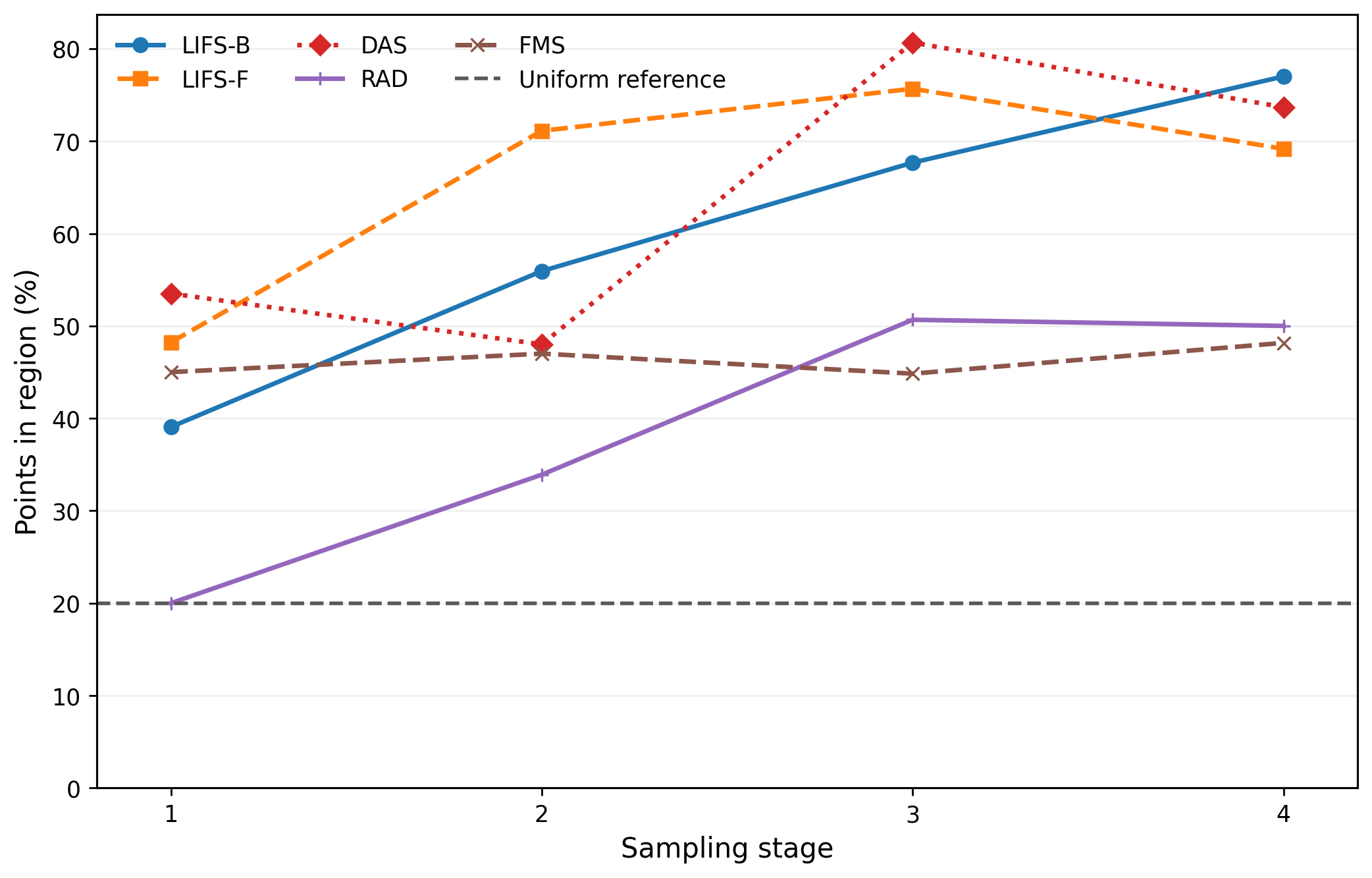}
    \end{minipage}%
  }
  \caption{Adaptive sampling distributions and regional point fractions for the
  viscous Burgers problem. The central spatial region is defined by
  \(\lvert x\rvert\le0.2\), and the additional shaded time interval in (a) is
  \(t\in[1/\pi,1]\).}
  \label{fig:burgers_sampling_diagnostics}
\end{figure}

The final relative errors are shown in Table~\ref{tab:burgers_comparison}.  Figure~\ref{fig:burgers_rel_l2_history} gives the relative error plots and Fig.\ref{fig:burgers_time_node_error} shows how relative \(l_2\) errors behave in different physical time \(t\). Overall, the LIFS methods perform the best and LIFS-B have a better performance than LIFS-F, DAS gives a low relative error but requires approximately twice as much computational time as our methods. It can be seen that the runtime of FMS, RAD and uniform sampling strategy is shorter than LIFS, while they converge to higher errors.  As for relative errors at different physical time nodes, FMS and DAS perform well at early times, especially at $t=0.2$. However, as physical time progresses, the advantages of LIFS become increasingly apparent, with our methods achieving lower errors than the other methods from $t=0.8$ onward. In Fig.\ref{fig:burgers_sampling_distributions}, with successive sampling updates, the spatial collocation points of both methods become increasingly concentrated near $x=0$, while their temporal distributions favor early physical times, consistent with the distribution of large residuals. Figure~\ref{fig:burgers_central_region_fraction} further compares the fractions of collocation points within the central spatial region $|x|\leq0.2$. This fraction increases progressively for LIFS-B, while LIFS-F maintains a high fraction in the later stages. Both variants remain well above the uniform sampling reference, and DAS also attains a high fraction in the later stages. The fraction of RAD continuous to increase and keeps still after stage 3, while FMS methods maintain a medium fraction during the whole adaptive stages. 

\begin{table}[htb!]
\centering
\caption{Comparison of relative $l_2$ errors and computational times for different methods on the Burgers problem.}
\label{tab:burgers_comparison}
\vspace{5pt}
\begin{tabular}{lcc}
\toprule
Method & \multicolumn{2}{c}{Burgers problem} \\
\cmidrule(lr){2-3}
 & Relative $l_2$ error & Time (s) \\
\midrule
LIFS-F & $2.33 \times 10^{-2}$ & 280.43 \\
LIFS-B & $\mathbf{2.11 \times 10^{-2}}$ & 275.23 \\
FMS    & $5.29 \times 10^{-2}$ & 230.62 \\
DAS    & $3.90 \times 10^{-2}$ & 590.16 \\
RAD    & $1.85 \times 10^{-1}$ & 138.66 \\
Uniform   & $2.62 \times 10^{-1}$ & $\mathbf{127.07}$ \\

\bottomrule
\end{tabular}
\end{table}

\begin{figure}[htb!]
  \centering
  \includegraphics[width=1.0\textwidth]{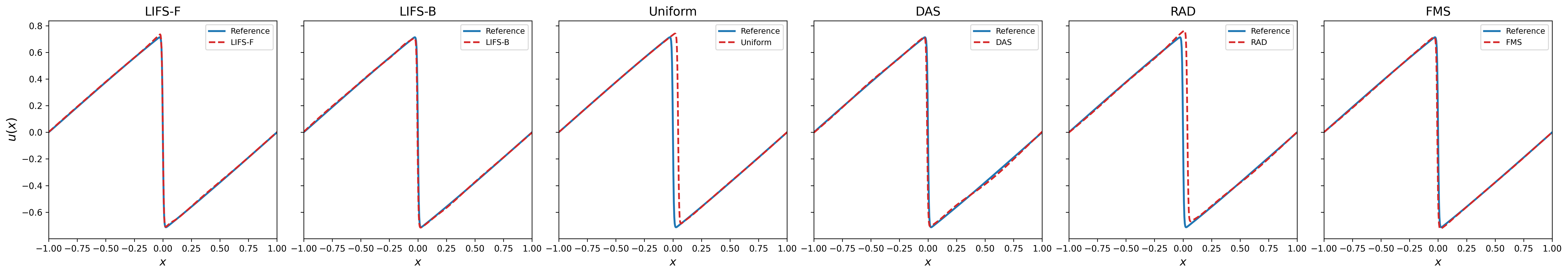}
  \caption{Final-time solution profile comparisons at \(t=1.0\).}
  \label{fig:burgers_final_time_profiles}
\end{figure}

\begin{figure}[htb!]
  \centering
  \includegraphics[width=1.0\textwidth]{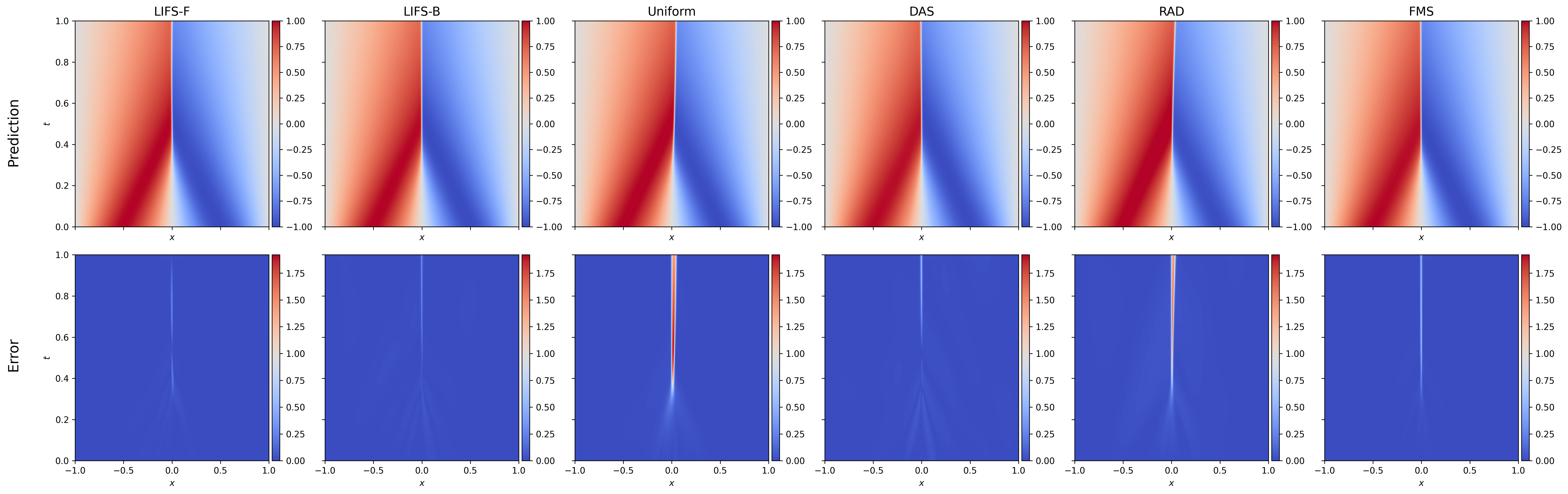}
  \caption{Predicted Burgers solution heatmaps and corresponding absolute error maps for the compared methods.}
  \label{fig:burgers_reference_heatmap}
\end{figure}

\begin{figure}[htb!]
  \centering
  \includegraphics[width=0.8\textwidth]{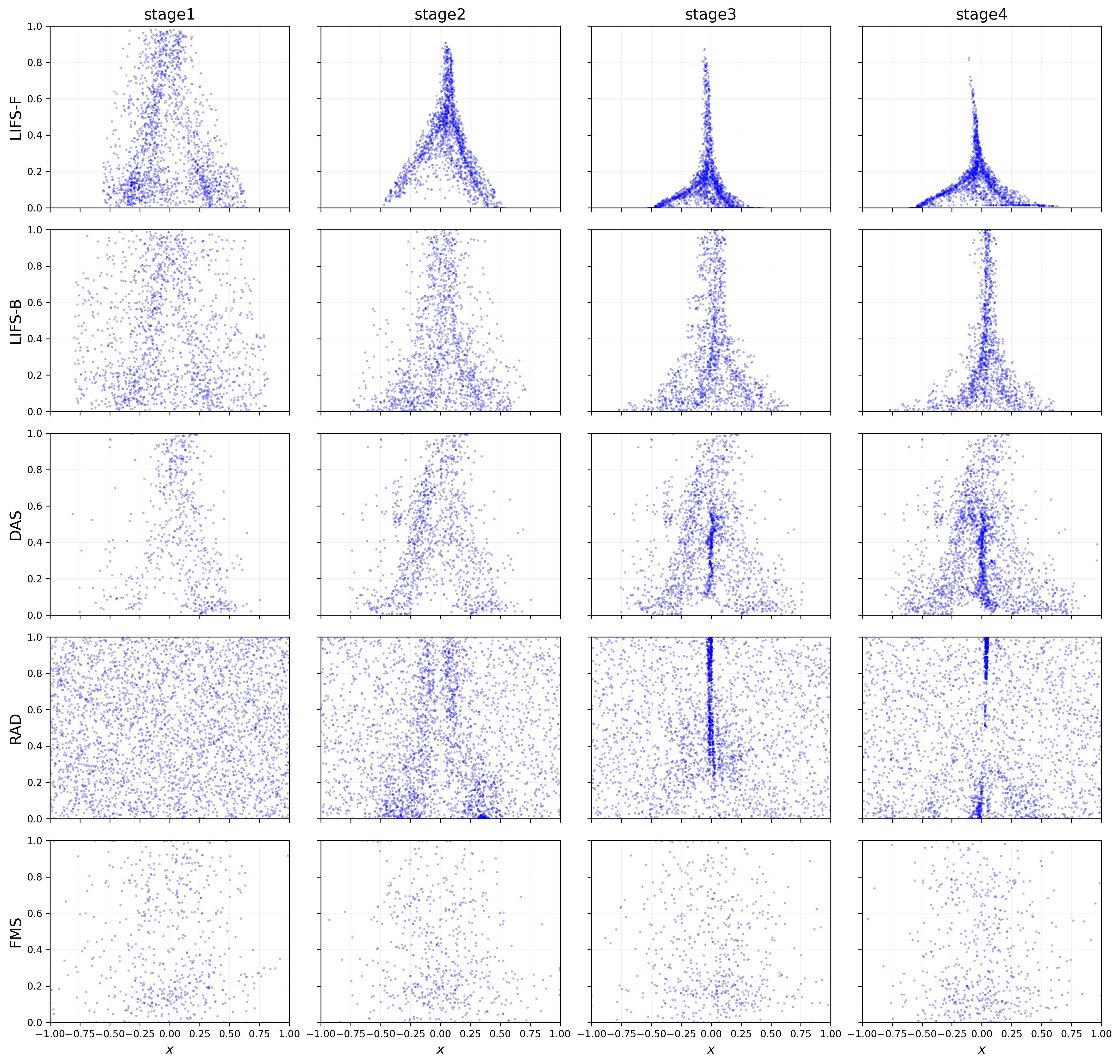}
  \caption{Sampling distributions of different methods.}
  \label{fig:burgers_sampling_clouds}
\end{figure}

Figure~\ref{fig:burgers_final_time_profiles} shows the predicted solution at physical time \(t=1.0\), Fig.\ref{fig:burgers_reference_heatmap} gives the predicted field with heatmap plots. In the final-time solution profiles, the predictions of both LIFS variants agree well with the reference solution. DAS and FMS also reproduce the overall solution shape reasonably well, although localized discrepancies remain. It is seen that there exists a severe deviation of RAD and uniform sampling strategy at \(x=0\). The error heatmaps show that the main discrepancies are concentrated near the steep transition at the center of the domain, where LIFS generally obtains smaller errors than the other methods. This pattern is consistent with the sampling distributions shown in Figure~\ref{fig:burgers_sampling_clouds}. With successive adaptive sampling updates, LIFS progressively concentrates its collocation points in the central region with large residuals. Although the other methods roughly identify this region, their point distributions remain more dispersed. This result shows that the LIFS methods run effectively with time dependent pdes and can precisely  capture shock wave area. The distribution of our sampling points is transported well with our learned velocity field.

\subsection{Two-dimensional Allen--Cahn single-drop benchmark}
\label{subsec:allen_cahn}

Finally, we consider a two-dimensional Allen--Cahn single-drop
problem on $\Omega=[0,1]^2$ over $t\in[0,10]$.
This benchmark tests the ability to resolve a thin moving interface
and control error accumulation during sequential time marching.
The phase field $\phi$ satisfies
\begin{equation*}
\partial_t \phi
=
\lambda_{\rm AC}
\left(\varepsilon_{\rm AC}^2\Delta\phi-\phi^3+\phi\right),
\qquad \mathbf{x}\in\Omega,\quad t\in(0,10],
\end{equation*}
where $\lambda_{\rm AC}=10$ and $\varepsilon_{\rm AC}=0.025$.
We impose homogeneous Neumann boundary conditions,
\begin{equation*}
\nabla\phi\cdot\mathbf{n}=0,
\qquad \mathbf{x}\in\partial\Omega,\quad t\in(0,10],
\end{equation*}
where $\mathbf{n}$ is the outward unit normal, and prescribe
the initial condition
\begin{equation*}
\phi(x,y,0)
=
\tanh\!\left(
\frac{0.35-\sqrt{(x-0.5)^2+(y-0.5)^2}}
{2\varepsilon_{\rm AC}}
\right),
\qquad (x,y)\in\Omega.
\end{equation*}
This profile represents a circular drop of radius $0.35$
centered at $(0.5,0.5)$.

The reference solution is computed using a semi-implicit finite-difference scheme on a refined spatial grid with a small time step. All methods use the same time-marching protocol. The interval $[0,10]$ is partitioned into ten slabs of length $\Delta t=1$, and the terminal prediction on one slab supplies the initial condition for the next. On slab $[t_k,t_{k+1}]$, physical time is mapped to
\begin{equation*}
    \widehat t=\frac{t-t_k}{\Delta t},
    \qquad \widehat t\in[0,1],
\end{equation*}
and the solution network maps $(x,y,\widehat t)$ to $\phi$. For this benchmark, the sampling diagnostics focus on the final time slab \(t\in[9,10]\), during which the contracting drop becomes localized near the center. We therefore examine the fixed central disk
\begin{equation*}
    \mathcal R
    =
    \{(x,y,t)\in[0,1]^2\times[9,10]:\rho<0.25\},
    \qquad
    \rho=\sqrt{(x-0.5)^2+(y-0.5)^2}.
\end{equation*}
This disk provides a broad geometric diagnostic of sampling around the
late-stage central structure.

\begin{figure}[htb!]
  \centering
  \subfloat[Marginal distributions of updated LIFS points.\label{fig:ac_sampling_distributions}]{%
    \begin{minipage}[t]{0.48\textwidth}
    \centering
    \includegraphics[width=\linewidth]{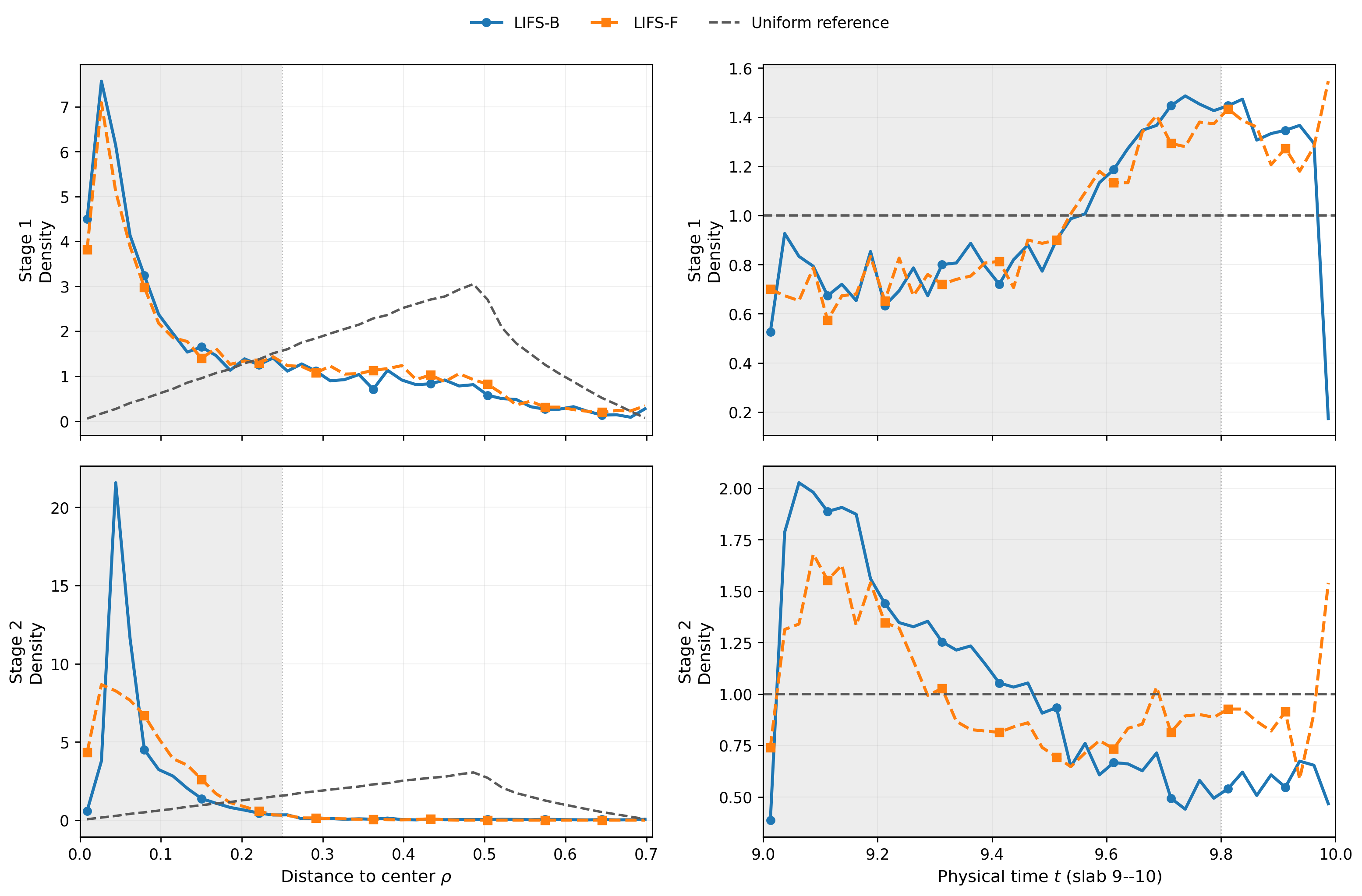}
    \end{minipage}%
  }
  \hfill
  \subfloat[Fraction of updated points in the central spatial region.\label{fig:ac_central_region_fraction}]{%
    \begin{minipage}[t]{0.48\textwidth}
    \centering
    \includegraphics[width=\linewidth]{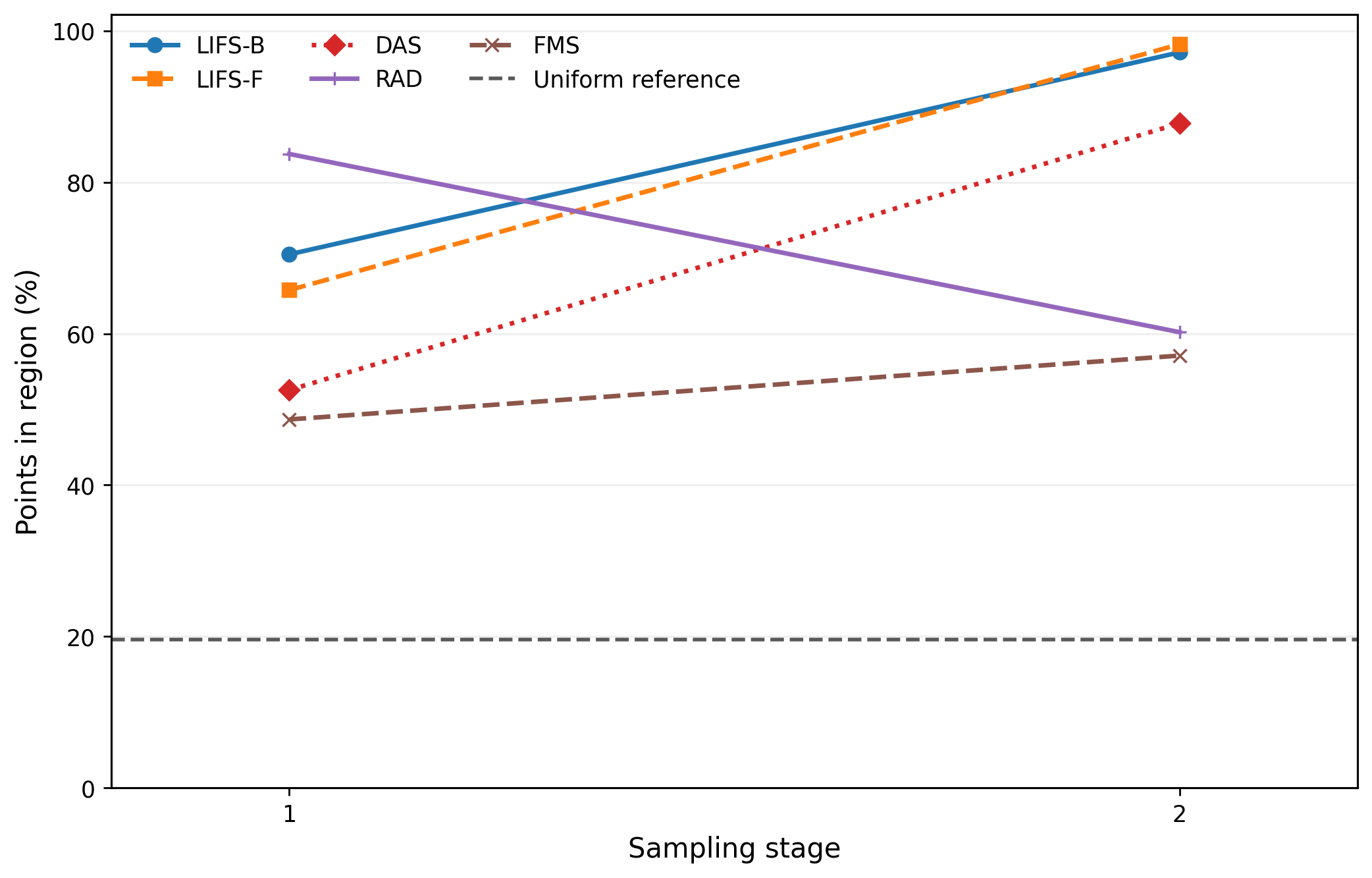}
    \end{minipage}%
  }
  \caption{Adaptive sampling distributions and regional point fractions for the
  Allen--Cahn single-drop benchmark in the final time slab \(t\in[9,10]\).}
  \label{fig:ac_sampling_diagnostics}
\end{figure}

Figure~\ref{fig:ac_sampling_distributions} displays the distributions
of \(\rho\) and physical time \(t\). The additional shaded interval
\(t\in[9,9.8]\) is motivated by a thin-interface estimate of the drop
extinction time. For a circular interface, the approximate radius law is
\(R(t)^2\approx R_0^2-2\lambda\varepsilon^2t\). With
\(R_0=0.35\), \(\lambda=10\), and \(\varepsilon=0.025\), this gives
\begin{equation*}
    t_{\mathrm{ext}}^{\mathrm{est}}
    =
    \frac{R_0^2}{2\lambda\varepsilon^2}
    =
    9.8.
\end{equation*}
The time band serves as an approximate temporal reference for the
remaining interface dynamics.

The temporal band is an independent marginal diagnostic.
Figure~\ref{fig:ac_central_region_fraction} counts points satisfying
the spatial condition \(\rho<0.25\) over the entire final slab.
Its uniform reference fraction is the disk area,
\(\pi(0.25)^2\approx19.6\%\).

\begin{table}[htb!]
\centering
\caption{Relative $l_2$ errors at selected time instants for the Allen--Cahn single-drop benchmark.}
\label{tab:ac_time_errors}
\vspace{5pt}
\vspace{0.3em}
\scriptsize
\setlength{\tabcolsep}{3.0pt}
\renewcommand{\arraystretch}{0.92}
\resizebox{0.98\textwidth}{!}{%
\begin{tabular}{lccccccccccc}
\toprule
\multirow{2}{*}{Method} & \multicolumn{11}{c}{Allen--Cahn problem} \\
\cmidrule(lr){2-12}
& $t=0$ & $t=1$ & $t=2$ & $t=3$ & $t=4$ & $t=5$ & $t=6$ & $t=7$ & $t=8$ & $t=9$ & $t=10$ \\
\midrule
LIFS-F
& $4.17{\times}10^{-3}$ & $1.44{\times}10^{-2}$ & $\mathbf{1.01{\times}10^{-2}}$ & $7.96{\times}10^{-3}$ & $\mathbf{6.89{\times}10^{-3}}$ & $\mathbf{5.96{\times}10^{-3}}$ & $\mathbf{5.25{\times}10^{-3}}$ & $\mathbf{5.02{\times}10^{-3}}$ & $\mathbf{4.44{\times}10^{-3}}$ & $\mathbf{3.55{\times}10^{-3}}$ & $5.95{\times}10^{-3}$ \\
LIFS-B
& $4.63{\times}10^{-3}$ & $1.61{\times}10^{-2}$ & $\mathbf{1.01{\times}10^{-2}}$ & $\mathbf{7.87{\times}10^{-3}}$ & $7.64{\times}10^{-3}$ & $7.47{\times}10^{-3}$ & $8.10{\times}10^{-3}$ & $8.70{\times}10^{-3}$ & $8.79{\times}10^{-3}$ & $9.90{\times}10^{-3}$ & $\mathbf{5.73{\times}10^{-3}}$ \\
DAS
& $\mathbf{3.67{\times}10^{-3}}$ & $2.13{\times}10^{-2}$ & $1.39{\times}10^{-2}$ & $1.02{\times}10^{-2}$ & $8.42{\times}10^{-3}$ & $8.00{\times}10^{-3}$ & $7.41{\times}10^{-3}$ & $8.11{\times}10^{-3}$ & $7.95{\times}10^{-3}$ & $1.02{\times}10^{-2}$ & $1.04{\times}10^{-1}$ \\
RAD
& $5.11{\times}10^{-3}$ & $2.61{\times}10^{-2}$ & $2.70{\times}10^{-2}$ & $2.99{\times}10^{-2}$ & $3.21{\times}10^{-2}$ & $3.55{\times}10^{-2}$ & $4.02{\times}10^{-2}$ & $3.96{\times}10^{-2}$ & $4.45{\times}10^{-2}$ & $5.65{\times}10^{-2}$ & $2.90{\times}10^{-2}$ \\
Uniform
& $3.87{\times}10^{-2}$ & $1.00{\times}10^{0}$ & $1.00{\times}10^{0}$ & $1.00{\times}10^{0}$ & $1.00{\times}10^{0}$ & $1.00{\times}10^{0}$ & $1.00{\times}10^{0}$ & $1.00{\times}10^{0}$ & $1.00{\times}10^{0}$ & $1.00{\times}10^{0}$ & $1.00{\times}10^{0}$ \\
FMS
& $4.01{\times}10^{-3}$ & $\mathbf{1.42{\times}10^{-2}}$ & $1.19{\times}10^{-2}$ & $1.05{\times}10^{-2}$ & $1.03{\times}10^{-2}$ & $9.83{\times}10^{-3}$ & $1.00{\times}10^{-2}$ & $1.06{\times}10^{-2}$ & $1.27{\times}10^{-2}$ & $1.46{\times}10^{-2}$ & $1.07{\times}10^{-1}$ \\
\bottomrule
\end{tabular}%
}
\end{table}

\begin{figure}[htb!]
    \centering
    \includegraphics[width=0.4\textwidth]{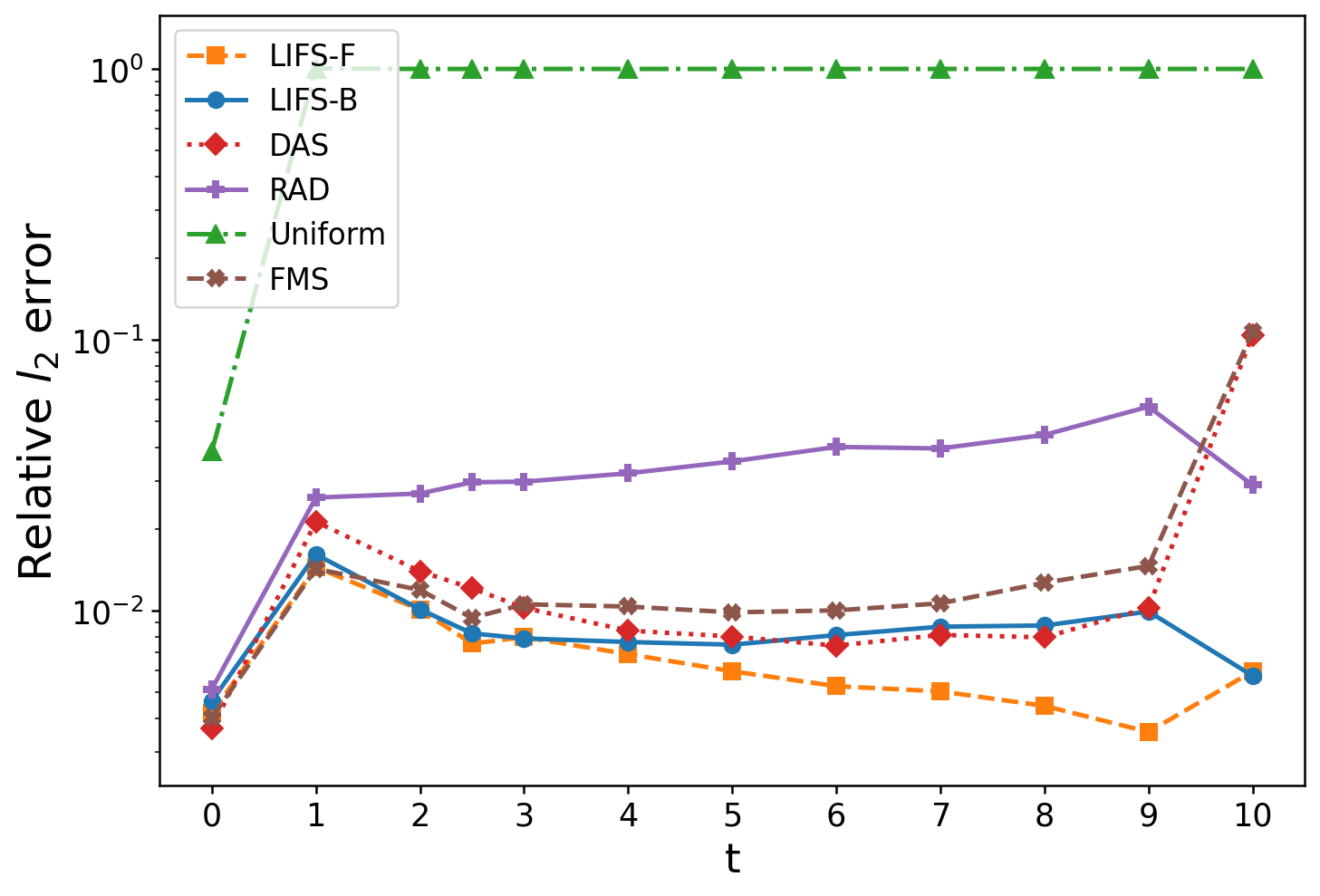}
    \vspace{-0.6em}
    \caption{Temporal relative $l_2$ errors for the Allen--Cahn single-drop benchmark over the ten time slabs.}
    \label{fig:ac_error_curve}
\end{figure}

Table~\ref{tab:ac_time_errors} and Fig.\ref{fig:ac_error_curve} present the relative $l_2$ errors for the Allen–Cahn problem at different physical times in tabular and graphical form, respectively. All adaptive sampling methods have similar errors at the initial time. The error of LIFS-F generally decreases after an initial increase, while LIFS-B also maintains low errors and achieves the lowest error at the final time. DAS and FMS attain relatively low errors during the early periods, but both exhibit a pronounced error increase at the final time. In comparison, RAD generally exhibits larger errors at earlier physical times, although its error decreases at $t=10$. The uniform sampling strategy keeps large errors after the initial time. Both LIFS methods provide accurate predictions throughout the time interval and markedly outperform the other methods at the final time. 

Figure~\ref{fig:ac_sampling_distributions} shows the radial
and temporal marginal distributions of collocation points
after the first and second sampling updates within the final
time slab $t\in[9,10]$. The left column shows that both methods allocate more points to regions closer to the center, with more pronounced central refinement at the second stage. LIFS-B exhibits a sharper density peak, whereas LIFS-F maintains a broader distribution. The right column shows that both methods favor the later part of the time slab at the first stage but increase sampling in the earlier part at the second stage. Figure~\ref{fig:ac_central_region_fraction} compares the fractions of updated collocation points located in the central spatial region across different methods over two sampling stages. The fractions for both LIFS methods increase substantially with sampling updates, approaching $100\%$ at the second stage. DAS also exhibits a marked increase, but its fraction remains below those of the LIFS methods. FMS shows only a modest increase, with relatively weak concentration near the center. RAD has the highest fraction at the first stage but shows a substantial decrease at the second stage. Overall, both LIFS methods further strengthen sample allocation to the central region through subsequent sampling updates.

\begin{figure}[htb!]
    \centering
    \includegraphics[width=0.8\textwidth]{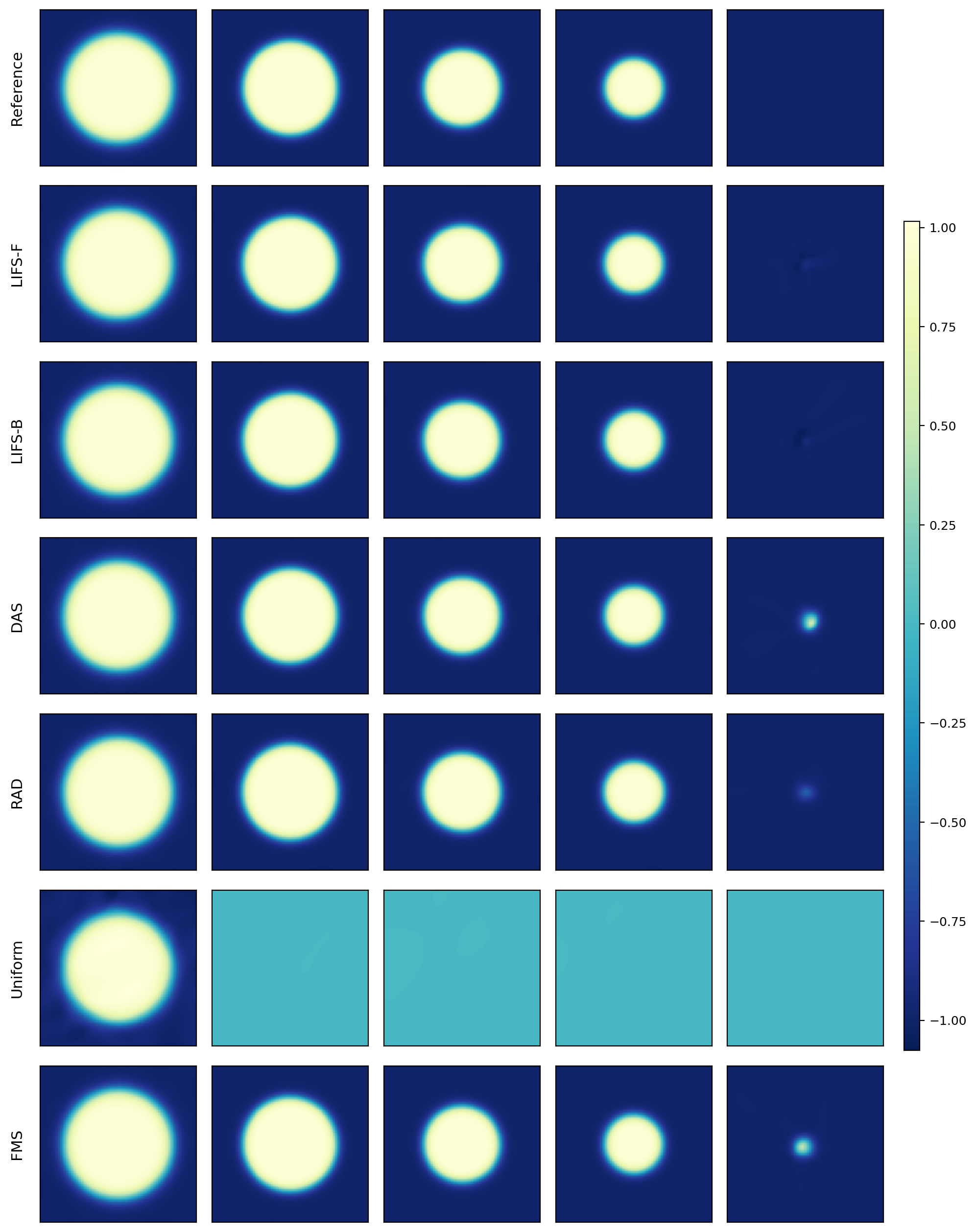}
    \vspace{-0.6em}
    \caption{Predicted phase-field snapshots at $t=0$, $2.5$, $5$, $7.5$, and $10$ for the Allen--Cahn single-drop benchmark.}
    \label{fig:ac_solution_heatmap}
\end{figure}

\begin{figure}[htb!]
    \centering
    \includegraphics[width=0.8\textwidth]{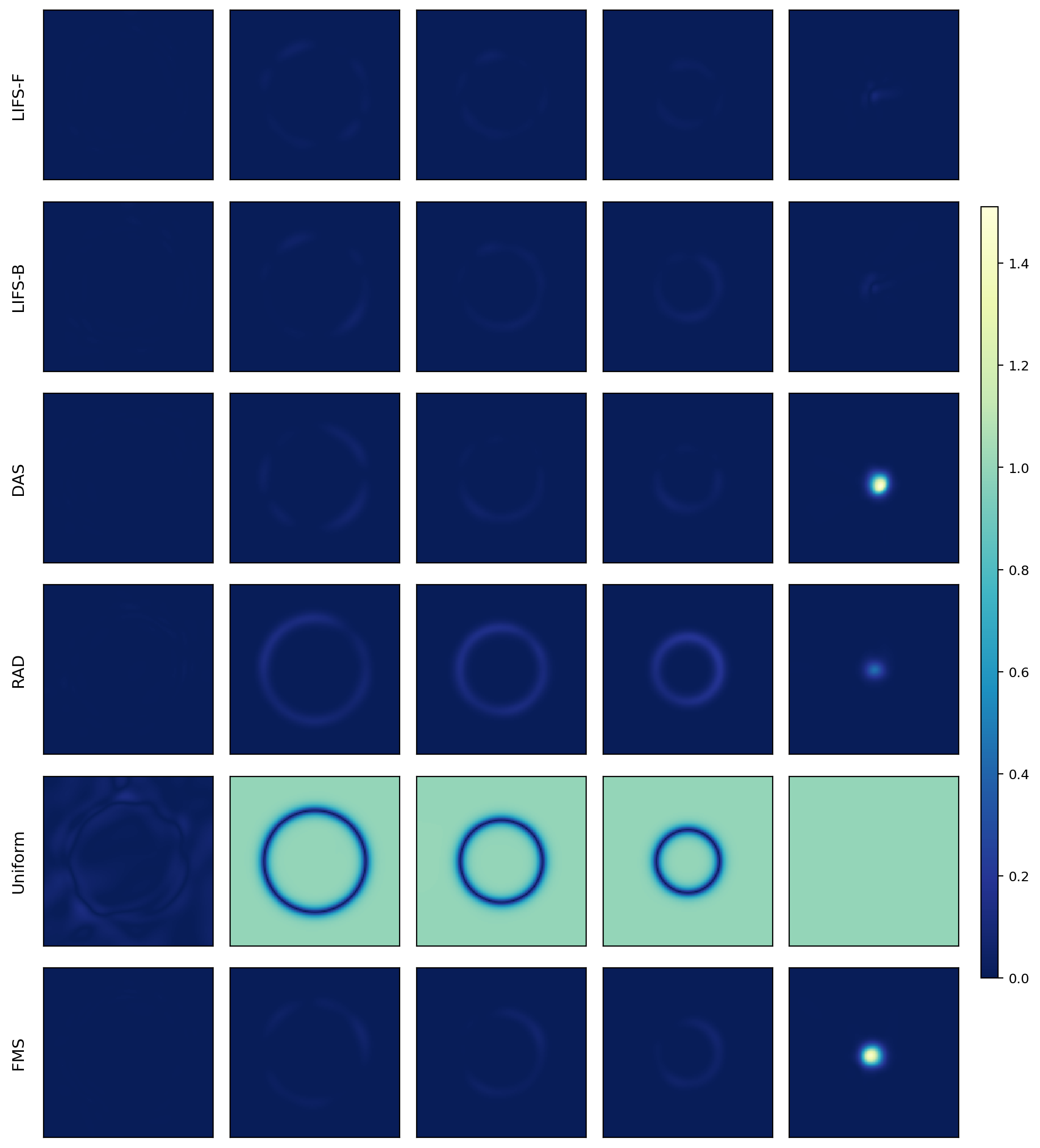}
    \vspace{-0.6em}
    \caption{Absolute error maps at $t=0$, $2.5$, $5$, $7.5$, and $10$ for the Allen--Cahn single-drop benchmark.}
    \label{fig:ac_error_map}
\end{figure}

As shown in Fig.\ref{fig:ac_solution_heatmap} and Fig.\ref{fig:ac_error_map}, the predicted phase fields and corresponding absolute errors are compared across different methods at $t=0$, $2.5$, $5$, $7.5$, and $10$. The reference droplet gradually shrinks and disappears at the final time. Both LIFS methods reproduce this evolution well and maintain small absolute errors at all reported times. In contrast, Uniform predicts a nearly spatially constant field close to zero at the later reported times, failing to reproduce the droplet evolution and producing large errors across most of the domain. DAS, RAD, and FMS capture the overall shrinking trend but exhibit errors near the interface, with particularly pronounced annular errors for RAD. At the final time, DAS and FMS retain distinct localized droplet remnants, resulting in large local errors. RAD also shows a weaker remaining discrepancy, whereas both LIFS predictions agree more closely with the reference solution.

\begin{figure}[htb!]
  \centering
    \includegraphics[width=1.0\textwidth]{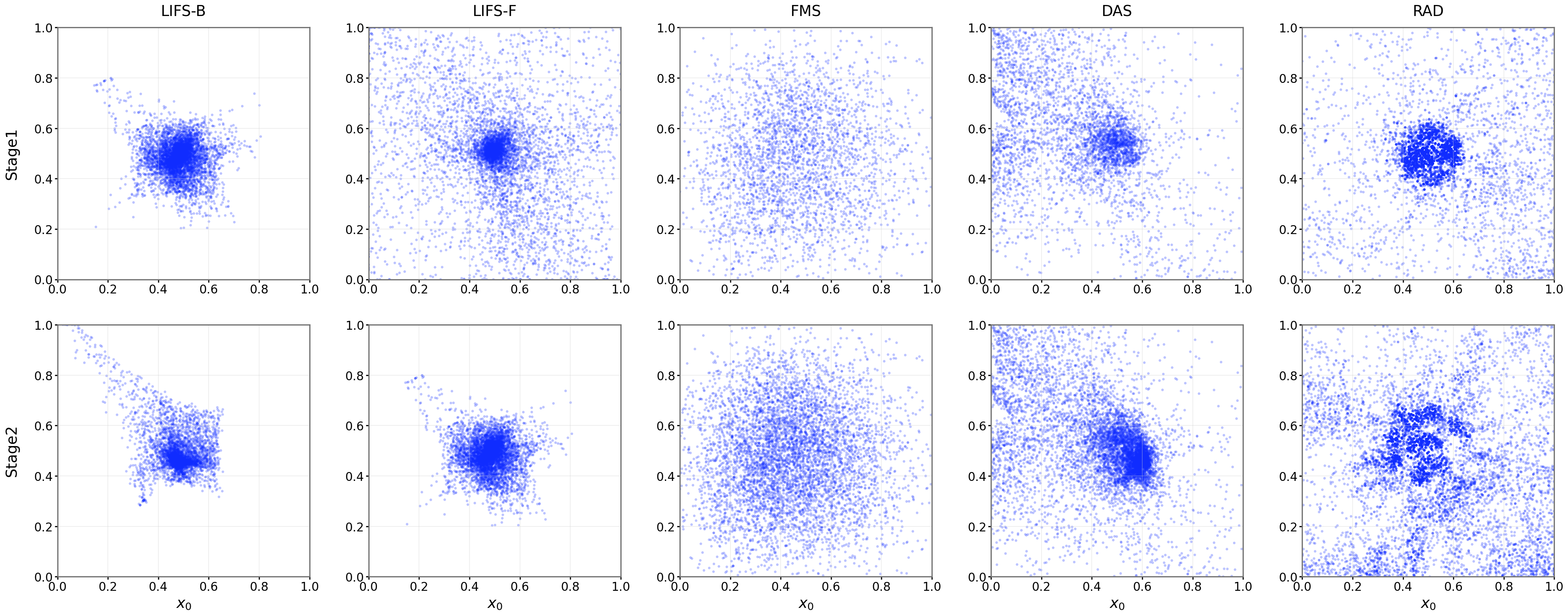}
  \caption{Sampling distributions at the adaptive stages of the final time slab.}
  \label{fig:ac_sampling}
\end{figure}

Figure~\ref{fig:ac_sampling} shows the spatial distributions
of collocation points for different methods after these two
sampling updates. LIFS-B already exhibits pronounced central concentration at the first stage and maintains strong central refinement at the second stage. LIFS-F transitions from a relatively dispersed distribution at the first stage to tighter central concentration at the second stage, with both methods forming dense point clouds near the domain center. In comparison, FMS maintains relatively dispersed points at both stages, with limited central refinement. Although DAS forms a local cluster near the center, many points remain in the upper left part of the domain. RAD exhibits clear central concentration at the first stage, but its central points form a more diffuse ring at the second stage, indicating reduced overall concentration.

LIFS continuously transports existing collocation points through the learned velocity field, and redistributes them toward the residual-guided target distribution at each sampling update, thereby providing denser sampling in the central region. This helps address the challenge of accurately resolving solution variations within a small region. These results indicate that our method can maintain low prediction errors over long time horizons.

\subsection{Further numerical analysis}
This section presents further numerical analysis using the ten-dimensional nonlinear elliptic benchmark. First, we evaluate the empirical $W_1$ and $W_2$ distances between each method's updated collocation distribution and
its residual target fixed before the corresponding update.
We use these distances to assess how well each method tracks
its own evolving residual targets across training stages. We then evaluate the stability of the results through experiments with multiple random seeds and examine the effects of the number of transport integration steps and the background point ratio on solution accuracy. Finally, we conduct ablation studies comparing fixed and learnable interpolation paths under both LIFS-F and LIFS-B to investigate the role of path learning in terms of solution error and velocity field energy.
\subsubsection{Distribution approximation analysis}
\begin{figure}[htb!]
    \centering
    \includegraphics[width=0.8\textwidth]
    {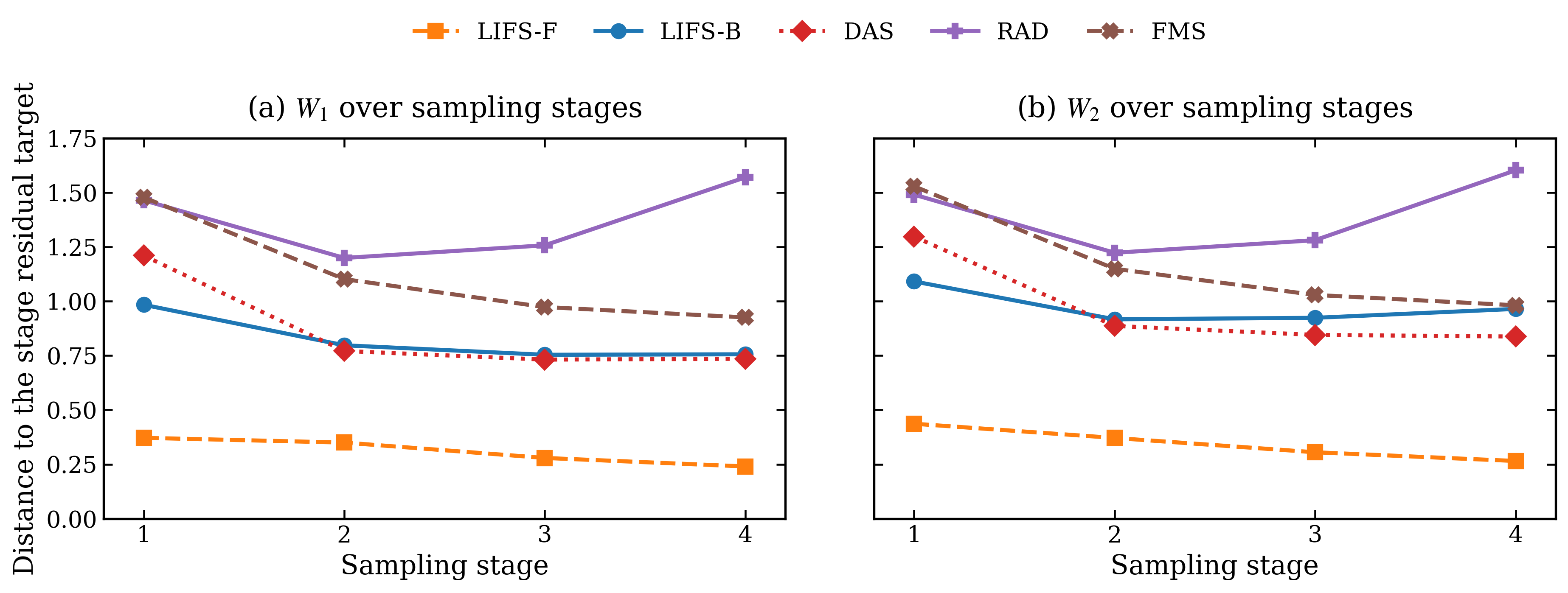}
    \caption{Empirical $W_1$ and $W_2$ distances between the updated
    collocation distributions and their respective residual targets
    fixed before each update. Each value is averaged over three
    optimal assignment evaluations using 512 uniformly sampled
    collocation points and 512 residual-weighted target samples.}
    \label{fig:wasserstein_after_update}
\end{figure}

We measure the discrepancy between the collocation distribution
and the residual target $\pi_1$ using the Wasserstein distances
\[
W_p(\mu,\nu)
=
\left[
\inf_{\gamma\in\Pi(\mu,\nu)}
\int \|x-y\|_2^p\,\mathrm d\gamma(x,y)
\right]^{1/p},
\qquad p=1,2,
\]
where $\Pi(\mu,\nu)$ denotes all joint distributions with marginals
$\mu$ and $\nu$. Compared with $W_1$, $W_2$ is more sensitive to
large transport distances. Figure~\ref{fig:wasserstein_after_update} shows the empirical
Wasserstein distances between the actual collocation distributions
and their corresponding residual target distributions after each
collocation update. Table~\ref{tab:wasserstein_stages} further reports
the distances at each stage and their percentage reductions relative
to the values recorded at stage~0. Under this evaluation setting,
LIFS-F achieves a substantial decrease after the first update,
followed by continued reductions in both $W_1$ and $W_2$.
The distances for LIFS-B and DAS decrease mainly during the early
stages and change more slowly thereafter, with a slight increase
in $W_2$ for LIFS-B in the later stages. The distances for FMS
decrease continuously but remain relatively high overall.
Both distances for RAD increase markedly after stage~2 and
ultimately exceed their initial values. 
Each method's residual target is determined by its current PINN
approximation and changes across training stages. These results
therefore characterize how well each method matches its own target
at each stage. The percentage reductions summarize changes in the
distance metrics under evolving targets and should not be
interpreted as cumulative convergence rates toward a single
fixed target.

These results show that LIFS-F substantially reduces the
distributional discrepancy from the current residual target
after the first collocation update, and it maintains low matching
errors as the target changes in subsequent stages. This indicates effective target matching at an early stage. It also suggests relatively stable target tracking across
subsequent stages. These results provide numerical support
for using velocity field learning to approximate residual
targets within a limited number of sampling updates.
These observations are also consistent with our transport error
analysis: for each fixed target distribution, under the stated
assumptions, reducing the velocity fitting error tightens the
upper bound on the $W_2$ discrepancy between the terminal
distribution of the idealized continuous flow and the target
distribution, providing a theoretical explanation for the
observed distribution matching.

\begin{table}[htb!]
\centering
\caption{Mean Wasserstein distances across adaptive stages.
Parentheses indicate percentage reductions relative to stage 0. The differences in Wasserstein distances among the methods at stage 0 are mainly due to their different initial collocation sets.}
\label{tab:wasserstein_stages}
\vspace{5pt}
% \vspace{0.3em}
\small
\setlength{\tabcolsep}{5pt}
\renewcommand{\arraystretch}{1.15}
\resizebox{\textwidth}{!}{%
\begin{tabular}{llccccc}
\toprule
Method & Metric & Stage 0 & Stage 1 & Stage 2 & Stage 3 & Stage 4 \\
\midrule

\multirow{2}{*}{LIFS-F}
& $W_1$ & 1.49
& 0.37 (74.99\%) & 0.35 (76.46\%)
& 0.28 (81.21\%) & 0.24 (83.85\%) \\
& $W_2$ & 1.51
& 0.44 (71.11\%) & 0.37 (75.43\%)
& 0.31 (79.79\%) & 0.27 (82.45\%) \\
\midrule

\multirow{2}{*}{LIFS-B}
& $W_1$ & 1.49
& 0.98 (33.80\%) & 0.80 (46.34\%)
& 0.75 (49.28\%) & 0.76 (49.13\%) \\
& $W_2$ & 1.51
& 1.09 (27.78\%) & 0.92 (39.31\%)
& 0.92 (38.86\%) & 0.96 (36.15\%) \\
\midrule

\multirow{2}{*}{DAS}
& $W_1$ & 1.66
& 1.21 (27.02\%) & 0.77 (53.49\%)
& 0.73 (55.88\%) & 0.74 (55.65\%) \\
& $W_2$ & 1.69
& 1.30 (23.07\%) & 0.89 (47.44\%)
& 0.85 (49.89\%) & 0.84 (50.33\%) \\
\midrule

\multirow{2}{*}{RAD}
& $W_1$ & 1.49
& 1.46 (1.47\%) & 1.20 (19.31\%)
& 1.26 (15.40\%) & 1.57 (-5.62\%) \\
& $W_2$ & 1.51
& 1.49 (1.34\%) & 1.22 (19.05\%)
& 1.28 (15.23\%) & 1.60 (-6.06\%) \\
\midrule

\multirow{2}{*}{FMS}
& $W_1$ & 1.66
& 1.48 (10.87\%) & 1.10 (33.55\%)
& 0.97 (41.30\%) & 0.93 (44.17\%) \\
& $W_2$ & 1.69
& 1.53 (9.35\%) & 1.15 (31.85\%)
& 1.03 (38.99\%) & 0.98 (41.80\%) \\

\bottomrule
\end{tabular}%
}
\end{table}

\subsubsection{Robustness and hyperparameter sensitivity}
Table~\ref{tab:highdim_multiseed} summarizes the mean and standard
deviation of the relative $l_2$ error for LIFS-B and LIFS-F across
different random seeds. LIFS-F shows a degree of consistency across
random seeds. Compared with LIFS-F, LIFS-B achieves a lower mean error
and a smaller standard deviation, indicating higher average solution
accuracy and greater stability across random seeds on this benchmark.
\begin{table}[htb!]
\centering
\caption{Mean and standard deviation of the relative $l_2$ error
across different random seeds for the ten-dimensional nonlinear
elliptic benchmark.}
\label{tab:highdim_multiseed}
% \vspace{0.3em}
\vspace{5pt}
\small
\setlength{\tabcolsep}{10pt}
\renewcommand{\arraystretch}{1.15}
\begin{tabular}{lcc}
\toprule
\multirow{2}{*}{Method}
& \multicolumn{2}{c}{Relative $l_2$ error} \\
\cmidrule(lr){2-3}
& Mean & 1 SD \\
\midrule
LIFS-B
& $7.51\times10^{-3}$
& $1.12\times10^{-3}$ \\
LIFS-F
& $3.17\times10^{-2}$
& $8.09\times10^{-3}$ \\
\bottomrule
\end{tabular}
\end{table}

\begin{figure}[htb!]
    \centering
    \subfloat[LIFS-B\label{fig:step_lifs_b}]{%
      \begin{minipage}[t]{0.45\textwidth}
        \centering
        \includegraphics[width=\linewidth]{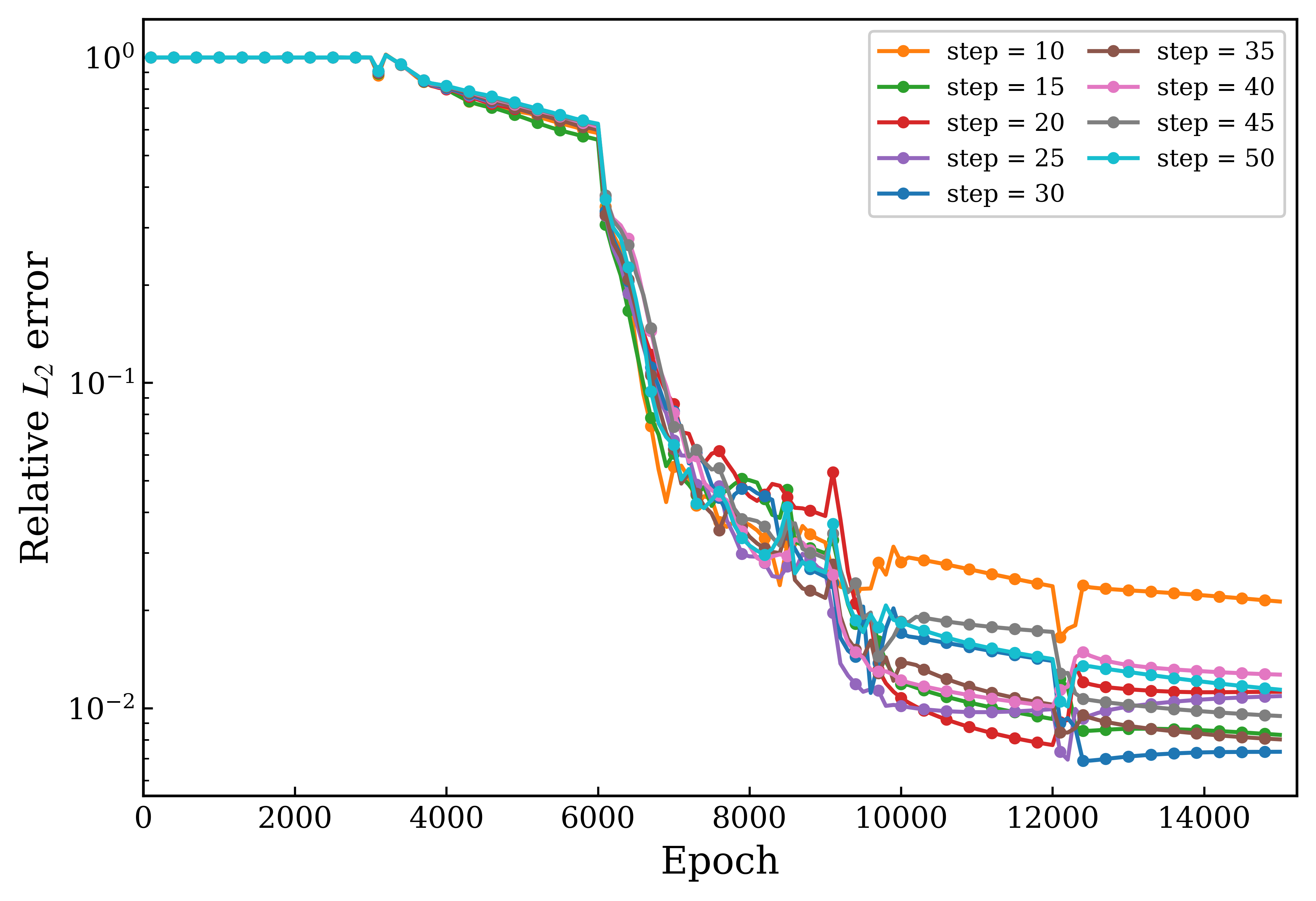}
      \end{minipage}%
    }
    \hfill
    \subfloat[LIFS-F\label{fig:step_lifs_f}]{%
      \begin{minipage}[t]{0.45\textwidth}
        \centering
        \includegraphics[width=\linewidth]{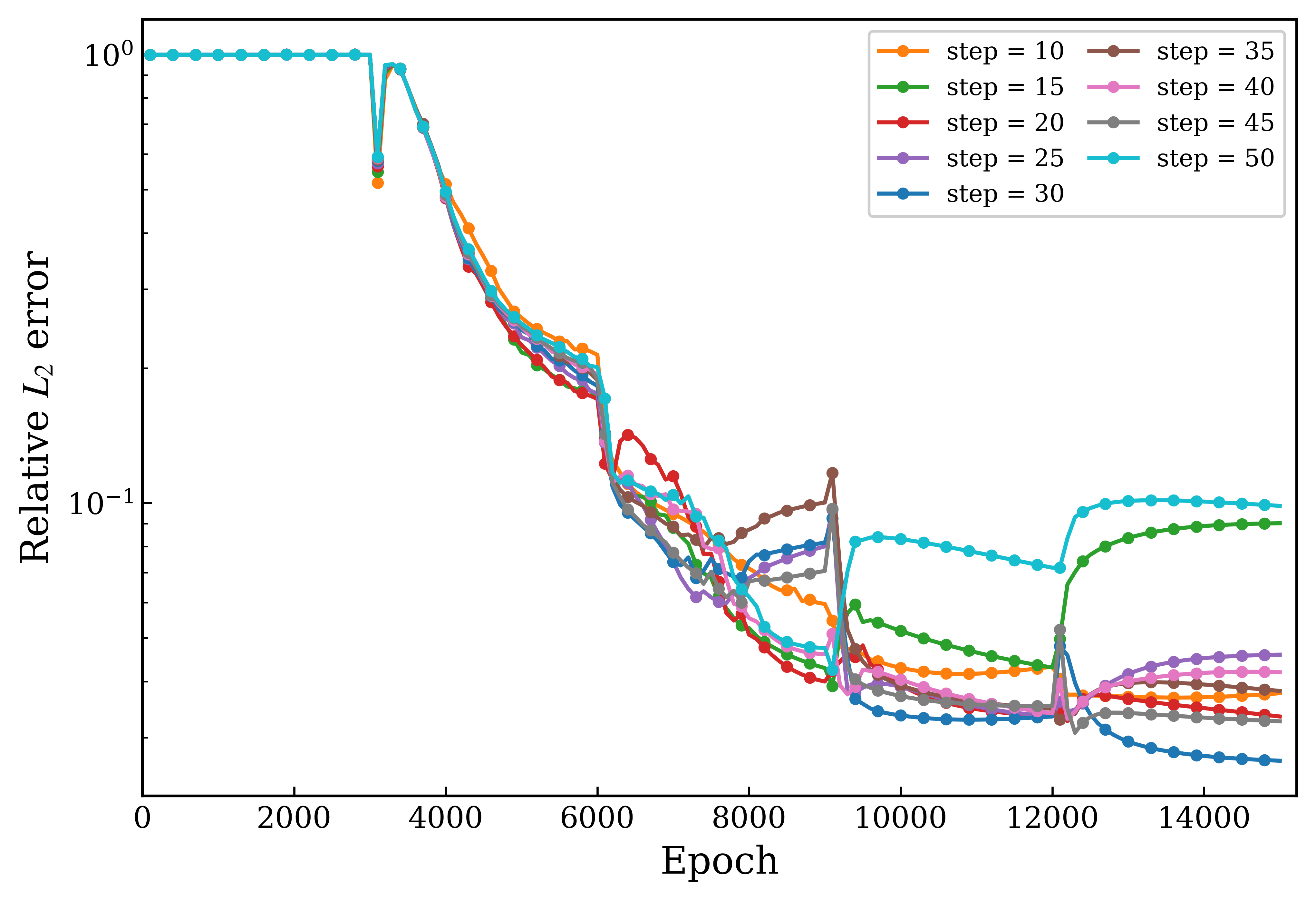}
      \end{minipage}%
    }
    \caption{Effect of the number of transport steps on the relative $l_2$ error convergence of LIFS-B and LIFS-F.}
    \label{fig:hyperparameter_step}
\end{figure}

Figure~\ref{fig:hyperparameter_step} compares the convergence curves of
the relative $l_2$ error for different numbers of transport integration
steps, denoted by \texttt{step}. Over the tested range from 10 to 50,
the final errors of the two methods do not decrease monotonically as
the number of integration steps increases, and both methods achieve
their lowest final errors at \texttt{step} = 30. These results indicate
that increasing the number of integration steps does not necessarily
improve solution accuracy. Nevertheless, within a reasonable range,
the accuracy is relatively insensitive to this parameter. The number
of integration steps should therefore be selected appropriately for
each problem.

\begin{figure}[htb!]
    \centering
    \subfloat[LIFS-B\label{fig:ratio_lifs_b}]{%
      \begin{minipage}[t]{0.45\textwidth}
        \centering
        \includegraphics[width=\linewidth]{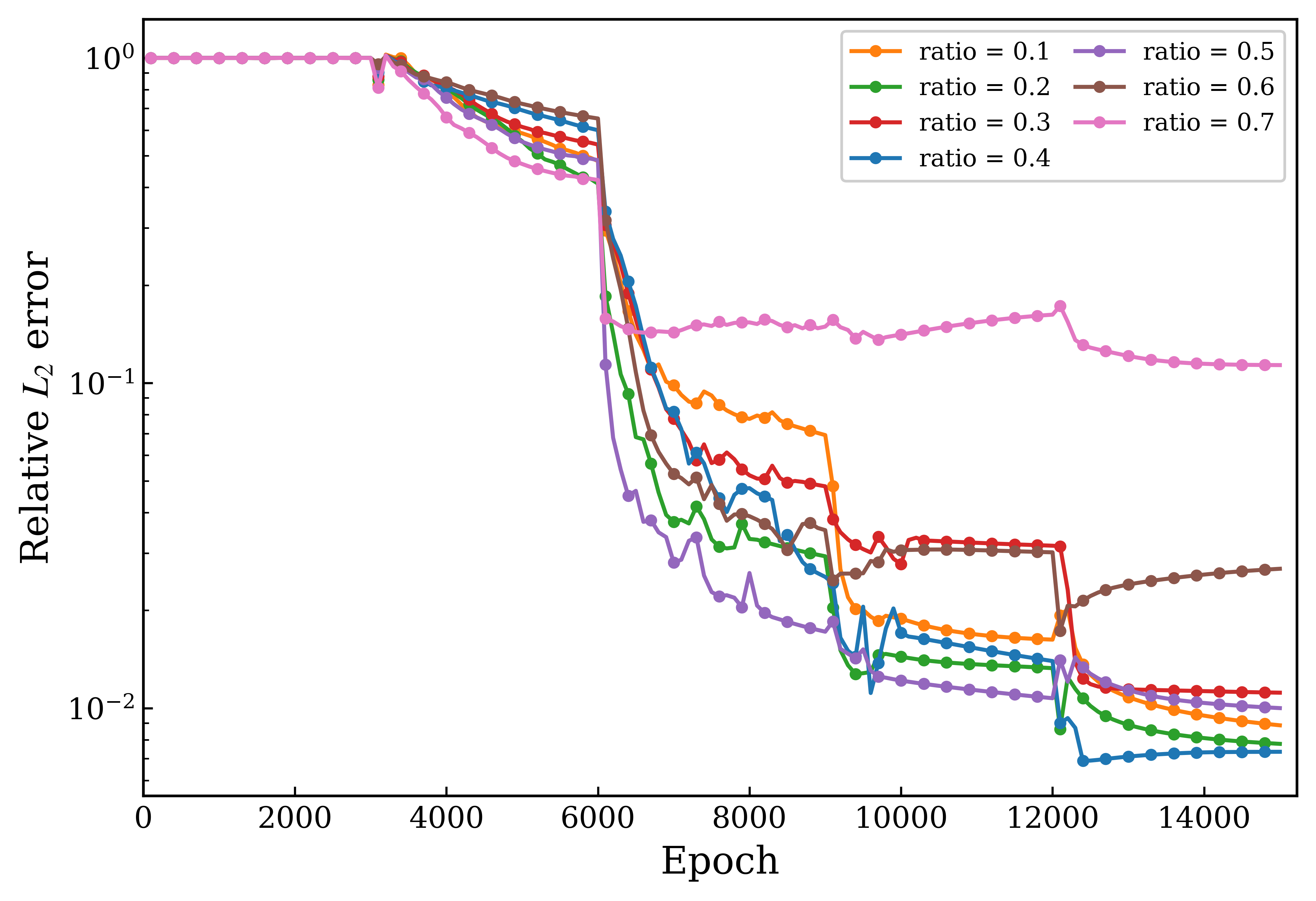}
      \end{minipage}%
    }
    \hfill
    \subfloat[LIFS-F\label{fig:ratio_lifs_f}]{%
      \begin{minipage}[t]{0.45\textwidth}
        \centering
        \includegraphics[width=\linewidth]{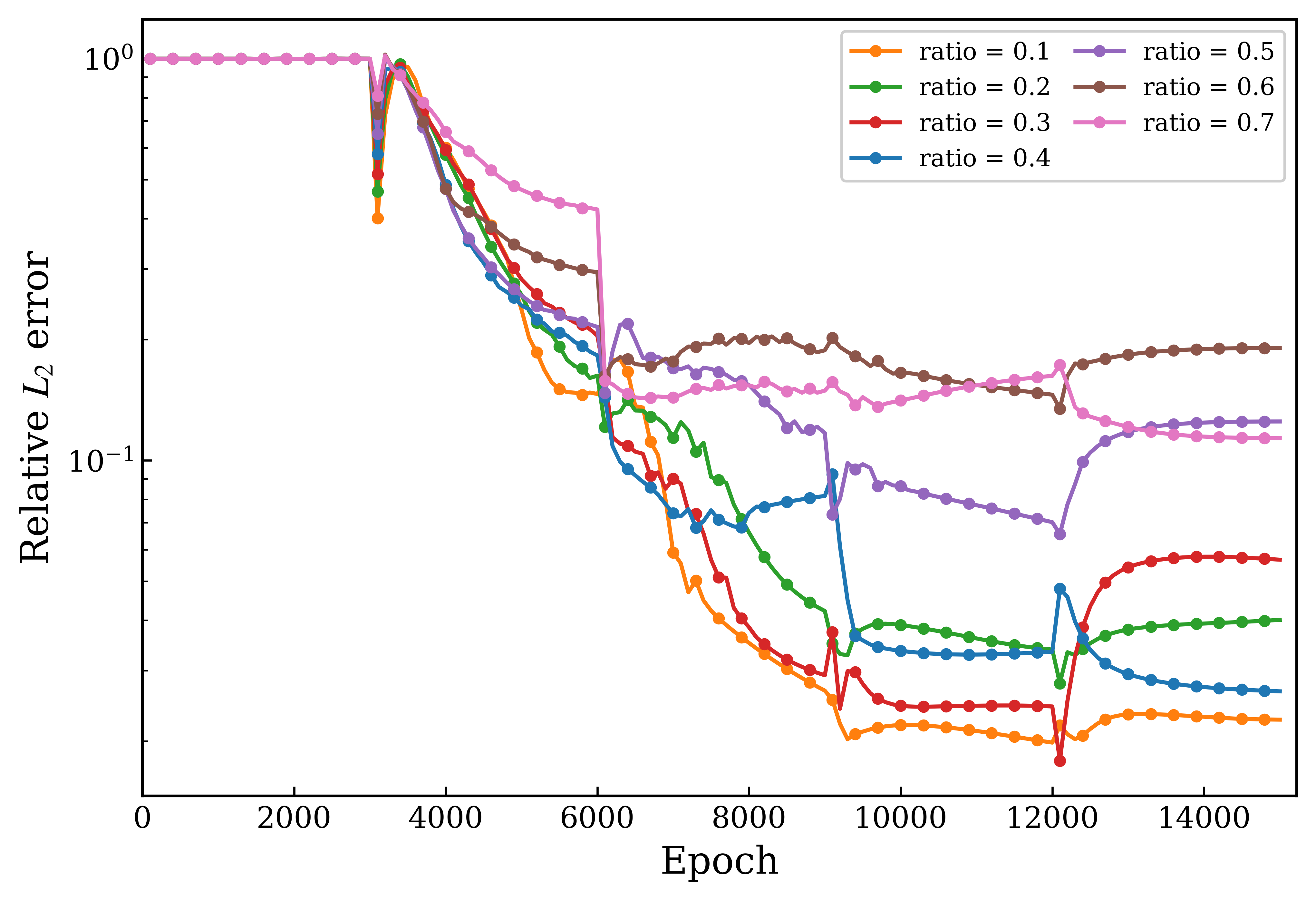}
      \end{minipage}%
    }
    \caption{Effect of the fixed ratio on the relative $l_2$ error convergence of LIFS-B and LIFS-F.}
    \label{fig:hyperparameter_ratio}
\end{figure}

Figure~\ref{fig:hyperparameter_ratio} further examines the effect of
the background point ratio on the two methods. LIFS-B maintains low
final errors over a relatively wide range of ratios, whereas LIFS-F
is more sensitive to this parameter. Under a fixed collocation budget,
increasing the background point ratio correspondingly reduces the
number of moving points available for adaptive transport. When this
ratio is too high, the final errors of both methods increase markedly. Overall, within the tested ranges, the background point ratio has
a more pronounced effect on final accuracy than the number of
transport integration steps, as an excessively high background
fraction leaves fewer moving points for adaptive refinement in
high-residual regions. LIFS-B is generally less sensitive to
variations in these two parameters than LIFS-F, indicating greater
robustness to hyperparameter choices on this benchmark.

\subsubsection{Effect of learnable interpolation paths}
\begin{figure}[htb!]
    \centering
    \includegraphics[width=0.4\textwidth]
    {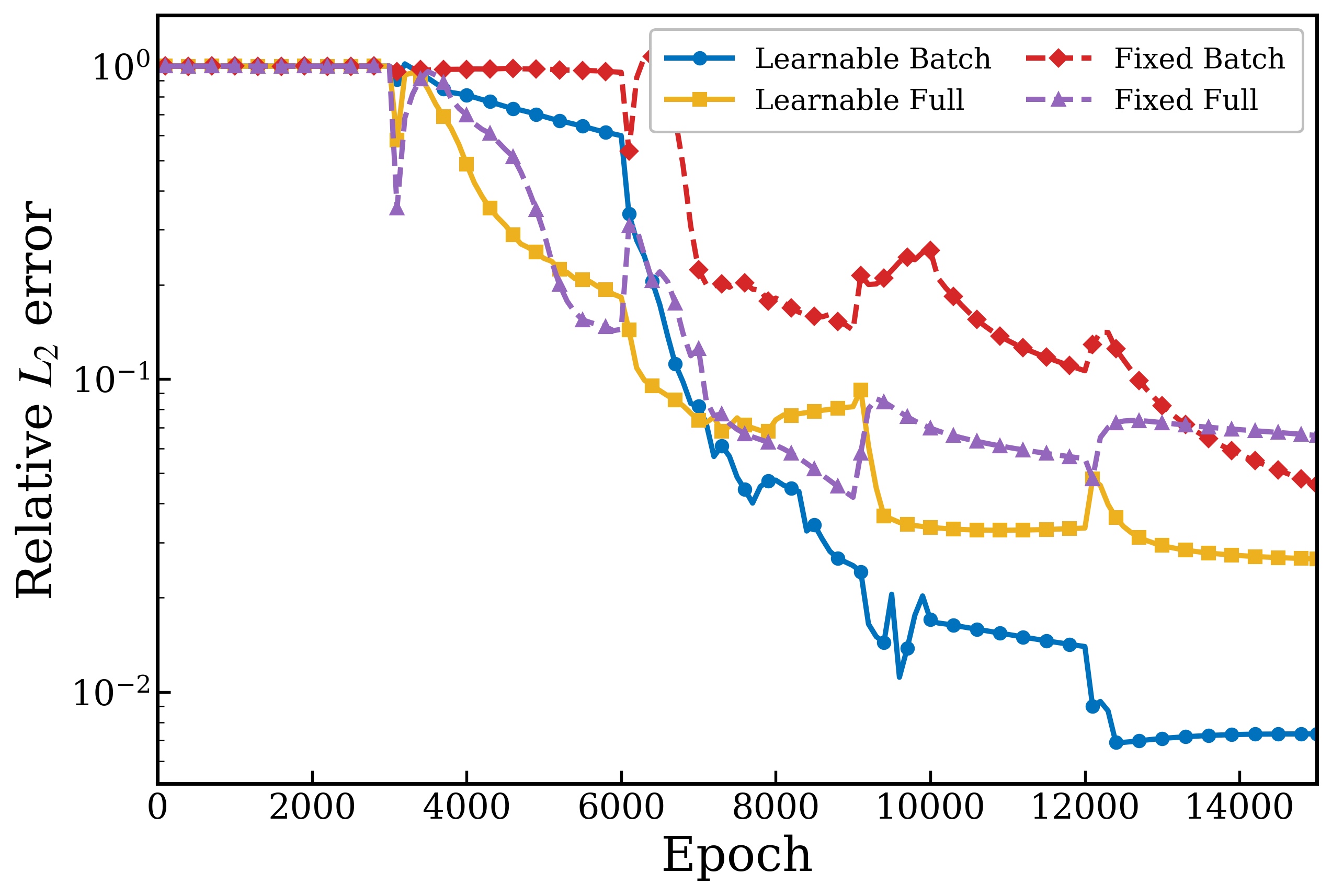}
    \caption{Relative $l_2$ error convergence for the interpolation
    path ablation study.}
    \label{fig:ablation_path_error}
\end{figure}

This subsection focuses on the differences between learnable and
fixed interpolation paths. Figure~\ref{fig:ablation_path_error}
shows that learnable paths achieve lower final errors, whereas
fixed paths exhibit limited error reduction in the later stages
and noticeable increases at some stages. We can indicate
that incorporating the interpolation path into the optimization
helps improve residual-guided collocation point redistribution,
as learnable paths provide greater flexibility in the transport
process.

\begin{figure}[htb!]
    \centering
    \subfloat[LIFS-B\label{fig:ablation_energy_lifs_b}]{%
      \begin{minipage}[t]{0.49\textwidth}
        \centering
        \includegraphics[width=\linewidth]
        {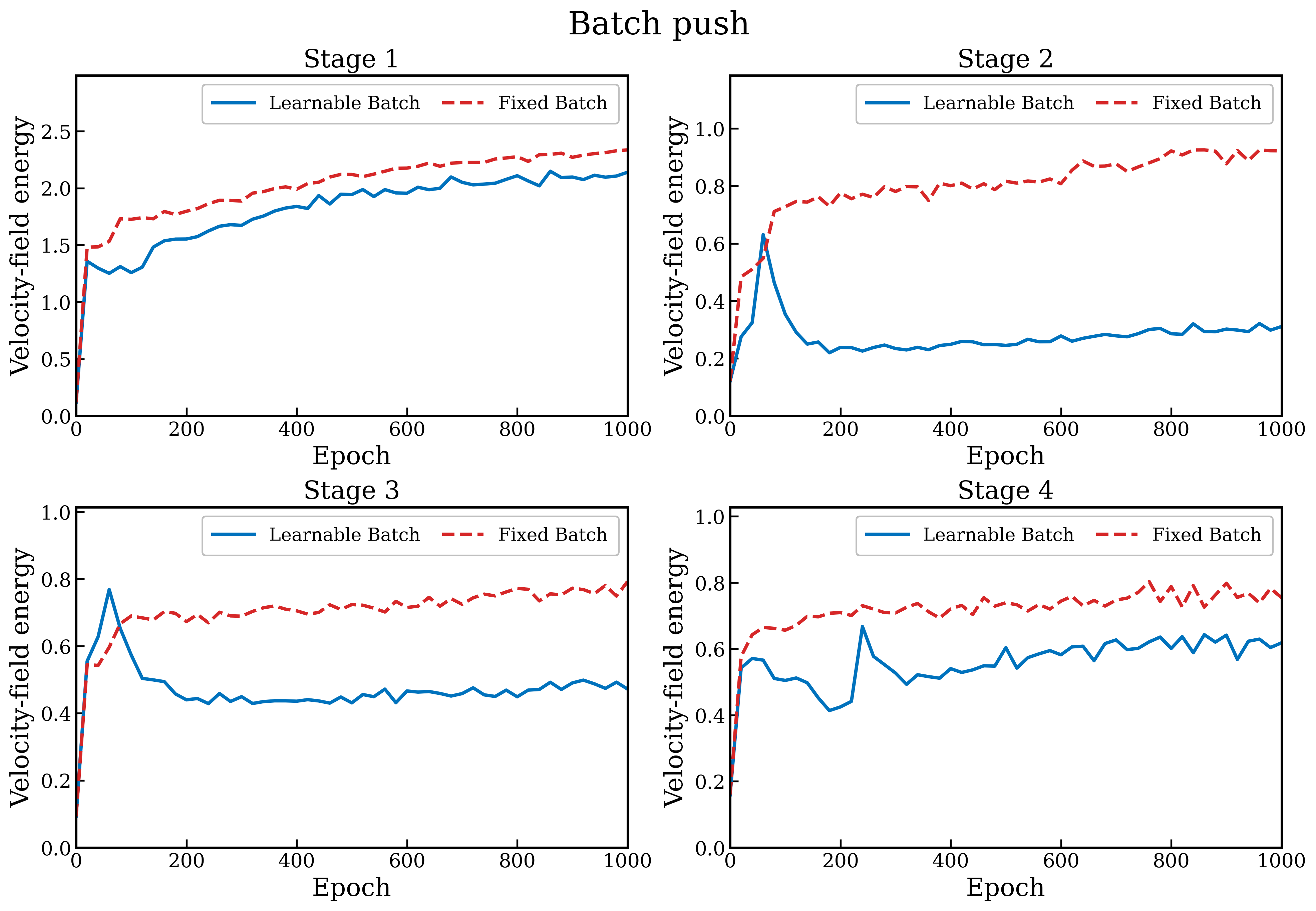}
      \end{minipage}%
    }
    \hfill
    \subfloat[LIFS-F\label{fig:ablation_energy_lifs_f}]{%
      \begin{minipage}[t]{0.49\textwidth}
        \centering
        \includegraphics[width=\linewidth]
        {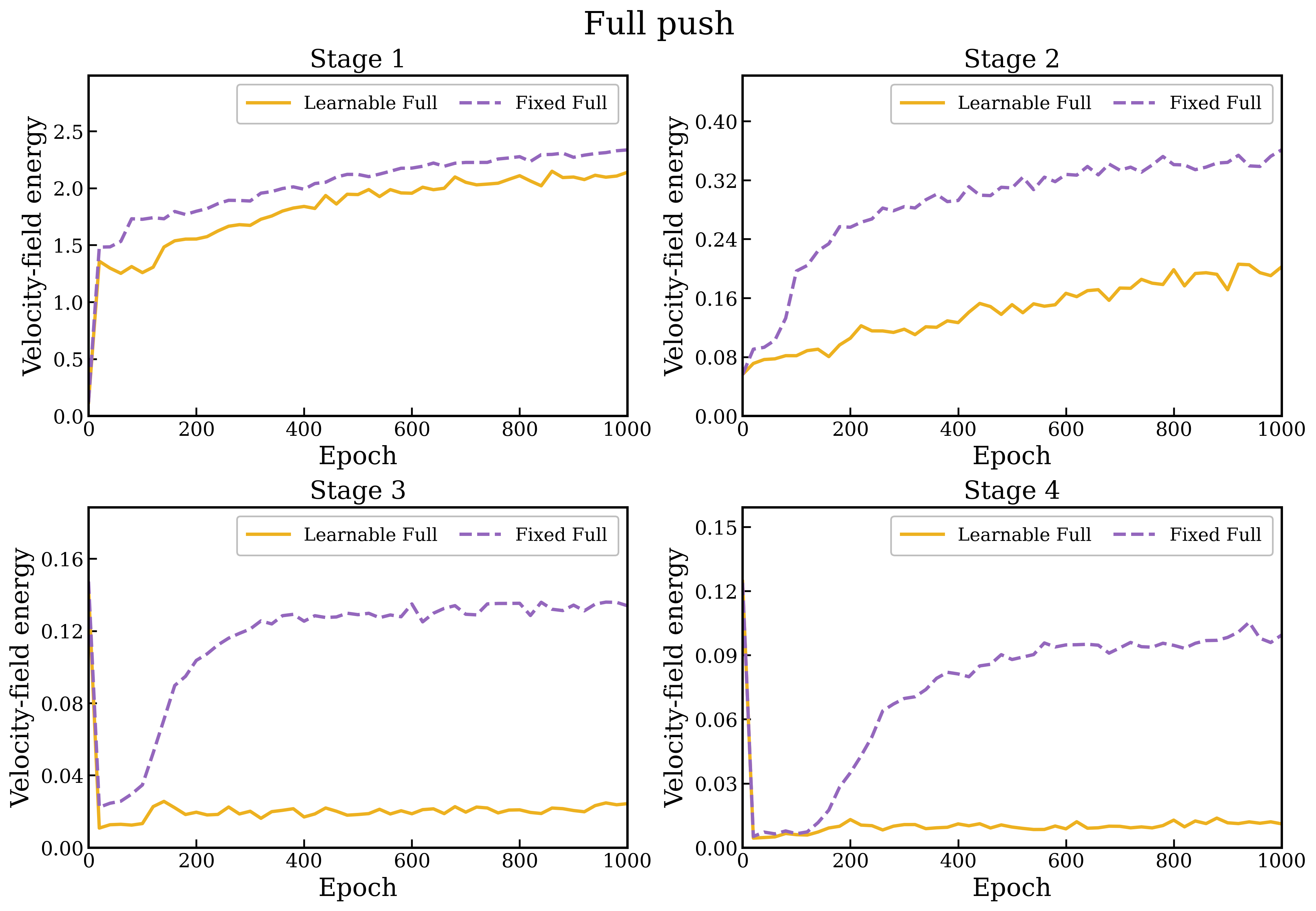}
      \end{minipage}%
    }
    \caption{Comparison of velocity field energy for different
    interpolation paths under LIFS-B and LIFS-F.}
    \label{fig:ablation_velocity_energy}
\end{figure}

We measure the velocity field energy along the interpolant $T_t^\phi$ by
\[
\begin{aligned}
\mathcal K(\psi,\phi)
&=
\int_0^1
\mathbb E_{x_0,x_1}
\left[
\left\|v_\psi\bigl(t,T_t^\phi(x_0,x_1)\bigr)\right\|_2^2
\right]\,\mathrm dt\\
&\approx
\widehat{\mathcal K}(\psi,\phi)
=
\frac{1}{M_{\mathrm{eval}}}
\sum_{i=1}^{M_{\mathrm{eval}}}
\left\|
v_\psi\bigl(t_i,T_{t_i}^\phi(x_{0,i},x_{1,i})\bigr)
\right\|_2^2.
\end{aligned}
\]
The estimate uses a fixed set of $M_{\mathrm{eval}}=4096$ samples,
with endpoint pairs drawn as in Step 2 and independent times
$t_i\sim U[0,1]$. This diagnostic compares the average squared
velocity at interpolation positions under fixed and learnable paths. From Fig.\ref{fig:ablation_velocity_energy}, we can achieve that learnable paths achieve lower velocity field energy under both transport strategies, alongside lower final solution errors. These results are consistent
with InterFlow's experimental observation that path optimization
can reduce transport costs and make models easier to learn in
practice, supporting the effectiveness of adjusting interpolation
paths to improve the residual-guided transport of collocation points\cite{albergo2022building}.

\section{Conclusion}
\label{sec:conclusion}

We proposed Learnable Interpolant Flow Sampling (LIFS) for physics-informed neural networks that maintains the capabilities of generative models while ensuring high training efficiency. LIFS formulates adaptive collocation as continuous transport toward a residual-induced target distribution and learns an endpoint-preserving interpolation path and a corresponding velocity field. Both the full-push and batch-push variants use this learned velocity field to move existing collocation points and uniformly resample background points, keeping the collocation budget fixed. The transport step avoids evaluating the learned sampling density and computing the Jacobian determinant of the transport map, which significantly reduces the computational cost of deep adaptive sampling.

For a single update with a fixed residual target, we use continuous-flow stability to relate the velocity matching error to the Wasserstein distance between the transported and target distributions. We analyze how this discrepancy and the approximation error affect the training objective at the next stage. Under a quadratic growth condition, we derive a solution error estimate for the update.
Experiments on five benchmarks show improved predictions of localized peaks, near-wall variations, and moving interfaces in the evaluated regions, with runtimes comparable to several baselines. On the ten-dimensional elliptic benchmark, LIFS tracks changes in the residual target across stages. Future work will study error propagation across stages with evolving targets, quantify the effects of transport discretization, and explore efficient  model architectures.

\section*{Acknowledgments}
K. Tang is supported by the National Natural Science Foundation of China (Grant No. 12501598). Z. Yao is supported by the Guangdong Key Laboratory of Applied Mathematics and Artificial Intelligence (Project No. 2026B1212020015).

\section*{Declarations}
\textbf{Conflict of interest} The authors declare that they have no conflict of interest.

\FloatBarrier

\appendix

\renewcommand{\thesection}{\Alph{section}}
\counterwithin{equation}{section}
\renewcommand{\theequation}{\Alph{section}.\arabic{equation}}

\counterwithin{table}{section}
\counterwithin{figure}{section}
\renewcommand{\thetable}{\Alph{section}.\arabic{table}}
\renewcommand{\thefigure}{\Alph{section}.\arabic{figure}}

\clearpage
\section*{Appendix}

\section{Perturbation estimate for the PINN training objective at the next stage}
\label{app:lifs-pinn-objective}

This appendix provides the connection between collocation distribution error and training objective error used in Section~\ref{subsec:lifs-discrepancy}. We retain the notation $J_{\pi_1}$, $J_{\widehat\pi_1}$, $\widehat J_N^{+}$, $\varepsilon_N$, and the minimizers $\theta^\star$ and $\theta_N$ from the main text. Here, $\pi_1$ is the residual target density of the current update, and $\widehat\pi_1$ is the terminal density produced by continuous transport.

\begin{proposition}
\label{prop:lifs-objective-perturbation}
Assume that $\pi_1$ and $\widehat\pi_1$ are supported on $\Omega$ and have finite first moments, that both minimizers $\theta^\star$ and $\theta_N$ exist, and that $\varepsilon_N<\infty$. If $\ell_\theta$ is Lipschitz continuous in space with a constant $L_\ell<\infty$ uniform over all $\theta\in\Theta$, then
\begin{equation}
\label{eq:lifs-objective-control}
0\le J_{\pi_1}(\theta_N)-J_{\pi_1}(\theta^\star)
\le 2L_\ell W_1(\widehat\pi_1,\pi_1)+2\varepsilon_N.
\end{equation}
If the conditions of Wasserstein bounds in Section~\ref{subsec:lifs-discrepancy} also hold, then
\begin{equation}
\label{eq:app-proposition-one-combined}
0\le J_{\pi_1}(\theta_N)-J_{\pi_1}(\theta^\star)\le 2L_\ell C^{1/2}\mathcal E(v_\psi,\phi)^{1/2}+2\varepsilon_N.
\end{equation}
Here, $C=\exp(1+2K)$, where $K$ is the uniform spatial Lipschitz constant of the learned velocity. The symbol $W_1$ denotes the Wasserstein distance of order one; when its arguments are probability densities, it refers to the distance between the corresponding probability distributions.
\end{proposition}

\begin{proof}
For any fixed $\theta\in\Theta$, the two continuous training objectives use the same boundary term. Therefore,
\[
J_{\pi_1}(\theta)-J_{\widehat\pi_1}(\theta)
=
\int_\Omega
\ell_\theta(x)
\bigl[\pi_1(x)-\widehat\pi_1(x)\bigr]
\,\mathrm dx.
\]
Let $(X,Y)$ be any coupling with marginal densities $\pi_1$ and $\widehat\pi_1$. By the spatial Lipschitz continuity of $\ell_\theta$,
\[
\begin{aligned}
\left|
J_{\pi_1}(\theta)-J_{\widehat\pi_1}(\theta)
\right|
&=
\left|
\mathbb E\bigl[\ell_\theta(X)-\ell_\theta(Y)\bigr]
\right|\\
&\le
L_\ell\mathbb E\|X-Y\|_2.
\end{aligned}
\]
Taking the infimum over all such couplings gives
\[
\left|
J_{\pi_1}(\theta)-J_{\widehat\pi_1}(\theta)
\right|
\le
L_\ell W_1(\widehat\pi_1,\pi_1).
\]
Since $L_\ell$ is uniform over $\theta\in\Theta$, the definition of $\varepsilon_N$ and the triangle inequality imply
\begin{equation}
\label{eq:app-uniform-total-perturbation}
\sup_{\theta\in\Theta}\left|J_{\pi_1}(\theta)-\widehat J_N^{+}(\theta)\right|\le L_\ell W_1(\widehat\pi_1,\pi_1)+\varepsilon_N.
\end{equation}
This bound holds uniformly over the entire parameter class and can therefore be applied to both the data-dependent empirical minimizer $\theta_N$ and the ideal minimizer $\theta^\star$.

Decompose the difference between the ideal training objective values as
\begin{equation}
\label{eq:app-three-term-decomposition}
J_{\pi_1}(\theta_N)-J_{\pi_1}(\theta^\star)=\bigl[J_{\pi_1}(\theta_N)-\widehat J_N^{+}(\theta_N)\bigr]+\bigl[\widehat J_N^{+}(\theta_N)-\widehat J_N^{+}(\theta^\star)\bigr]+\bigl[\widehat J_N^{+}(\theta^\star)-J_{\pi_1}(\theta^\star)\bigr].
\end{equation}
By Eq.~\eqref{eq:app-uniform-total-perturbation}, the first and third terms are each bounded above by $L_\ell W_1(\widehat\pi_1,\pi_1)+\varepsilon_N$. The middle term is nonpositive by the empirical optimality of $\theta_N$, and the left-hand side is nonnegative by the ideal optimality of $\theta^\star$. This proves Eq.~\eqref{eq:lifs-objective-control}.

Then $W_1\le W_2$ gives
\[
W_1(\widehat\pi_1,\pi_1)
\le
W_2(\widehat\pi_1,\pi_1)
\le
C^{1/2}\mathcal E(v_\psi,\phi)^{1/2}.
\]
Substitution into Eq.~\eqref{eq:lifs-objective-control} yields Eq.~\eqref{eq:app-proposition-one-combined}.
\end{proof}

For the fixed target density $\pi_1$ of the current update, consider a sequence of samplers and collocation sets satisfying the conditions above. If both the velocity fitting error $\mathcal E(v_\psi,\phi)$ and the uniform approximation error $\varepsilon_N$ tend to zero, and the spatial Lipschitz constants of the learned velocities are uniformly bounded, then
\[
J_{\pi_1}(\theta_N)
\longrightarrow
\min_{\theta\in\Theta}J_{\pi_1}(\theta).
\]
The vanishing of the uniform approximation error remains an additional condition and cannot be inferred solely from the Monte Carlo variance formula for a fixed parameter. This result also does not compare objectives at different update stages.

\section{Proof of the conditional solution error estimate for the next stage}
\label{app:lifs-solution-proof}

This appendix proves Theorem~\ref{cor:lifs-solution-error} by combining the quadratic growth condition~\eqref{eq:lifs-quadratic-growth} with Proposition~\ref{prop:lifs-objective-perturbation}.

\begin{proof}
Setting $\theta=\theta_N$ in the quadratic growth condition~\eqref{eq:lifs-quadratic-growth} gives
\[
\kappa\|u_{\theta_N}-u_{\theta^\star}\|_V^2
\le J_{\pi_1}(\theta_N)-J_{\pi_1}(\theta^\star).
\]
Substitute the upper bound from Proposition~\ref{prop:lifs-objective-perturbation}, divide by $\kappa$, and take the square root to obtain
\begin{equation}
\label{eq:app-lifs-network-error}
\|u_{\theta_N}-u_{\theta^\star}\|_V
\le
\frac{1}{\sqrt{\kappa}}
\left[
2L_\ell C^{1/2}\mathcal E(v_\psi,\phi)^{1/2}
+2\varepsilon_N
\right]^{1/2}.
\end{equation}
The triangle inequality then gives
\[
\|u_{\theta_N}-u\|_V
\le
\|u_{\theta_N}-u_{\theta^\star}\|_V
+\|u_{\theta^\star}-u\|_V,
\]
which proves the solution error estimate in the main text. For the fixed target density $\pi_1$ of the current update, if both $\mathcal E(v_\psi,\phi)$ and $\varepsilon_N$ tend to zero, $K$ remains uniformly bounded, and $\kappa$ remains bounded away from zero, the additional error vanishes. The network approximation error under the ideal residual target generally remains.
\end{proof}

\bibliographystyle{cicp-num-manuscript}

\bibliography{References}

\end{document}